\ifdefined\XeTeXversion\else\pdfoutput=1\fi
\documentclass[11pt]{article}
\usepackage[preprint]{acl}

\newcommand{\FirstAuthor}{Haitian Zhong}
\newcommand{\SecondAuthor}{Ziyang Xu}
\newcommand{\FirstAffiliation}{Zhongguancun Academy}
\newcommand{\SecondAffiliation}{New Laboratory of Pattern Recognition (NLPR), MAIS, Institute of Automation, Chinese Academy of Sciences (CASIA)}
\newcommand{\ThirdAffiliation}{Department of Mathematics, The Chinese University of Hong Kong (CUHK)}
\usepackage{iftex}
\ifXeTeX
  \usepackage[no-math]{fontspec}
\else
  \usepackage{times}
\fi
\usepackage{booktabs}
\usepackage{graphicx,amsmath,amssymb,amsthm}

\newcommand{\Bstar}{B^\star}

\newcommand{\NModels}{7}

\newcommand{\NItems}{160}
\newcommand{\NTraj}{13{,}440}
\newcommand{\NCells}{14}

\newcommand{\NDeep}{8}
\newcommand{\NFirst}{4}
\newcommand{\Grid}{128, 256, 384, 512, 768, 1024}
\newcommand{\ShortCap}{48}
\newcommand{\LongCap}{128}
\newcommand{\MoEName}{gemma-4-26B-A4B-it}
\newcommand{\MoEN}{156}
\newcommand{\Temperature}{0.7}
\newcommand{\TopP}{0.95}

\newcommand{\PairCount}{1120}
\newcommand{\Win}{293}
\newcommand{\Loss}{35}
\newcommand{\SmallCap}{64}

\newcommand{\CrossCount}{6}

\newcommand{\CapA}{128}
\newcommand{\CapB}{256}

\newcommand{\CapD}{512}
\newcommand{\CapE}{768}
\newcommand{\CapF}{1024}

\newcommand{\ExpertNote}{Only $\MoEN/\NItems$ questions were processed. This subset follows processing order and may differ systematically from the full panel. We use it only to assess extraction sensitivity.}
\newcommand{\VersionTorch}{2.9.1+cu129}
\newcommand{\VersionTransformers}{5.27.1}
\newcommand{\VersionNumpy}{2.4.2}
\newcommand{\VersionScipy}{1.17.1}

\newcommand{\CellAS}{\ensuremath{9.02\mathrm{e}{-}5}}
\newcommand{\Adjusted}{\CellAS{}}

\newcommand{\JumpLo}{0.261}
\newcommand{\JumpHi}{0.394}

\newcommand{\SplitLo}{384}
\newcommand{\SplitHi}{512}
\newcommand{\LogisticLo}{11.1}
\newcommand{\LogisticHi}{37.5}

\newcommand{\TailLo}{0.013}
\newcommand{\TailHi}{0.194}
\newcommand{\TruncLo}{0.025}
\newcommand{\TruncHi}{0.450}
\newcommand{\ResidualLo}{0.000}
\newcommand{\ResidualHi}{0.196}
\newcommand{\ModelA}{Gemma-4-E2B}

\newcommand{\ModelB}{Gemma-4-E4B}

\newcommand{\ModelBEOSA}{0.000}

\newcommand{\ModelBAccD}{0.506}

\newcommand{\ModelBAccF}{0.519}
\newcommand{\ModelBEOSF}{0.706}

\newcommand{\ModelC}{Gemma-4-12B}

\newcommand{\ModelD}{MiniCPM5-2B}
\newcommand{\ModelDAccA}{0.263}

\newcommand{\ModelDAccB}{0.475}

\newcommand{\ModelE}{Qwen3.5-2B}

\newcommand{\ModelF}{Qwen3.5-4B}

\newcommand{\ModelFAccD}{0.575}

\newcommand{\ModelFAccF}{0.769}

\newcommand{\ModelG}{Qwen3.5-9B}

\newcommand{\HighCut}{0.525}

\newcommand{\CellHF}{39}
\newcommand{\CellHG}{11}
\newcommand{\CellHH}{0.175}
\newcommand{\CellHI}{\ensuremath{9.02\mathrm{e}{-}5}}
\newcommand{\CellHJ}{\ensuremath{9.02\mathrm{e}{-}5}}
\newcommand{\CellHK}{5.81}
\newcommand{\CellHL}{1.06}
\newcommand{\CellHM}{2.57}
\newcommand{\CellHN}{27.11}
\newcommand{\CellHO}{35.35}
\newcommand{\CellHP}{0.88}
\newcommand{\CellHQ}{5.53}
\newcommand{\CellHR}{0.61}
\newcommand{\CellHS}{1.49}
\newcommand{\CellHT}{14.32}
\newcommand{\CellHU}{16.56}
\newcommand{\CellHV}{-1.03}
\newcommand{\CellHW}{128}
\newcommand{\CellHX}{0.125}
\newcommand{\CellHY}{0.125}
\newcommand{\CellHZ}{0.000}
\newcommand{\CellIA}{0.487}
\newcommand{\CellIB}{0.487}
\newcommand{\CellIC}{0}
\newcommand{\CellID}{0}
\newcommand{\CellIE}{1.000}
\newcommand{\CellIF}{256}
\newcommand{\CellIG}{0.300}
\newcommand{\CellIH}{0.300}
\newcommand{\CellII}{0.000}
\newcommand{\CellIJ}{0.525}
\newcommand{\CellIK}{0.525}
\newcommand{\CellIL}{0}
\newcommand{\CellIM}{0}
\newcommand{\CellIN}{1.000}
\newcommand{\CellIO}{384}
\newcommand{\CellIP}{0.425}
\newcommand{\CellIQ}{0.412}
\newcommand{\CellIR}{0.056}
\newcommand{\CellIS}{0.444}
\newcommand{\CellIT}{0.464}
\newcommand{\CellIU}{0}
\newcommand{\CellIV}{2}
\newcommand{\CellIW}{0.500}
\newcommand{\CellIX}{512}
\newcommand{\CellIY}{0.537}
\newcommand{\CellIZ}{0.475}
\newcommand{\CellJA}{0.200}
\newcommand{\CellJB}{0.338}
\newcommand{\CellJC}{0.414}
\newcommand{\CellJD}{1}
\newcommand{\CellJE}{11}
\newcommand{\CellJF}{0.006}
\newcommand{\CellJG}{768}
\newcommand{\CellJH}{0.600}
\newcommand{\CellJI}{0.494}
\newcommand{\CellJJ}{0.444}
\newcommand{\CellJK}{0.231}
\newcommand{\CellJL}{0.360}
\newcommand{\CellJM}{7}
\newcommand{\CellJN}{24}
\newcommand{\CellJO}{0.003}
\newcommand{\CellJP}{1024}
\newcommand{\CellJQ}{0.681}
\newcommand{\CellJR}{0.512}
\newcommand{\CellJS}{0.631}
\newcommand{\CellJT}{0.156}
\newcommand{\CellJU}{0.322}
\newcommand{\CellJV}{5}
\newcommand{\CellJW}{32}
\newcommand{\CellJX}{\ensuremath{7.43\mathrm{e}{-}6}}

\newcommand{\CellKG}{48}
\newcommand{\CellKH}{9}
\newcommand{\CellKI}{0.244}
\newcommand{\CellKJ}{\ensuremath{1.52\mathrm{e}{-}7}}
\newcommand{\CellKK}{\ensuremath{3.70\mathrm{e}{-}7}}
\newcommand{\CellKL}{6.02}
\newcommand{\CellKM}{0.48}
\newcommand{\CellKN}{1.17}
\newcommand{\CellKO}{41.72}
\newcommand{\CellKP}{24.79}
\newcommand{\CellKQ}{17.89}
\newcommand{\CellKR}{5.84}
\newcommand{\CellKS}{0.44}
\newcommand{\CellKT}{1.06}
\newcommand{\CellKU}{14.32}
\newcommand{\CellKV}{12.07}
\newcommand{\CellKW}{2.58}
\newcommand{\CellKX}{128}
\newcommand{\CellKY}{0.169}
\newcommand{\CellKZ}{0.169}
\newcommand{\CellLA}{0.000}
\newcommand{\CellLB}{0.037}
\newcommand{\CellLC}{0.037}
\newcommand{\CellLD}{0}
\newcommand{\CellLE}{0}
\newcommand{\CellLF}{1.000}
\newcommand{\CellLG}{256}
\newcommand{\CellLH}{0.263}
\newcommand{\CellLI}{0.263}
\newcommand{\CellLJ}{0.000}
\newcommand{\CellLK}{0.013}
\newcommand{\CellLL}{0.013}
\newcommand{\CellLM}{0}
\newcommand{\CellLN}{0}
\newcommand{\CellLO}{1.000}
\newcommand{\CellLP}{384}
\newcommand{\CellLQ}{0.394}
\newcommand{\CellLR}{0.362}
\newcommand{\CellLS}{0.100}
\newcommand{\CellLT}{0.031}
\newcommand{\CellLU}{0.035}
\newcommand{\CellLV}{0}
\newcommand{\CellLW}{5}
\newcommand{\CellLX}{0.062}
\newcommand{\CellLY}{512}
\newcommand{\CellLZ}{0.588}
\newcommand{\CellMA}{0.506}
\newcommand{\CellMB}{0.250}
\newcommand{\CellMC}{0.019}
\newcommand{\CellMD}{0.025}
\newcommand{\CellME}{0}
\newcommand{\CellMF}{13}
\newcommand{\CellMG}{\ensuremath{2.44\mathrm{e}{-}4}}
\newcommand{\CellMH}{768}
\newcommand{\CellMI}{0.681}
\newcommand{\CellMJ}{0.519}
\newcommand{\CellMK}{0.544}
\newcommand{\CellML}{0.000}
\newcommand{\CellMM}{0.000}
\newcommand{\CellMN}{0}
\newcommand{\CellMO}{26}
\newcommand{\CellMP}{\ensuremath{2.98\mathrm{e}{-}8}}
\newcommand{\CellMQ}{1024}
\newcommand{\CellMR}{0.725}
\newcommand{\CellMS}{0.519}
\newcommand{\CellMT}{0.706}
\newcommand{\CellMU}{0.013}
\newcommand{\CellMV}{0.000}
\newcommand{\CellMW}{2}
\newcommand{\CellMX}{35}
\newcommand{\CellMY}{\ensuremath{1.02\mathrm{e}{-}8}}

\newcommand{\CellNH}{40}
\newcommand{\CellNI}{5}
\newcommand{\CellNJ}{0.219}
\newcommand{\CellNK}{\ensuremath{7.88\mathrm{e}{-}8}}
\newcommand{\CellNL}{\ensuremath{3.15\mathrm{e}{-}7}}
\newcommand{\CellNM}{5.70}
\newcommand{\CellNN}{0.52}
\newcommand{\CellNO}{1.25}
\newcommand{\CellNP}{21.65}
\newcommand{\CellNQ}{13.73}
\newcommand{\CellNR}{1.28}
\newcommand{\CellNS}{5.67}
\newcommand{\CellNT}{0.50}
\newcommand{\CellNU}{1.21}
\newcommand{\CellNV}{18.91}
\newcommand{\CellNW}{11.15}
\newcommand{\CellNX}{0.62}
\newcommand{\CellNY}{128}
\newcommand{\CellNZ}{0.300}
\newcommand{\CellOA}{0.300}
\newcommand{\CellOB}{0.000}
\newcommand{\CellOC}{0.138}
\newcommand{\CellOD}{0.138}
\newcommand{\CellOE}{0}
\newcommand{\CellOF}{0}
\newcommand{\CellOG}{1.000}
\newcommand{\CellOH}{256}
\newcommand{\CellOI}{0.450}
\newcommand{\CellOJ}{0.450}
\newcommand{\CellOK}{0.062}
\newcommand{\CellOL}{0.163}
\newcommand{\CellOM}{0.167}
\newcommand{\CellON}{0}
\newcommand{\CellOO}{0}
\newcommand{\CellOP}{1.000}
\newcommand{\CellOQ}{384}
\newcommand{\CellOR}{0.606}
\newcommand{\CellOS}{0.600}
\newcommand{\CellOT}{0.244}
\newcommand{\CellOU}{0.119}
\newcommand{\CellOV}{0.140}
\newcommand{\CellOW}{0}
\newcommand{\CellOX}{1}
\newcommand{\CellOY}{1.000}
\newcommand{\CellOZ}{512}
\newcommand{\CellPA}{0.681}
\newcommand{\CellPB}{0.669}
\newcommand{\CellPC}{0.550}
\newcommand{\CellPD}{0.087}
\newcommand{\CellPE}{0.097}
\newcommand{\CellPF}{3}
\newcommand{\CellPG}{5}
\newcommand{\CellPH}{0.727}
\newcommand{\CellPI}{768}
\newcommand{\CellPJ}{0.738}
\newcommand{\CellPK}{0.700}
\newcommand{\CellPL}{0.806}
\newcommand{\CellPM}{0.181}
\newcommand{\CellPN}{0.226}
\newcommand{\CellPO}{4}
\newcommand{\CellPP}{10}
\newcommand{\CellPQ}{0.180}
\newcommand{\CellPR}{1024}
\newcommand{\CellPS}{0.731}
\newcommand{\CellPT}{0.713}
\newcommand{\CellPU}{0.931}
\newcommand{\CellPV}{0.200}
\newcommand{\CellPW}{0.091}
\newcommand{\CellPX}{11}
\newcommand{\CellPY}{14}
\newcommand{\CellPZ}{0.690}

\newcommand{\CellQI}{34}
\newcommand{\CellQJ}{3}
\newcommand{\CellQK}{0.194}
\newcommand{\CellQL}{\ensuremath{1.23\mathrm{e}{-}7}}
\newcommand{\CellQM}{\ensuremath{3.70\mathrm{e}{-}7}}
\newcommand{\CellQN}{5.19}
\newcommand{\CellQO}{1.05}
\newcommand{\CellQP}{2.53}
\newcommand{\CellQQ}{16.75}
\newcommand{\CellQR}{18.97}
\newcommand{\CellQS}{-1.96}
\newcommand{\CellQT}{5.47}
\newcommand{\CellQU}{0.86}
\newcommand{\CellQV}{2.09}
\newcommand{\CellQW}{23.08}
\newcommand{\CellQX}{23.01}
\newcommand{\CellQY}{-1.41}
\newcommand{\CellQZ}{128}
\newcommand{\CellRA}{0.263}
\newcommand{\CellRB}{0.263}
\newcommand{\CellRC}{0.025}
\newcommand{\CellRD}{0.050}
\newcommand{\CellRE}{0.051}
\newcommand{\CellRF}{0}
\newcommand{\CellRG}{0}
\newcommand{\CellRH}{1.000}
\newcommand{\CellRI}{256}
\newcommand{\CellRJ}{0.475}
\newcommand{\CellRK}{0.475}
\newcommand{\CellRL}{0.256}
\newcommand{\CellRM}{0.094}
\newcommand{\CellRN}{0.050}
\newcommand{\CellRO}{3}
\newcommand{\CellRP}{3}
\newcommand{\CellRQ}{1.000}
\newcommand{\CellRR}{384}
\newcommand{\CellRS}{0.594}
\newcommand{\CellRT}{0.613}
\newcommand{\CellRU}{0.438}
\newcommand{\CellRV}{0.212}
\newcommand{\CellRW}{0.100}
\newcommand{\CellRX}{8}
\newcommand{\CellRY}{5}
\newcommand{\CellRZ}{0.581}
\newcommand{\CellSA}{512}
\newcommand{\CellSB}{0.619}
\newcommand{\CellSC}{0.669}
\newcommand{\CellSD}{0.625}
\newcommand{\CellSE}{0.312}
\newcommand{\CellSF}{0.100}
\newcommand{\CellSG}{16}
\newcommand{\CellSH}{8}
\newcommand{\CellSI}{0.152}
\newcommand{\CellSJ}{768}
\newcommand{\CellSK}{0.675}
\newcommand{\CellSL}{0.731}
\newcommand{\CellSM}{0.725}
\newcommand{\CellSN}{0.356}
\newcommand{\CellSO}{0.205}
\newcommand{\CellSP}{17}
\newcommand{\CellSQ}{8}
\newcommand{\CellSR}{0.108}
\newcommand{\CellSS}{1024}
\newcommand{\CellST}{0.706}
\newcommand{\CellSU}{0.756}
\newcommand{\CellSV}{0.762}
\newcommand{\CellSW}{0.456}
\newcommand{\CellSX}{0.263}
\newcommand{\CellSY}{19}
\newcommand{\CellSZ}{11}
\newcommand{\CellTA}{0.200}

\newcommand{\CellTJ}{44}
\newcommand{\CellTK}{4}
\newcommand{\CellTL}{0.250}
\newcommand{\CellTM}{\ensuremath{1.51\mathrm{e}{-}9}}
\newcommand{\CellTN}{\ensuremath{7.57\mathrm{e}{-}9}}
\newcommand{\CellTO}{5.78}
\newcommand{\CellTP}{0.64}
\newcommand{\CellTQ}{1.55}
\newcommand{\CellTR}{21.41}
\newcommand{\CellTS}{26.13}
\newcommand{\CellTT}{0.97}
\newcommand{\CellTU}{5.87}
\newcommand{\CellTV}{0.75}
\newcommand{\CellTW}{1.82}
\newcommand{\CellTX}{27.90}
\newcommand{\CellTY}{34.54}
\newcommand{\CellTZ}{3.09}
\newcommand{\CellUA}{128}
\newcommand{\CellUB}{0.087}
\newcommand{\CellUC}{0.087}
\newcommand{\CellUD}{0.000}
\newcommand{\CellUE}{0.263}
\newcommand{\CellUF}{0.263}
\newcommand{\CellUG}{0}
\newcommand{\CellUH}{0}
\newcommand{\CellUI}{1.000}
\newcommand{\CellUJ}{256}
\newcommand{\CellUK}{0.237}
\newcommand{\CellUL}{0.237}
\newcommand{\CellUM}{0.031}
\newcommand{\CellUN}{0.194}
\newcommand{\CellUO}{0.187}
\newcommand{\CellUP}{1}
\newcommand{\CellUQ}{1}
\newcommand{\CellUR}{1.000}
\newcommand{\CellUS}{384}
\newcommand{\CellUT}{0.350}
\newcommand{\CellUU}{0.375}
\newcommand{\CellUV}{0.144}
\newcommand{\CellUW}{0.244}
\newcommand{\CellUX}{0.226}
\newcommand{\CellUY}{5}
\newcommand{\CellUZ}{1}
\newcommand{\CellVA}{0.219}
\newcommand{\CellVB}{512}
\newcommand{\CellVC}{0.475}
\newcommand{\CellVD}{0.487}
\newcommand{\CellVE}{0.256}
\newcommand{\CellVF}{0.250}
\newcommand{\CellVG}{0.218}
\newcommand{\CellVH}{4}
\newcommand{\CellVI}{2}
\newcommand{\CellVJ}{0.688}
\newcommand{\CellVK}{768}
\newcommand{\CellVL}{0.537}
\newcommand{\CellVM}{0.581}
\newcommand{\CellVN}{0.469}
\newcommand{\CellVO}{0.381}
\newcommand{\CellVP}{0.400}
\newcommand{\CellVQ}{10}
\newcommand{\CellVR}{3}
\newcommand{\CellVS}{0.092}
\newcommand{\CellVT}{1024}
\newcommand{\CellVU}{0.537}
\newcommand{\CellVV}{0.619}
\newcommand{\CellVW}{0.550}
\newcommand{\CellVX}{0.412}
\newcommand{\CellVY}{0.431}
\newcommand{\CellVZ}{17}
\newcommand{\CellWA}{4}
\newcommand{\CellWB}{0.007}

\newcommand{\CellWK}{50}
\newcommand{\CellWL}{2}
\newcommand{\CellWM}{0.300}
\newcommand{\CellWN}{\ensuremath{6.12\mathrm{e}{-}13}}
\newcommand{\CellWO}{\ensuremath{4.29\mathrm{e}{-}12}}
\newcommand{\CellWP}{5.94}
\newcommand{\CellWQ}{0.49}
\newcommand{\CellWR}{1.18}
\newcommand{\CellWS}{24.06}
\newcommand{\CellWT}{20.99}
\newcommand{\CellWU}{7.44}
\newcommand{\CellWV}{6.07}
\newcommand{\CellWW}{0.52}
\newcommand{\CellWX}{1.27}
\newcommand{\CellWY}{42.66}
\newcommand{\CellWZ}{37.46}
\newcommand{\CellXA}{23.82}
\newcommand{\CellXB}{128}
\newcommand{\CellXC}{0.194}
\newcommand{\CellXD}{0.194}
\newcommand{\CellXE}{0.000}
\newcommand{\CellXF}{0.006}
\newcommand{\CellXG}{0.006}
\newcommand{\CellXH}{0}
\newcommand{\CellXI}{0}
\newcommand{\CellXJ}{1.000}
\newcommand{\CellXK}{256}
\newcommand{\CellXL}{0.275}
\newcommand{\CellXM}{0.275}
\newcommand{\CellXN}{0.044}
\newcommand{\CellXO}{0.025}
\newcommand{\CellXP}{0.026}
\newcommand{\CellXQ}{1}
\newcommand{\CellXR}{1}
\newcommand{\CellXS}{1.000}
\newcommand{\CellXT}{384}
\newcommand{\CellXU}{0.431}
\newcommand{\CellXV}{0.438}
\newcommand{\CellXW}{0.200}
\newcommand{\CellXX}{0.056}
\newcommand{\CellXY}{0.023}
\newcommand{\CellXZ}{4}
\newcommand{\CellYA}{3}
\newcommand{\CellYB}{1.000}
\newcommand{\CellYC}{512}
\newcommand{\CellYD}{0.537}
\newcommand{\CellYE}{0.575}
\newcommand{\CellYF}{0.338}
\newcommand{\CellYG}{0.138}
\newcommand{\CellYH}{0.038}
\newcommand{\CellYI}{8}
\newcommand{\CellYJ}{2}
\newcommand{\CellYK}{0.109}
\newcommand{\CellYL}{768}
\newcommand{\CellYM}{0.644}
\newcommand{\CellYN}{0.744}
\newcommand{\CellYO}{0.644}
\newcommand{\CellYP}{0.294}
\newcommand{\CellYQ}{0.140}
\newcommand{\CellYR}{18}
\newcommand{\CellYS}{2}
\newcommand{\CellYT}{\ensuremath{4.02\mathrm{e}{-}4}}
\newcommand{\CellYU}{1024}
\newcommand{\CellYV}{0.644}
\newcommand{\CellYW}{0.769}
\newcommand{\CellYX}{0.775}
\newcommand{\CellYY}{0.400}
\newcommand{\CellYZ}{0.139}
\newcommand{\CellZA}{25}
\newcommand{\CellZB}{5}
\newcommand{\CellZC}{\ensuremath{3.25\mathrm{e}{-}4}}

\newcommand{\CellZL}{38}
\newcommand{\CellZM}{1}
\newcommand{\CellZN}{0.231}
\newcommand{\CellZO}{\ensuremath{1.46\mathrm{e}{-}10}}
\newcommand{\CellZP}{\ensuremath{8.73\mathrm{e}{-}10}}
\newcommand{\CellZQ}{6.03}
\newcommand{\CellZR}{0.59}
\newcommand{\CellZS}{1.43}
\newcommand{\CellZT}{23.21}
\newcommand{\CellZU}{13.36}
\newcommand{\CellZV}{5.18}
\newcommand{\CellZW}{6.12}
\newcommand{\CellZX}{0.59}
\newcommand{\CellZY}{1.44}
\newcommand{\CellZZ}{33.71}
\newcommand{\CellAAA}{24.99}
\newcommand{\CellAAB}{15.01}
\newcommand{\CellAAC}{128}
\newcommand{\CellAAD}{0.231}
\newcommand{\CellAAE}{0.231}
\newcommand{\CellAAF}{0.000}
\newcommand{\CellAAG}{0.031}
\newcommand{\CellAAH}{0.031}
\newcommand{\CellAAI}{0}
\newcommand{\CellAAJ}{0}
\newcommand{\CellAAK}{1.000}
\newcommand{\CellAAL}{256}
\newcommand{\CellAAM}{0.331}
\newcommand{\CellAAN}{0.338}
\newcommand{\CellAAO}{0.025}
\newcommand{\CellAAP}{0.069}
\newcommand{\CellAAQ}{0.051}
\newcommand{\CellAAR}{1}
\newcommand{\CellAAS}{0}
\newcommand{\CellAAT}{1.000}
\newcommand{\CellAAU}{384}
\newcommand{\CellAAV}{0.406}
\newcommand{\CellAAW}{0.425}
\newcommand{\CellAAX}{0.138}
\newcommand{\CellAAY}{0.131}
\newcommand{\CellAAZ}{0.094}
\newcommand{\CellABA}{3}
\newcommand{\CellABB}{0}
\newcommand{\CellABC}{0.250}
\newcommand{\CellABD}{512}
\newcommand{\CellABE}{0.550}
\newcommand{\CellABF}{0.569}
\newcommand{\CellABG}{0.237}
\newcommand{\CellABH}{0.194}
\newcommand{\CellABI}{0.090}
\newcommand{\CellABJ}{3}
\newcommand{\CellABK}{0}
\newcommand{\CellABL}{0.250}
\newcommand{\CellABM}{768}
\newcommand{\CellABN}{0.644}
\newcommand{\CellABO}{0.731}
\newcommand{\CellABP}{0.519}
\newcommand{\CellABQ}{0.338}
\newcommand{\CellABR}{0.091}
\newcommand{\CellABS}{14}
\newcommand{\CellABT}{0}
\newcommand{\CellABU}{\ensuremath{1.22\mathrm{e}{-}4}}
\newcommand{\CellABV}{1024}
\newcommand{\CellABW}{0.662}
\newcommand{\CellABX}{0.750}
\newcommand{\CellABY}{0.650}
\newcommand{\CellABZ}{0.456}
\newcommand{\CellACA}{0.196}
\newcommand{\CellACB}{15}
\newcommand{\CellACC}{1}
\newcommand{\CellACD}{\ensuremath{5.19\mathrm{e}{-}4}}
\newcommand{\TransferGrid}{64, 128, 256, 384, 512, 768, 1024}
\newcommand{\NumericCount}{109}
\newcommand{\BootSeed}{2026}
\newcommand{\RefitN}{500}
\newcommand{\Charges}{1836, 5296, 8309, 10523, 2933, 3846, 3180, 2555}

\newcommand{\CellACK}{MiniCPM5-2B}
\newcommand{\CellACL}{1.23 / 0.57883}
\newcommand{\CellACM}{1.42 / 0.57887}
\newcommand{\CellACN}{3.92 / 0.58205}
\newcommand{\CellACO}{3.69 / 0.58137}
\newcommand{\CellACP}{8.93 / 0.59588}
\newcommand{\CellACQ}{7.92 / 0.61697}
\newcommand{\CellACR}{[-0.0010, +0.0067]}
\newcommand{\CellACS}{[+0.0001, +0.0054]}
\newcommand{\CellACT}{[+0.0095, +0.0245]}
\newcommand{\CellACU}{[+0.0095, +0.6225]}
\newcommand{\CellACV}{[-0.0004, +0.0052]}
\newcommand{\CellACW}{[-0.0010, +0.0028]}
\newcommand{\CellACX}{[-0.0015, +0.0225]}
\newcommand{\CellACY}{+0.0148}
\newcommand{\CellACZ}{+0.3551}
\newcommand{\CellADA}{+0.0017}
\newcommand{\CellADB}{-0.0021}
\newcommand{\CellADC}{+0.0079}
\newcommand{\CellADD}{+0.0017}
\newcommand{\CellADE}{Qwen3.5-4B}
\newcommand{\CellADF}{1.67 / 0.58161}
\newcommand{\CellADG}{4.67 / 0.59119}
\newcommand{\CellADH}{6.63 / 0.60249}
\newcommand{\CellADI}{3.19 / 0.58383}
\newcommand{\CellADJ}{12.12 / 0.61243}
\newcommand{\CellADK}{8.80 / 1.18842}
\newcommand{\CellADL}{[-0.0025, +0.0068]}
\newcommand{\CellADM}{[-0.0056, +0.0050]}
\newcommand{\CellADN}{[+0.0144, +0.0447]}
\newcommand{\CellADO}{[+0.0279, +0.7987]}
\newcommand{\CellADP}{[-0.0053, +0.0048]}
\newcommand{\CellADQ}{[-0.0028, +0.0182]}
\newcommand{\CellADR}{[+0.0010, +0.6704]}
\newcommand{\CellADS}{+0.0297}
\newcommand{\CellADT}{+0.3777}
\newcommand{\CellADU}{-0.0000}
\newcommand{\CellADV}{+0.0119}
\newcommand{\CellADW}{+0.4700}
\newcommand{\CellADX}{+0.0004}
\newcommand{\CellADY}{Gemma-4-E4B}
\newcommand{\CellADZ}{2.26 / 0.64804}
\newcommand{\CellAEA}{2.63 / 0.64854}
\newcommand{\CellAEB}{4.82 / 0.65479}
\newcommand{\CellAEC}{3.13 / 0.64928}
\newcommand{\CellAED}{7.73 / 0.66068}
\newcommand{\CellAEE}{8.80 / 0.66302}
\newcommand{\CellAEF}{[-0.0005, +0.0036]}
\newcommand{\CellAEG}{[-0.0029, +0.0039]}
\newcommand{\CellAEH}{[+0.0004, +0.0181]}
\newcommand{\CellAEI}{[+0.0021, +0.0316]}
\newcommand{\CellAEJ}{[-0.0029, +0.0036]}
\newcommand{\CellAEK}{[-0.0005, +0.0025]}
\newcommand{\CellAEL}{[-0.0026, +0.7506]}
\newcommand{\CellAEM}{+0.0115}
\newcommand{\CellAEN}{+0.0135}
\newcommand{\CellAEO}{+0.0007}
\newcommand{\CellAEP}{+0.0002}
\newcommand{\CellAEQ}{+0.0265}
\newcommand{\CellAER}{+0.0004}
\newcommand{\CellAES}{Qwen3.5-9B}
\newcommand{\CellAET}{4.35 / 0.57926}
\newcommand{\CellAEU}{4.93 / 0.58204}
\newcommand{\CellAEV}{9.14 / 0.61485}
\newcommand{\CellAEW}{3.67 / 0.57828}
\newcommand{\CellAEX}{11.55 / 0.60296}
\newcommand{\CellAEY}{8.59 / 1.01953}
\newcommand{\CellAEZ}{[-0.0052, +0.0031]}
\newcommand{\CellAFA}{[-0.0075, +0.0040]}
\newcommand{\CellAFB}{[+0.0135, +0.0391]}
\newcommand{\CellAFC}{[+0.0409, +0.9180]}
\newcommand{\CellAFD}{[-0.0074, +0.0041]}
\newcommand{\CellAFE}{[-0.0037, +0.0134]}
\newcommand{\CellAFF}{[+0.0080, +0.9328]}
\newcommand{\CellAFG}{+0.0246}
\newcommand{\CellAFH}{+0.4450}
\newcommand{\CellAFI}{-0.0025}
\newcommand{\CellAFJ}{+0.0007}
\newcommand{\CellAFK}{+0.0353}
\newcommand{\CellAFL}{-0.0015}
\newcommand{\CellAFM}{Gemma-4-12B}
\newcommand{\CellAFN}{4.57 / 0.63563}
\newcommand{\CellAFO}{2.98 / 0.63277}
\newcommand{\CellAFP}{12.98 / 0.69820}
\newcommand{\CellAFQ}{1.55 / 0.63136}
\newcommand{\CellAFR}{6.88 / 0.64074}
\newcommand{\CellAFS}{9.90 / 0.66747}
\newcommand{\CellAFT}{[-0.0105, +0.0023]}
\newcommand{\CellAFU}{[-0.0130, +0.0010]}
\newcommand{\CellAFV}{[-0.0015, +0.0144]}
\newcommand{\CellAFW}{[+0.0115, +0.6657]}
\newcommand{\CellAFX}{[-0.0133, +0.0008]}
\newcommand{\CellAFY}{[-0.0041, +0.0071]}
\newcommand{\CellAFZ}{[+0.0078, +1.5192]}
\newcommand{\CellAGA}{+0.0027}
\newcommand{\CellAGB}{+0.0497}
\newcommand{\CellAGC}{-0.0055}
\newcommand{\CellAGD}{-0.0001}
\newcommand{\CellAGE}{+0.7770}
\newcommand{\CellAGF}{-0.0052}
\newcommand{\CellAGG}{+0.0205}
\newcommand{\CellAGH}{+0.0152}
\newcommand{\CellAGI}{[+0.0112, +0.0238]}
\newcommand{\CellAGJ}{+0.0017}
\newcommand{\CellAGK}{+0.4511}
\newcommand{\CellAGL}{[+0.0300, +0.4326]}
\newcommand{\CellAGM}{-0.0003}
\newcommand{\CellAGN}{+0.0009}
\newcommand{\CellAGO}{[-0.0026, +0.0018]}
\newcommand{\CellAGP}{-0.0004}
\newcommand{\CellAGQ}{+0.0044}
\newcommand{\CellAGR}{[-0.0011, +0.0054]}
\newcommand{\CellAGS}{-0.0003}
\newcommand{\CellAGT}{+0.0519}
\newcommand{\CellAGU}{[+0.0085, +0.5234]}
\newcommand{\CellAGV}{[-0.0011, +0.0054]}
\newcommand{\CellAGW}{[+0.0085, +0.5234]}
\newcommand{\CellAGX}{+0.0166}
\newcommand{\CellAGY}{+0.2482}
\newcommand{\CellAGZ}{-0.0011}
\newcommand{\CellAHA}{+0.0021}
\newcommand{\CellAHB}{+0.2634}
\newcommand{\CellAHC}{-0.0009}
\newcommand{\CellAHD}{[-0.0026, +0.0032]}
\newcommand{\CellAHE}{[-0.0026, +0.0018]}
\newcommand{\CellAHF}{[+0.0112, +0.0238]}
\newcommand{\CellAHG}{[+0.0300, +0.4326]}
\newcommand{\CellAHH}{[-0.0027, +0.0018]}
\newcommand{\CellAHI}{MiniCPM5-2B}
\newcommand{\CellAHJ}{1.23 / 0.57883}
\newcommand{\CellAHK}{1.42 / 0.57887}
\newcommand{\CellAHL}{3.92 / 0.58205}
\newcommand{\CellAHM}{3.69 / 0.58137}
\newcommand{\CellAHN}{8.93 / 0.59588}
\newcommand{\CellAHO}{7.92 / 0.61697}
\newcommand{\CellAHP}{[-0.0010, +0.0067]}
\newcommand{\CellAHQ}{[+0.0001, +0.0054]}
\newcommand{\CellAHR}{[+0.0095, +0.0245]}
\newcommand{\CellAHS}{[+0.0095, +0.6225]}
\newcommand{\CellAHT}{[-0.0004, +0.0052]}
\newcommand{\CellAHU}{[-0.0010, +0.0028]}
\newcommand{\CellAHV}{[-0.0015, +0.0225]}
\newcommand{\CellAHW}{+0.0148}
\newcommand{\CellAHX}{+0.3551}
\newcommand{\CellAHY}{+0.0017}
\newcommand{\CellAHZ}{-0.0021}
\newcommand{\CellAIA}{+0.0079}
\newcommand{\CellAIB}{+0.0017}
\newcommand{\CellAIC}{Qwen3.5-4B}
\newcommand{\CellAID}{1.67 / 0.58161}
\newcommand{\CellAIE}{4.67 / 0.59119}
\newcommand{\CellAIF}{6.63 / 0.60249}
\newcommand{\CellAIG}{3.19 / 0.58383}
\newcommand{\CellAIH}{12.12 / 0.61243}
\newcommand{\CellAII}{8.80 / 1.18842}
\newcommand{\CellAIJ}{[-0.0025, +0.0068]}
\newcommand{\CellAIK}{[-0.0056, +0.0050]}
\newcommand{\CellAIL}{[+0.0144, +0.0447]}
\newcommand{\CellAIM}{[+0.0279, +0.7987]}
\newcommand{\CellAIN}{[-0.0053, +0.0048]}
\newcommand{\CellAIO}{[-0.0028, +0.0182]}
\newcommand{\CellAIP}{[+0.0010, +0.6704]}
\newcommand{\CellAIQ}{+0.0297}
\newcommand{\CellAIR}{+0.3777}
\newcommand{\CellAIS}{-0.0000}
\newcommand{\CellAIT}{+0.0119}
\newcommand{\CellAIU}{+0.4700}
\newcommand{\CellAIV}{+0.0004}
\newcommand{\CellAIW}{Gemma-4-E4B}
\newcommand{\CellAIX}{2.33 / 0.62366}
\newcommand{\CellAIY}{2.18 / 0.62358}
\newcommand{\CellAIZ}{4.89 / 0.62906}
\newcommand{\CellAJA}{3.85 / 0.62610}
\newcommand{\CellAJB}{10.39 / 0.64647}
\newcommand{\CellAJC}{8.80 / 0.64532}
\newcommand{\CellAJD}{[-0.0004, +0.0061]}
\newcommand{\CellAJE}{[-0.0008, +0.0052]}
\newcommand{\CellAJF}{[+0.0138, +0.0361]}
\newcommand{\CellAJG}{[+0.0023, +0.0624]}
\newcommand{\CellAJH}{[-0.0010, +0.0051]}
\newcommand{\CellAJI}{[-0.0016, +0.0042]}
\newcommand{\CellAJJ}{[-0.0041, +0.3961]}
\newcommand{\CellAJK}{+0.0228}
\newcommand{\CellAJL}{+0.0210}
\newcommand{\CellAJM}{+0.0029}
\newcommand{\CellAJN}{-0.0001}
\newcommand{\CellAJO}{+0.0060}
\newcommand{\CellAJP}{+0.0029}
\newcommand{\CellAJQ}{Qwen3.5-9B}
\newcommand{\CellAJR}{4.35 / 0.57926}
\newcommand{\CellAJS}{4.93 / 0.58204}
\newcommand{\CellAJT}{9.14 / 0.61485}
\newcommand{\CellAJU}{3.67 / 0.57828}
\newcommand{\CellAJV}{11.55 / 0.60296}
\newcommand{\CellAJW}{8.59 / 1.01953}
\newcommand{\CellAJX}{[-0.0052, +0.0031]}
\newcommand{\CellAJY}{[-0.0075, +0.0040]}
\newcommand{\CellAJZ}{[+0.0135, +0.0391]}
\newcommand{\CellAKA}{[+0.0409, +0.9180]}
\newcommand{\CellAKB}{[-0.0074, +0.0041]}
\newcommand{\CellAKC}{[-0.0037, +0.0134]}
\newcommand{\CellAKD}{[+0.0080, +0.9328]}
\newcommand{\CellAKE}{+0.0246}
\newcommand{\CellAKF}{+0.4450}
\newcommand{\CellAKG}{-0.0025}
\newcommand{\CellAKH}{+0.0007}
\newcommand{\CellAKI}{+0.0353}
\newcommand{\CellAKJ}{-0.0015}
\newcommand{\CellAKK}{Gemma-4-12B}
\newcommand{\CellAKL}{3.89 / 0.59356}
\newcommand{\CellAKM}{5.00 / 0.59606}
\newcommand{\CellAKN}{10.33 / 0.62289}
\newcommand{\CellAKO}{1.34 / 0.59056}
\newcommand{\CellAKP}{8.47 / 0.60661}
\newcommand{\CellAKQ}{10.37 / 1.29245}
\newcommand{\CellAKR}{[-0.0080, +0.0027]}
\newcommand{\CellAKS}{[-0.0084, +0.0015]}
\newcommand{\CellAKT}{[+0.0057, +0.0214]}
\newcommand{\CellAKU}{[+0.0300, +0.7723]}
\newcommand{\CellAKV}{[-0.0091, +0.0013]}
\newcommand{\CellAKW}{[-0.0026, +0.0079]}
\newcommand{\CellAKX}{[+0.0075, +1.3455]}
\newcommand{\CellAKY}{+0.0094}
\newcommand{\CellAKZ}{+0.4411}
\newcommand{\CellALA}{-0.0044}
\newcommand{\CellALB}{-0.0037}
\newcommand{\CellALC}{+0.7771}
\newcommand{\CellALD}{-0.0039}
\newcommand{\CellALE}{-0.0002}
\newcommand{\CellALF}{+0.0019}
\newcommand{\CellALG}{[-0.0020, +0.0024]}
\newcommand{\CellALH}{[-0.0011, +0.0056]}
\newcommand{\CellALI}{[+0.0069, +0.4105]}
\newcommand{\CellALJ}{+0.0202}
\newcommand{\CellALK}{+0.3280}
\newcommand{\CellALL}{-0.0004}
\newcommand{\CellALM}{+0.0013}
\newcommand{\CellALN}{+0.2593}
\newcommand{\CellALO}{-0.0001}
\newcommand{\CellALP}{[-0.0021, +0.0038]}
\newcommand{\CellALQ}{[-0.0020, +0.0024]}
\newcommand{\CellALR}{[+0.0151, +0.0283]}
\newcommand{\CellALS}{[+0.0409, +0.5289]}
\newcommand{\CellALT}{[-0.0021, +0.0022]}

\newcommand{\CellALV}{MiniCPM5-2B}
\newcommand{\CellALW}{3.53 / 0.44821}
\newcommand{\CellALX}{3.19 / 0.44740}
\newcommand{\CellALY}{3.00 / 0.44695}
\newcommand{\CellALZ}{3.24 / 0.44753}
\newcommand{\CellAMA}{9.53 / 0.46582}
\newcommand{\CellAMB}{5.76 / 0.84324}
\newcommand{\CellAMC}{[-0.0022, +0.0020]}
\newcommand{\CellAMD}{[-0.0120, +0.0013]}
\newcommand{\CellAME}{[+0.0049, +0.0281]}
\newcommand{\CellAMF}{[-0.0029, +0.5037]}
\newcommand{\CellAMG}{[-0.0128, +0.0003]}
\newcommand{\CellAMH}{[-0.0021, +0.0111]}
\newcommand{\CellAMI}{[-0.0136, +0.0012]}
\newcommand{\CellAMJ}{+0.0178}
\newcommand{\CellAMK}{+0.1784}
\newcommand{\CellAML}{-0.0001}
\newcommand{\CellAMM}{-0.0008}
\newcommand{\CellAMN}{-0.0013}
\newcommand{\CellAMO}{-0.0007}
\newcommand{\CellAMP}{Qwen3.5-4B}
\newcommand{\CellAMQ}{1.11 / 0.45566}
\newcommand{\CellAMR}{1.46 / 0.45577}
\newcommand{\CellAMS}{2.22 / 0.45655}
\newcommand{\CellAMT}{1.83 / 0.45614}
\newcommand{\CellAMU}{9.87 / 0.47690}
\newcommand{\CellAMV}{7.94 / 0.97335}
\newcommand{\CellAMW}{[-0.0010, +0.0016]}
\newcommand{\CellAMX}{[-0.0023, +0.0015]}
\newcommand{\CellAMY}{[+0.0078, +0.0365]}
\newcommand{\CellAMZ}{[+0.3597, +0.7602]}
\newcommand{\CellANA}{[-0.0015, +0.0022]}
\newcommand{\CellANB}{[-0.0011, +0.0023]}
\newcommand{\CellANC}{[-0.0017, +0.0066]}
\newcommand{\CellAND}{+0.0210}
\newcommand{\CellANE}{+0.5183}
\newcommand{\CellANF}{+0.0001}
\newcommand{\CellANG}{+0.0001}
\newcommand{\CellANH}{+0.0015}
\newcommand{\CellANI}{+0.0005}
\newcommand{\CellANJ}{Gemma-4-E4B}
\newcommand{\CellANK}{4.32 / 0.68076}
\newcommand{\CellANL}{4.35 / 0.68082}
\newcommand{\CellANM}{4.51 / 0.68021}
\newcommand{\CellANN}{3.48 / 0.67851}
\newcommand{\CellANO}{4.85 / 0.68174}
\newcommand{\CellANP}{10.92 / 0.70372}
\newcommand{\CellANQ}{[-0.0131, +0.0066]}
\newcommand{\CellANR}{[-0.0140, +0.0035]}
\newcommand{\CellANS}{[-0.0054, +0.0149]}
\newcommand{\CellANT}{[+0.0071, +0.0556]}
\newcommand{\CellANU}{[-0.0129, +0.0065]}
\newcommand{\CellANV}{[-0.0008, +0.0024]}
\newcommand{\CellANW}{[-0.0104, +0.0131]}
\newcommand{\CellANX}{-0.0076}
\newcommand{\CellANY}{+0.0113}
\newcommand{\CellANZ}{-0.0124}
\newcommand{\CellAOA}{+0.0007}
\newcommand{\CellAOB}{-0.0030}
\newcommand{\CellAOC}{-0.0097}
\newcommand{\CellAOD}{+0.0185}
\newcommand{\CellAOE}{+0.0054}
\newcommand{\CellAOF}{[+0.0061, +0.0208]}
\newcommand{\CellAOG}{+0.0020}
\newcommand{\CellAOH}{+0.7767}
\newcommand{\CellAOI}{[+0.1471, +0.3853]}
\newcommand{\CellAOJ}{-0.0012}
\newcommand{\CellAOK}{-0.0005}
\newcommand{\CellAOL}{[-0.0058, +0.0013]}
\newcommand{\CellAOM}{+0.0002}
\newcommand{\CellAON}{-0.0009}
\newcommand{\CellAOO}{[-0.0009, +0.0045]}
\newcommand{\CellAOP}{+0.0001}
\newcommand{\CellAOQ}{-0.0009}
\newcommand{\CellAOR}{[-0.0047, +0.0050]}
\newcommand{\CellAOS}{[-0.0009, +0.0045]}
\newcommand{\CellAOT}{[-0.0047, +0.0050]}
\newcommand{\CellAOU}{+0.0104}
\newcommand{\CellAOV}{+0.2360}
\newcommand{\CellAOW}{-0.0041}
\newcommand{\CellAOX}{-0.0000}
\newcommand{\CellAOY}{-0.0009}
\newcommand{\CellAOZ}{-0.0033}
\newcommand{\CellAPA}{[-0.0041, +0.0022]}
\newcommand{\CellAPB}{[-0.0058, +0.0013]}
\newcommand{\CellAPC}{[+0.0061, +0.0208]}
\newcommand{\CellAPD}{[+0.1471, +0.3853]}
\newcommand{\CellAPE}{[-0.0055, +0.0020]}
\newcommand{\CellAPF}{MiniCPM5-2B}
\newcommand{\CellAPG}{3.53 / 0.44821}
\newcommand{\CellAPH}{3.19 / 0.44740}
\newcommand{\CellAPI}{3.00 / 0.44695}
\newcommand{\CellAPJ}{3.24 / 0.44753}
\newcommand{\CellAPK}{9.53 / 0.46582}
\newcommand{\CellAPL}{5.76 / 0.84324}
\newcommand{\CellAPM}{[-0.0022, +0.0020]}
\newcommand{\CellAPN}{[-0.0120, +0.0013]}
\newcommand{\CellAPO}{[+0.0049, +0.0281]}
\newcommand{\CellAPP}{[-0.0029, +0.5037]}
\newcommand{\CellAPQ}{[-0.0128, +0.0003]}
\newcommand{\CellAPR}{[-0.0021, +0.0111]}
\newcommand{\CellAPS}{[-0.0136, +0.0012]}
\newcommand{\CellAPT}{+0.0178}
\newcommand{\CellAPU}{+0.1784}
\newcommand{\CellAPV}{-0.0001}
\newcommand{\CellAPW}{-0.0008}
\newcommand{\CellAPX}{-0.0013}
\newcommand{\CellAPY}{-0.0007}
\newcommand{\CellAPZ}{Qwen3.5-4B}
\newcommand{\CellAQA}{1.16 / 0.41580}
\newcommand{\CellAQB}{1.73 / 0.41602}
\newcommand{\CellAQC}{2.54 / 0.41700}
\newcommand{\CellAQD}{2.11 / 0.41651}
\newcommand{\CellAQE}{10.13 / 0.43867}
\newcommand{\CellAQF}{7.27 / 0.83877}
\newcommand{\CellAQG}{[-0.0012, +0.0018]}
\newcommand{\CellAQH}{[-0.0029, +0.0015]}
\newcommand{\CellAQI}{[+0.0076, +0.0386]}
\newcommand{\CellAQJ}{[+0.3302, +0.7441]}
\newcommand{\CellAQK}{[-0.0015, +0.0025]}
\newcommand{\CellAQL}{[-0.0012, +0.0027]}
\newcommand{\CellAQM}{[-0.0016, +0.0068]}
\newcommand{\CellAQN}{+0.0223}
\newcommand{\CellAQO}{+0.4240}
\newcommand{\CellAQP}{+0.0003}
\newcommand{\CellAQQ}{+0.0009}
\newcommand{\CellAQR}{+0.0030}
\newcommand{\CellAQS}{+0.0007}
\newcommand{\CellAQT}{Gemma-4-E4B}
\newcommand{\CellAQU}{1.95 / 0.63618}
\newcommand{\CellAQV}{1.46 / 0.63581}
\newcommand{\CellAQW}{5.64 / 0.64344}
\newcommand{\CellAQX}{3.05 / 0.63738}
\newcommand{\CellAQY}{8.16 / 0.65074}
\newcommand{\CellAQZ}{11.65 / 0.69685}
\newcommand{\CellARA}{[-0.0010, +0.0031]}
\newcommand{\CellARB}{[-0.0115, +0.0031]}
\newcommand{\CellARC}{[+0.0007, +0.0324]}
\newcommand{\CellARD}{[+0.0200, +1.1854]}
\newcommand{\CellARE}{[-0.0115, +0.0033]}
\newcommand{\CellARF}{[-0.0013, +0.0036]}
\newcommand{\CellARG}{[-0.0078, +0.0133]}
\newcommand{\CellARH}{+0.0220}
\newcommand{\CellARI}{+0.0566}
\newcommand{\CellARJ}{-0.0005}
\newcommand{\CellARK}{+0.0015}
\newcommand{\CellARL}{+0.0023}
\newcommand{\CellARM}{+0.0005}
\newcommand{\CellARN}{+0.0011}
\newcommand{\CellARO}{-0.0004}
\newcommand{\CellARP}{[-0.0051, +0.0014]}
\newcommand{\CellARQ}{[-0.0010, +0.0046]}
\newcommand{\CellARR}{[-0.0031, +0.0053]}
\newcommand{\CellARS}{+0.0207}
\newcommand{\CellART}{+0.2197}
\newcommand{\CellARU}{-0.0001}
\newcommand{\CellARV}{+0.0005}
\newcommand{\CellARW}{+0.0013}
\newcommand{\CellARX}{+0.0002}
\newcommand{\CellARY}{[-0.0008, +0.0017]}
\newcommand{\CellARZ}{[-0.0051, +0.0014]}
\newcommand{\CellASA}{[+0.0088, +0.0272]}
\newcommand{\CellASB}{[+0.1404, +0.6731]}
\newcommand{\CellASC}{[-0.0051, +0.0014]}
\newcommand{\MathInterior}{320, 448, 640}
\newcommand{\MathExterior}{192, 1536, 2048}
\newcommand{\CellASF}{+0.0354}
\newcommand{\CellASG}{+0.0205}
\newcommand{\CellASH}{+0.0052}
\newcommand{\CellASI}{+0.0179}
\newcommand{\CellASJ}{[+0.0097, +0.0262]}
\newcommand{\CellASK}{[+0.0112, +0.0238]}
\newcommand{\CellASL}{+0.0025}
\newcommand{\CellASM}{+0.0017}
\newcommand{\CellASN}{+0.6754}
\newcommand{\CellASO}{+0.2264}
\newcommand{\CellASP}{[+0.1475, +0.3124]}
\newcommand{\CellASQ}{[+0.0300, +0.4326]}
\newcommand{\CellASR}{-0.0008}
\newcommand{\CellASS}{-0.0003}
\newcommand{\CellAST}{+0.0018}
\newcommand{\CellASU}{+0.0003}
\newcommand{\CellASV}{[-0.0026, +0.0032]}
\newcommand{\CellASW}{[-0.0026, +0.0018]}
\newcommand{\CellASX}{+0.0004}
\newcommand{\CellASY}{-0.0004}
\newcommand{\CellASZ}{+0.0064}
\newcommand{\CellATA}{+0.0020}
\newcommand{\CellATB}{[-0.0026, +0.0070]}
\newcommand{\CellATC}{[-0.0011, +0.0054]}
\newcommand{\CellATD}{+0.1561}
\newcommand{\CellATE}{-0.0003}
\newcommand{\CellATF}{-0.0003}
\newcommand{\CellATG}{+0.0258}
\newcommand{\CellATH}{[+0.0166, +0.0356]}
\newcommand{\CellATI}{[+0.0085, +0.5234]}
\newcommand{\CellATJ}{+0.0394}
\newcommand{\CellATK}{+0.0213}
\newcommand{\CellATL}{+0.0128}
\newcommand{\CellATM}{+0.0215}
\newcommand{\CellATN}{[+0.0119, +0.0312]}
\newcommand{\CellATO}{[+0.0151, +0.0283]}
\newcommand{\CellATP}{+0.0035}
\newcommand{\CellATQ}{+0.0017}
\newcommand{\CellATR}{+1.0792}
\newcommand{\CellATS}{+0.3612}
\newcommand{\CellATT}{[+0.2494, +0.4793]}
\newcommand{\CellATU}{[+0.0409, +0.5289]}
\newcommand{\CellATV}{+0.0018}
\newcommand{\CellATW}{-0.0002}
\newcommand{\CellATX}{+0.0019}
\newcommand{\CellATY}{+0.0009}
\newcommand{\CellATZ}{[-0.0021, +0.0038]}
\newcommand{\CellAUA}{[-0.0020, +0.0024]}
\newcommand{\CellAUB}{+0.0070}
\newcommand{\CellAUC}{-0.0005}
\newcommand{\CellAUD}{+0.0062}
\newcommand{\CellAUE}{+0.0030}
\newcommand{\CellAUF}{[-0.0017, +0.0080]}
\newcommand{\CellAUG}{[-0.0011, +0.0056]}
\newcommand{\CellAUH}{+0.1117}
\newcommand{\CellAUI}{-0.0002}
\newcommand{\CellAUJ}{+0.0011}
\newcommand{\CellAUK}{+0.0189}
\newcommand{\CellAUL}{[+0.0113, +0.0269]}
\newcommand{\CellAUM}{[+0.0069, +0.4105]}
\newcommand{\GsmInterior}{192, 320, 448}
\newcommand{\GsmExterior}{640, 1024}
\newcommand{\OuterNear}{640}
\newcommand{\CellAUQ}{+0.0151}
\newcommand{\CellAUR}{+0.0050}
\newcommand{\CellAUS}{+0.0059}
\newcommand{\CellAUT}{+0.0133}
\newcommand{\CellAUU}{[+0.0041, +0.0218]}
\newcommand{\CellAUV}{[+0.0061, +0.0208]}
\newcommand{\CellAUW}{+0.0086}
\newcommand{\CellAUX}{+0.0283}
\newcommand{\CellAUY}{+1.5250}
\newcommand{\CellAUZ}{+0.3119}
\newcommand{\CellAVA}{[+0.1990, +0.4383]}
\newcommand{\CellAVB}{[+0.1471, +0.3853]}
\newcommand{\CellAVC}{-0.0010}
\newcommand{\CellAVD}{-0.0003}
\newcommand{\CellAVE}{-0.0007}
\newcommand{\CellAVF}{-0.0009}
\newcommand{\CellAVG}{[-0.0041, +0.0022]}
\newcommand{\CellAVH}{[-0.0058, +0.0013]}
\newcommand{\CellAVI}{+0.0000}
\newcommand{\CellAVJ}{-0.0005}
\newcommand{\CellAVK}{-0.0012}
\newcommand{\CellAVL}{-0.0002}
\newcommand{\CellAVM}{[-0.0013, +0.0010]}
\newcommand{\CellAVN}{[-0.0009, +0.0045]}
\newcommand{\CellAVO}{-0.0001}
\newcommand{\CellAVP}{-0.0009}
\newcommand{\CellAVQ}{-0.0010}
\newcommand{\CellAVR}{-0.0003}
\newcommand{\CellAVS}{[-0.0055, +0.0048]}
\newcommand{\CellAVT}{[-0.0047, +0.0050]}
\newcommand{\CellAVU}{+0.0198}
\newcommand{\CellAVV}{+0.0113}
\newcommand{\CellAVW}{+0.0123}
\newcommand{\CellAVX}{+0.0183}
\newcommand{\CellAVY}{[+0.0055, +0.0306]}
\newcommand{\CellAVZ}{[+0.0088, +0.0272]}
\newcommand{\CellAWA}{+0.0145}
\newcommand{\CellAWB}{+0.0447}
\newcommand{\CellAWC}{+1.4062}
\newcommand{\CellAWD}{+0.2929}
\newcommand{\CellAWE}{[+0.1793, +0.4217]}
\newcommand{\CellAWF}{[+0.1404, +0.6731]}
\newcommand{\CellAWG}{+0.0008}
\newcommand{\CellAWH}{-0.0002}
\newcommand{\CellAWI}{-0.0006}
\newcommand{\CellAWJ}{+0.0005}
\newcommand{\CellAWK}{[-0.0008, +0.0017]}
\newcommand{\CellAWL}{[-0.0051, +0.0014]}
\newcommand{\CellAWM}{-0.0000}
\newcommand{\CellAWN}{-0.0006}
\newcommand{\CellAWO}{-0.0015}
\newcommand{\CellAWP}{-0.0003}
\newcommand{\CellAWQ}{[-0.0015, +0.0010]}
\newcommand{\CellAWR}{[-0.0010, +0.0046]}
\newcommand{\CellAWS}{+0.0012}
\newcommand{\CellAWT}{-0.0008}
\newcommand{\CellAWU}{+0.0072}
\newcommand{\CellAWV}{+0.0024}
\newcommand{\CellAWW}{[-0.0028, +0.0077]}
\newcommand{\CellAWX}{[-0.0031, +0.0053]}
\newcommand{\StrictAnchors}{0.225, 0.475, 0.55, 0.54375}
\newcommand{\SensDelta}{0.00057}

\newcommand{\SensBaseR}{4.32}
\newcommand{\SensBaseL}{0.68076}
\newcommand{\SensNarrowR}{4.35}
\newcommand{\SensNarrowL}{0.68082}
\newcommand{\SensStepR}{4.85}
\newcommand{\SensStepL}{0.68174}
\newcommand{\Device}{1$\times$A100-80GB}
\newcommand{\MathSeed}{99}
\newcommand{\PanelSeed}{95}
\newcommand{\TaskSeed}{100}
\newcommand{\DenseTime}{2932}
\newcommand{\Precision}{BF16}
\newcommand{\CellAXN}{Qwen/Qwen3.5-4B}
\newcommand{\CellAXP}{16}
\newcommand{\CellAXQ}{16}
\newcommand{\CellAXR}{16}
\newcommand{\CellAXS}{--}
\newcommand{\CellAXT}{Qwen/Qwen3.5-9B}
\newcommand{\CellAXV}{16}
\newcommand{\CellAXW}{16}
\newcommand{\CellAXX}{--}
\newcommand{\CellAXY}{16}
\newcommand{\CellAXZ}{google/gemma-4-E4B-it}
\newcommand{\CellAYB}{16}
\newcommand{\CellAYC}{16}
\newcommand{\CellAYD}{16}
\newcommand{\CellAYE}{--}
\newcommand{\CellAYF}{google/gemma-4-12B-it}
\newcommand{\CellAYH}{8}
\newcommand{\CellAYI}{8}
\newcommand{\CellAYJ}{--}
\newcommand{\CellAYK}{8}
\newcommand{\CellAYL}{OpenBMB/MiniCPM5-2B}
\newcommand{\CellAYN}{16}
\newcommand{\CellAYO}{16}
\newcommand{\CellAYP}{16}
\newcommand{\CellAYQ}{16}
\newcommand{\CellAYR}{Qwen/Qwen3.5-2B}
\newcommand{\CellAYT}{16}
\newcommand{\CellAYU}{--}
\newcommand{\CellAYV}{--}
\newcommand{\CellAYW}{--}
\newcommand{\CellAYX}{google/gemma-4-E2B-it}
\newcommand{\CellAYZ}{16}
\newcommand{\CellAZA}{--}
\newcommand{\CellAZB}{--}
\newcommand{\CellAZC}{--}
\newcommand{\CellAZD}{google/gemma-4-26B-A4B-it}
\newcommand{\CellAZF}{4}
\newcommand{\CellAZG}{--}
\newcommand{\CellAZH}{--}
\newcommand{\CellAZI}{--}
\newcommand{\ReplayGold}{60}
\newcommand{\CellAZK}{Gemma-4-E2B}
\newcommand{\CellAZL}{32}
\newcommand{\CellAZM}{23}
\newcommand{\CellAZN}{109}
\newcommand{\CellAZO}{106}
\newcommand{\CellAZP}{6}
\newcommand{\CellAZQ}{9}
\newcommand{\CellAZR}{Gemma-4-E4B}
\newcommand{\CellAZS}{34}
\newcommand{\CellAZT}{25}
\newcommand{\CellAZU}{116}
\newcommand{\CellAZV}{108}
\newcommand{\CellAZW}{2}
\newcommand{\CellAZX}{10}
\newcommand{\CellAZY}{Gemma-4-12B}
\newcommand{\CellAZZ}{12}
\newcommand{\CellBAA}{12}
\newcommand{\CellBAB}{119}
\newcommand{\CellBAC}{126}
\newcommand{\CellBAD}{9}
\newcommand{\CellBAE}{2}

\newcommand{\CellBAH}{128}
\newcommand{\CellBAI}{151.3}
\newcommand{\CellBAJ}{19.55}
\newcommand{\CellBAK}{256}
\newcommand{\CellBAL}{275.5}
\newcommand{\CellBAM}{33.39}
\newcommand{\CellBAN}{0.001114}
\newcommand{\CellBAO}{384}
\newcommand{\CellBAP}{386.2}
\newcommand{\CellBAQ}{46.07}
\newcommand{\CellBAR}{0.001146}
\newcommand{\CellBAS}{512}
\newcommand{\CellBAT}{474.9}
\newcommand{\CellBAU}{56.43}
\newcommand{\CellBAV}{0.001168}
\newcommand{\CellBAW}{768}
\newcommand{\CellBAX}{603.0}
\newcommand{\CellBAY}{64.29}
\newcommand{\CellBAZ}{0.000613}
\newcommand{\CellBBA}{1024}
\newcommand{\CellBBB}{686.2}
\newcommand{\CellBBC}{66.25}
\newcommand{\CellBBD}{0.000236}
\newcommand{\CommonShifts}{128, 128, 128}
\newcommand{\Anchors}{256, 384, 512, 1024}
\newcommand{\HeldCaps}{192, 320, 448, 640, 1536, 2048}
\newcommand{\NearCaps}{192, 320, 448, 640}
\newcommand{\TailCaps}{1536 and 2048}
\newcommand{\LastCap}{2048}
\newcommand{\LowCap}{192}

\newcommand{\SeedPanel}{80}
\newcommand{\SeedsUsed}{42, 43, 44}
\newcommand{\BaseSeed}{42}
\newcommand{\BootReps}{10,000}

\newcommand{\DenseNameA}{MiniCPM5-2B}
\newcommand{\DenseNameB}{Qwen3.5-4B}
\newcommand{\MathCells}{5}
\newcommand{\CellBBW}{MATH}
\newcommand{\CellBBX}{MiniCPM5-2B}
\newcommand{\CellBBY}{1.23}
\newcommand{\CellBBZ}{8.93}
\newcommand{\CellBCA}{7.92}
\newcommand{\CellBCB}{3.85}
\newcommand{\CellBCC}{0.57883}
\newcommand{\CellBCD}{0.58169}
\newcommand{\CellBCE}{+0.00286}
\newcommand{\CellBCF}{}
\newcommand{\CellBCG}{}
\newcommand{\CellBCH}{1.23}
\newcommand{\CellBCI}{8.93}
\newcommand{\CellBCJ}{7.92}
\newcommand{\CellBCK}{3.85}
\newcommand{\CellBCL}{0.57883}
\newcommand{\CellBCM}{0.58169}
\newcommand{\CellBCN}{+0.00286}
\newcommand{\CellBCO}{MATH}
\newcommand{\CellBCP}{MiniCPM5-2B}
\newcommand{\CellBCQ}{384/1024/1024}
\newcommand{\CellBCR}{384/1024/1024}
\newcommand{\CellBCS}{3.1/2.5/4.3/3.3}
\newcommand{\CellBCT}{0.848}
\newcommand{\CellBCU}{MATH}
\newcommand{\CellBCV}{Qwen3.5-4B}
\newcommand{\CellBCW}{1.67}
\newcommand{\CellBCX}{12.12}
\newcommand{\CellBCY}{8.80}
\newcommand{\CellBCZ}{3.19}
\newcommand{\CellBDA}{0.58161}
\newcommand{\CellBDB}{0.58382}
\newcommand{\CellBDC}{+0.00221}
\newcommand{\CellBDD}{}
\newcommand{\CellBDE}{}
\newcommand{\CellBDF}{1.67}
\newcommand{\CellBDG}{12.12}
\newcommand{\CellBDH}{8.80}
\newcommand{\CellBDI}{3.19}
\newcommand{\CellBDJ}{0.58161}
\newcommand{\CellBDK}{0.58382}
\newcommand{\CellBDL}{+0.00221}
\newcommand{\CellBDM}{MATH}
\newcommand{\CellBDN}{Qwen3.5-4B}
\newcommand{\CellBDO}{512/512/1024}
\newcommand{\CellBDP}{512/512/384}
\newcommand{\CellBDQ}{3.3/5.7/1.9/1.4}
\newcommand{\CellBDR}{0.762}
\newcommand{\CellBDS}{MATH}
\newcommand{\CellBDT}{Gemma-4-E4B}
\newcommand{\CellBDU}{2.26}
\newcommand{\CellBDV}{7.73}
\newcommand{\CellBDW}{8.80}
\newcommand{\CellBDX}{3.39}
\newcommand{\CellBDY}{0.64804}
\newcommand{\CellBDZ}{0.64963}
\newcommand{\CellBEA}{+0.00159}
\newcommand{\CellBEB}{}
\newcommand{\CellBEC}{}
\newcommand{\CellBED}{2.33}
\newcommand{\CellBEE}{10.39}
\newcommand{\CellBEF}{8.80}
\newcommand{\CellBEG}{4.15}
\newcommand{\CellBEH}{0.62366}
\newcommand{\CellBEI}{0.62659}
\newcommand{\CellBEJ}{+0.00292}
\newcommand{\CellBEK}{MATH}
\newcommand{\CellBEL}{Gemma-4-E4B}
\newcommand{\CellBEM}{512/384/384}
\newcommand{\CellBEN}{512/384/512}
\newcommand{\CellBEO}{2.5/3.8/0.7/3.3}
\newcommand{\CellBEP}{0.818}
\newcommand{\MathSmallGain}{+20.0}
\newcommand{\MathSmallRead}{$58.1/48.8/100.0/68.8$}
\newcommand{\CellBES}{MATH}
\newcommand{\CellBET}{Qwen3.5-9B}
\newcommand{\CellBEU}{4.35}
\newcommand{\CellBEV}{11.55}
\newcommand{\CellBEW}{8.59}
\newcommand{\CellBEX}{3.66}
\newcommand{\CellBEY}{0.57926}
\newcommand{\CellBEZ}{0.57826}
\newcommand{\CellBFA}{-0.00100}
\newcommand{\CellBFB}{}
\newcommand{\CellBFC}{}
\newcommand{\CellBFD}{4.35}
\newcommand{\CellBFE}{11.55}
\newcommand{\CellBFF}{8.59}
\newcommand{\CellBFG}{3.66}
\newcommand{\CellBFH}{0.57926}
\newcommand{\CellBFI}{0.57826}
\newcommand{\CellBFJ}{-0.00100}
\newcommand{\CellBFK}{MATH}
\newcommand{\CellBFL}{Qwen3.5-9B}
\newcommand{\CellBFM}{512/512/1024}
\newcommand{\CellBFN}{512/512/1024}
\newcommand{\CellBFO}{2.6/1.9/1.3/5.2}
\newcommand{\CellBFP}{0.809}
\newcommand{\CellBFQ}{MATH}
\newcommand{\CellBFR}{Gemma-4-12B}
\newcommand{\CellBFS}{4.57}
\newcommand{\CellBFT}{6.88}
\newcommand{\CellBFU}{9.90}
\newcommand{\CellBFV}{1.86}
\newcommand{\CellBFW}{0.63563}
\newcommand{\CellBFX}{0.63156}
\newcommand{\CellBFY}{-0.00408}
\newcommand{\CellBFZ}{}
\newcommand{\CellBGA}{}
\newcommand{\CellBGB}{3.89}
\newcommand{\CellBGC}{8.47}
\newcommand{\CellBGD}{10.37}
\newcommand{\CellBGE}{1.83}
\newcommand{\CellBGF}{0.59356}
\newcommand{\CellBGG}{0.59090}
\newcommand{\CellBGH}{-0.00266}
\newcommand{\CellBGI}{MATH}
\newcommand{\CellBGJ}{Gemma-4-12B}
\newcommand{\CellBGK}{384/512/384}
\newcommand{\CellBGL}{384/512/384}
\newcommand{\CellBGM}{3.6/2.2/1.4/0.0}
\newcommand{\CellBGN}{0.657}
\newcommand{\MathLargeGain}{+7.5}
\newcommand{\MathLargeRead}{$88.1/72.5/100.0/80.0$}
\newcommand{\MathPenalty}{+0.0179}
\newcommand{\CellBGR}{+0.0179 [+0.0097, +0.0262]}
\newcommand{\CellBGS}{+0.2264 [+0.1475, +0.3124]}
\newcommand{\CellBGT}{+0.0003 [-0.0026, +0.0032]}
\newcommand{\CellBGU}{MATH}
\newcommand{\CellBGV}{+0.0215 [+0.0119, +0.0312]}
\newcommand{\CellBGW}{+0.3612 [+0.2494, +0.4793]}
\newcommand{\CellBGX}{+0.0009 [-0.0021, +0.0038]}
\newcommand{\CellBGY}{MATH}
\newcommand{\GsmCells}{3}
\newcommand{\GsmAnchors}{128, 256, 384, 512}
\newcommand{\GsmHeld}{192, 320, 448, 640, 1024}
\newcommand{\GsmLast}{1024}
\newcommand{\GsmSplit}{256}
\newcommand{\CellBHE}{GSM8K}
\newcommand{\CellBHF}{MiniCPM5-2B}
\newcommand{\CellBHG}{3.53}
\newcommand{\CellBHH}{9.53}
\newcommand{\CellBHI}{5.76}
\newcommand{\CellBHJ}{3.65}
\newcommand{\CellBHK}{0.44821}
\newcommand{\CellBHL}{0.44820}
\newcommand{\CellBHM}{-0.00001}
\newcommand{\CellBHN}{}
\newcommand{\CellBHO}{}
\newcommand{\CellBHP}{3.53}
\newcommand{\CellBHQ}{9.53}
\newcommand{\CellBHR}{5.76}
\newcommand{\CellBHS}{3.65}
\newcommand{\CellBHT}{0.44821}
\newcommand{\CellBHU}{0.44820}
\newcommand{\CellBHV}{-0.00001}
\newcommand{\CellBHW}{GSM8K}
\newcommand{\CellBHX}{MiniCPM5-2B}
\newcommand{\CellBHY}{256/256/256}
\newcommand{\CellBHZ}{256/256/256}
\newcommand{\CellBIA}{9.9/7.8/5.9/6.5}
\newcommand{\CellBIB}{0.179}
\newcommand{\CellBIC}{GSM8K}
\newcommand{\CellBID}{Qwen3.5-4B}
\newcommand{\CellBIE}{1.11}
\newcommand{\CellBIF}{9.87}
\newcommand{\CellBIG}{7.94}
\newcommand{\CellBIH}{1.59}
\newcommand{\CellBII}{0.45566}
\newcommand{\CellBIJ}{0.45604}
\newcommand{\CellBIK}{+0.00038}
\newcommand{\CellBIL}{}
\newcommand{\CellBIM}{}
\newcommand{\CellBIN}{1.16}
\newcommand{\CellBIO}{10.13}
\newcommand{\CellBIP}{7.27}
\newcommand{\CellBIQ}{1.55}
\newcommand{\CellBIR}{0.41580}
\newcommand{\CellBIS}{0.41615}
\newcommand{\CellBIT}{+0.00035}
\newcommand{\CellBIU}{GSM8K}
\newcommand{\CellBIV}{Qwen3.5-4B}
\newcommand{\CellBIW}{256/256/256}
\newcommand{\CellBIX}{256/256/256}
\newcommand{\CellBIY}{3.8/0.7/4.0/3.1}
\newcommand{\CellBIZ}{0.159}
\newcommand{\CellBJA}{GSM8K}
\newcommand{\CellBJB}{Gemma-4-E4B}
\newcommand{\CellBJC}{4.32}
\newcommand{\CellBJD}{4.85}
\newcommand{\CellBJE}{10.92}
\newcommand{\CellBJF}{2.80}
\newcommand{\CellBJG}{0.68076}
\newcommand{\CellBJH}{0.67759}
\newcommand{\CellBJI}{-0.00317}
\newcommand{\CellBJJ}{}
\newcommand{\CellBJK}{}
\newcommand{\CellBJL}{1.95}
\newcommand{\CellBJM}{8.16}
\newcommand{\CellBJN}{11.65}
\newcommand{\CellBJO}{2.98}
\newcommand{\CellBJP}{0.63618}
\newcommand{\CellBJQ}{0.63728}
\newcommand{\CellBJR}{+0.00110}
\newcommand{\CellBJS}{GSM8K}
\newcommand{\CellBJT}{Gemma-4-E4B}
\newcommand{\CellBJU}{256/256/256}
\newcommand{\CellBJV}{256/256/256}
\newcommand{\CellBJW}{2.9/5.1/1.9/1.3}
\newcommand{\CellBJX}{0.255}
\newcommand{\GsmGemGain}{+15.6}
\newcommand{\GsmGemRead}{$81.9/54.4/100.0/70.0$}
\newcommand{\GsmPenalty}{+0.0133}
\newcommand{\CellBKB}{+0.0133 [+0.0041, +0.0218]}
\newcommand{\CellBKC}{+0.3119 [+0.1990, +0.4383]}
\newcommand{\CellBKD}{-0.0009 [-0.0041, +0.0022]}
\newcommand{\CellBKE}{GSM8K}
\newcommand{\CellBKF}{+0.0183 [+0.0056, +0.0304]}
\newcommand{\CellBKG}{+0.2929 [+0.1767, +0.4194]}
\newcommand{\CellBKH}{+0.0005 [-0.0008, +0.0017]}
\newcommand{\CellBKI}{GSM8K}

\newcommand{\StepRange}{4.85--9.87}
\newcommand{\StarSet}{384, 512, 1024}

\newcommand{\CellBKP}{All}
\newcommand{\CellBKQ}{step $-$ sigmoid}
\newcommand{\CellBKR}{+0.0171}
\newcommand{\CellBKS}{+0.0308}
\newcommand{\CellBKT}{+0.0239}
\newcommand{\CellBKU}{[+0.0136, +0.0342]}

\newcommand{\CellBKX}{All}
\newcommand{\CellBKY}{free-log $-$ sigmoid}
\newcommand{\CellBKZ}{+0.0381}
\newcommand{\CellBLA}{+0.6068}
\newcommand{\CellBLB}{+0.3225}
\newcommand{\CellBLC}{[+0.2081, +0.4461]}

\newcommand{\CellBLF}{All}
\newcommand{\CellBLG}{step $-$ free-log}
\newcommand{\CellBLH}{-0.0211}
\newcommand{\CellBLI}{-0.5760}
\newcommand{\CellBLJ}{-0.2985}
\newcommand{\CellBLK}{[-0.4300, -0.1775]}

\newcommand{\CellBLN}{Short}
\newcommand{\CellBLO}{step $-$ sigmoid}
\newcommand{\CellBLP}{+0.0198}
\newcommand{\CellBLQ}{+0.0440}
\newcommand{\CellBLR}{+0.0319}
\newcommand{\CellBLS}{[+0.0197, +0.0443]}

\newcommand{\CellBLV}{Short}
\newcommand{\CellBLW}{free-log $-$ sigmoid}
\newcommand{\CellBLX}{+0.0044}
\newcommand{\CellBLY}{+0.0021}
\newcommand{\CellBLZ}{+0.0032}
\newcommand{\CellBMA}{[-0.0007, +0.0072]}

\newcommand{\CellBMD}{Short}
\newcommand{\CellBME}{step $-$ free-log}
\newcommand{\CellBMF}{+0.0154}
\newcommand{\CellBMG}{+0.0420}
\newcommand{\CellBMH}{+0.0287}
\newcommand{\CellBMI}{[+0.0166, +0.0408]}
\newcommand{\PoolGain}{+23.04}
\newcommand{\PoolLow}{+18.75}
\newcommand{\PoolHigh}{+27.41}
\newcommand{\TailLower}{-0.04}
\newcommand{\TailUpper}{+2.05}
\newcommand{\SlopeList}{13.84, 12.68, 10.36, 3.93, 0.98}
\newcommand{\CellBMP}{128--256}
\newcommand{\CellBMQ}{+13.84}
\newcommand{\CellBMR}{+10.62}
\newcommand{\CellBMS}{+17.14}
\newcommand{\CellBMT}{256--384}
\newcommand{\CellBMU}{+12.68}
\newcommand{\CellBMV}{+9.55}
\newcommand{\CellBMW}{+15.89}
\newcommand{\CellBMX}{384--512}
\newcommand{\CellBMY}{+10.36}
\newcommand{\CellBMZ}{+7.59}
\newcommand{\CellBNA}{+13.30}
\newcommand{\CellBNB}{512--768}
\newcommand{\CellBNC}{+3.93}
\newcommand{\CellBND}{+2.41}
\newcommand{\CellBNE}{+5.45}
\newcommand{\CellBNF}{768--1024}
\newcommand{\CellBNG}{+0.98}
\newcommand{\CellBNH}{-0.04}
\newcommand{\CellBNI}{+2.05}
\newcommand{\ControlCap}{384}
\newcommand{\CellBNK}{Qwen3.5-4B}
\newcommand{\CellBNL}{0.952}
\newcommand{\CellBNM}{0.6999}
\newcommand{\CellBNN}{0.6905}
\newcommand{\CellBNO}{0.6422}
\newcommand{\CellBNP}{0.6318}
\newcommand{\CellBNQ}{0.6383}
\newcommand{\CellBNR}{sigmoid}
\newcommand{\CellBNS}{Qwen3.5-9B}
\newcommand{\CellBNT}{0.928}
\newcommand{\CellBNU}{0.6906}
\newcommand{\CellBNV}{0.6880}
\newcommand{\CellBNW}{0.6548}
\newcommand{\CellBNX}{0.6507}
\newcommand{\CellBNY}{0.6515}
\newcommand{\CellBNZ}{free-log}
\newcommand{\CellBOA}{Gemma-4-E4B}
\newcommand{\CellBOB}{0.712}
\newcommand{\CellBOC}{0.6773}
\newcommand{\CellBOD}{0.6750}
\newcommand{\CellBOE}{0.6599}
\newcommand{\CellBOF}{0.6664}
\newcommand{\CellBOG}{0.6607}
\newcommand{\CellBOH}{free-log}
\newcommand{\CellBOI}{Gemma-4-12B}
\newcommand{\CellBOJ}{0.799}
\newcommand{\CellBOK}{0.6910}
\newcommand{\CellBOL}{0.6635}
\newcommand{\CellBOM}{0.6560}
\newcommand{\CellBON}{0.6518}
\newcommand{\CellBOO}{0.6528}
\newcommand{\CellBOP}{free-log}
\newcommand{\CellBOQ}{MiniCPM5-2B}
\newcommand{\CellBOR}{0.970}
\newcommand{\CellBOS}{0.7026}
\newcommand{\CellBOT}{0.6549}
\newcommand{\CellBOU}{0.6471}
\newcommand{\CellBOV}{0.6444}
\newcommand{\CellBOW}{0.6450}
\newcommand{\CellBOX}{free-log}
\newcommand{\CellBOY}{Qwen3.5-2B}
\newcommand{\CellBOZ}{0.893}
\newcommand{\CellBPA}{0.7079}
\newcommand{\CellBPB}{0.6777}
\newcommand{\CellBPC}{0.6476}
\newcommand{\CellBPD}{0.6460}
\newcommand{\CellBPE}{0.6482}
\newcommand{\CellBPF}{free-log}
\newcommand{\CellBPG}{Gemma-4-E2B}
\newcommand{\CellBPH}{0.558}
\newcommand{\CellBPI}{0.7228}
\newcommand{\CellBPJ}{0.6783}
\newcommand{\CellBPK}{0.6720}
\newcommand{\CellBPL}{0.6693}
\newcommand{\CellBPM}{0.6685}
\newcommand{\CellBPN}{free-log}
\newcommand{\StepLast}{7}
\newcommand{\CVWins}{5}
\newcommand{\BicWins}{6}
\newcommand{\GemRange}{0.558--0.799}
\newcommand{\OtherRange}{0.893--0.970}
\newcommand{\BoxLoss}{81}
\newcommand{\BoxMiss}{78}
\newcommand{\BoxGold}{49}
\newcommand{\BoxRate}{96.3}
\newcommand{\GoldRate}{62.8}
\newcommand{\CellBPY}{Gemma-4-E4B}
\newcommand{\CellBPZ}{35}
\newcommand{\CellBQA}{34}
\newcommand{\CellBQB}{23}
\newcommand{\CellBQC}{11}
\newcommand{\CellBQD}{1}
\newcommand{\CellBQE}{-20.62}
\newcommand{\CellBQF}{-4.37}
\newcommand{\CellBQG}{5/12}
\newcommand{\ConditionalA}{72.8}
\newcommand{\CellBQI}{Gemma-4-12B}
\newcommand{\CellBQJ}{14}
\newcommand{\CellBQK}{12}
\newcommand{\CellBQL}{12}
\newcommand{\CellBQM}{0}
\newcommand{\CellBQN}{2}
\newcommand{\CellBQO}{-1.87}
\newcommand{\CellBQP}{+5.00}
\newcommand{\CellBQQ}{10/2}
\newcommand{\ConditionalB}{77.6}
\newcommand{\CellBQS}{Gemma-4-E2B}
\newcommand{\CellBQT}{32}
\newcommand{\CellBQU}{32}
\newcommand{\CellBQV}{14}
\newcommand{\CellBQW}{18}
\newcommand{\CellBQX}{0}
\newcommand{\CellBQY}{-16.88}
\newcommand{\CellBQZ}{-6.87}
\newcommand{\CellBRA}{7/18}
\newcommand{\ConditionalC}{69.5}
\newcommand{\BlindWins}{14}
\newcommand{\BlindLosses}{11}
\newcommand{\BlindGold}{22}
\newcommand{\BlindPct}{71.0}
\newcommand{\BlindGap}{+1.92}
\newcommand{\BlindStart}{37.8}
\newcommand{\BlindEnd}{80.1}
\newcommand{\BlindForced}{78.2}
\newcommand{\ExpertPct}{97.5}
\newcommand{\ExpertMissing}{31}
\newcommand{\ExpertLost}{32}
\newcommand{\ExpertGold}{21}

\newcommand{\ExpertRecovery}{67.7}
\newcommand{\ExpertStrict}{-10.26}
\newcommand{\ExpertRelaxed}{-0.64}
\newcommand{\CellBRS}{128}
\newcommand{\CellBRT}{37.8}
\newcommand{\CellBRU}{37.8}
\newcommand{\CellBRV}{0/0}
\newcommand{\CellBRW}{37.8}
\newcommand{\CellBRX}{37.8}
\newcommand{\CellBRY}{0/0}
\newcommand{\CellBRZ}{37.8}
\newcommand{\CellBSA}{0.0}
\newcommand{\CellBSB}{100.0}
\newcommand{\CellBSC}{256}
\newcommand{\CellBSD}{53.8}
\newcommand{\CellBSE}{53.8}
\newcommand{\CellBSF}{0/0}
\newcommand{\CellBSG}{53.8}
\newcommand{\CellBSH}{53.8}
\newcommand{\CellBSI}{0/0}
\newcommand{\CellBSJ}{53.8}
\newcommand{\CellBSK}{6.4}
\newcommand{\CellBSL}{100.0}
\newcommand{\CellBSM}{384}
\newcommand{\CellBSN}{66.7}
\newcommand{\CellBSO}{64.1}
\newcommand{\CellBSP}{2/6}
\newcommand{\CellBSQ}{66.7}
\newcommand{\CellBSR}{67.3}
\newcommand{\CellBSS}{2/1}
\newcommand{\CellBST}{66.7}
\newcommand{\CellBSU}{30.8}
\newcommand{\CellBSV}{96.2}
\newcommand{\CellBSW}{512}
\newcommand{\CellBSX}{68.6}
\newcommand{\CellBSY}{61.5}
\newcommand{\CellBSZ}{6/17}
\newcommand{\CellBTA}{70.5}
\newcommand{\CellBTB}{68.6}
\newcommand{\CellBTC}{5/8}
\newcommand{\CellBTD}{67.9}
\newcommand{\CellBTE}{57.7}
\newcommand{\CellBTF}{87.2}
\newcommand{\CellBTG}{768}
\newcommand{\CellBTH}{70.5}
\newcommand{\CellBTI}{60.9}
\newcommand{\CellBTJ}{15/30}
\newcommand{\CellBTK}{75.0}
\newcommand{\CellBTL}{74.4}
\newcommand{\CellBTM}{10/11}
\newcommand{\CellBTN}{75.0}
\newcommand{\CellBTO}{84.0}
\newcommand{\CellBTP}{76.9}
\newcommand{\CellBTQ}{1024}
\newcommand{\CellBTR}{72.4}
\newcommand{\CellBTS}{62.2}
\newcommand{\CellBTT}{16/32}
\newcommand{\CellBTU}{78.2}
\newcommand{\CellBTV}{77.6}
\newcommand{\CellBTW}{10/11}
\newcommand{\CellBTX}{80.1}
\newcommand{\CellBTY}{91.7}
\newcommand{\CellBTZ}{73.1}
\newcommand{\CellBUA}{MiniCPM5-2B}
\newcommand{\CellBUB}{160}
\newcommand{\CellBUC}{256}
\newcommand{\CellBUD}{1.72}
\newcommand{\CellBUE}{+73.08}
\newcommand{\CellBUF}{+52.00}
\newcommand{\CellBUG}{85}
\newcommand{\CellBUH}{4}
\newcommand{\CellBUI}{\ensuremath{8.27\mathrm{e}{-}21}}
\newcommand{\CellBUJ}{Qwen3.5-9B}
\newcommand{\CellBUK}{160}
\newcommand{\CellBUL}{384}
\newcommand{\CellBUM}{0.92}
\newcommand{\CellBUN}{+108.39}
\newcommand{\CellBUO}{+52.71}
\newcommand{\CellBUP}{69}
\newcommand{\CellBUQ}{4}
\newcommand{\CellBUR}{\ensuremath{2.44\mathrm{e}{-}16}}
\newcommand{\CellBVB}{MiniCPM5-2B}
\newcommand{\CellBVC}{160}
\newcommand{\CellBVD}{1024}
\newcommand{\CellBVE}{-0.90}
\newcommand{\CellBVF}{+5.10}
\newcommand{\CellBVG}{16}
\newcommand{\CellBVH}{15}
\newcommand{\CellBVI}{1.000}
\newcommand{\CellBVJ}{Qwen3.5-9B}
\newcommand{\CellBVK}{160}
\newcommand{\CellBVL}{256}
\newcommand{\CellBVM}{+3.75}
\newcommand{\CellBVN}{+9.75}
\newcommand{\CellBVO}{30}
\newcommand{\CellBVP}{11}
\newcommand{\CellBVQ}{\ensuremath{4.32\mathrm{e}{-}3}}
\newcommand{\CellBVR}{MiniCPM5-2B}
\newcommand{\CellBVS}{160}
\newcommand{\CellBVT}{384}
\newcommand{\CellBVU}{2.09}
\newcommand{\CellBVV}{+18.48}
\newcommand{\CellBVW}{+32.34}
\newcommand{\CellBVX}{Qwen3.5-9B}
\newcommand{\CellBVY}{160}
\newcommand{\CellBVZ}{512}
\newcommand{\CellBWA}{1.44}
\newcommand{\CellBWB}{+46.96}
\newcommand{\CellBWC}{+35.21}
\newcommand{\CellBWD}{Gemma-4-12B}
\newcommand{\CellBWE}{160}
\newcommand{\CellBWF}{384}
\newcommand{\CellBWG}{1.21}
\newcommand{\CellBWH}{+15.84}
\newcommand{\CellBWI}{+29.53}

\newcommand{\MiniMin}{95.6}
\newcommand{\MiniMax}{98.1}
\newcommand{\QwenMin}{98.8}
\newcommand{\QwenMax}{100.0}
\newcommand{\MiniStart}{50.6}
\newcommand{\MiniEnd}{58.1}
\newcommand{\QwenStart}{43.8}
\newcommand{\QwenEnd}{38.8}
\newcommand{\CodeSplit}{256}
\newcommand{\CellBWZ}{MiniCPM5-2B}
\newcommand{\CellBXA}{160}
\newcommand{\CellBXB}{19.4/38.1/71.2/80.6/84.4/88.1/88.8}
\newcommand{\CellBXC}{1024.0}
\newcommand{\CellBXD}{1106.8}
\newcommand{\CellBXE}{160}
\newcommand{\CellBXF}{MiniCPM5-2B}
\newcommand{\CellBXG}{160}
\newcommand{\CellBXH}{19.4/38.1/70.0/78.8/82.5/85.6/86.9}
\newcommand{\CellBXI}{421.1}
\newcommand{\CellBXJ}{434.0}
\newcommand{\CellBXK}{24}
\newcommand{\CellBXL}{MiniCPM5-2B}
\newcommand{\CellBXM}{160}
\newcommand{\CellBXN}{50.6/58.8/53.8/52.5/50.6/51.2/55.6}
\newcommand{\CellBXO}{1024.0}
\newcommand{\CellBXP}{1207.8}
\newcommand{\CellBXQ}{160}
\newcommand{\CellBXR}{MiniCPM5-2B}
\newcommand{\CellBXS}{160}
\newcommand{\CellBXT}{50.6/58.1/51.2/52.5/51.9/53.8/58.1}
\newcommand{\CellBXU}{609.1}
\newcommand{\CellBXV}{672.8}
\newcommand{\CellBXW}{47}
\newcommand{\CellBXX}{Qwen3.5-9B}
\newcommand{\CellBXY}{160}
\newcommand{\CellBXZ}{25.6/33.1/65.6/90.0/95.6/95.0/95.6}
\newcommand{\CellBYA}{1024.0}
\newcommand{\CellBYB}{1112.6}
\newcommand{\CellBYC}{160}
\newcommand{\CellBYD}{Qwen3.5-9B}
\newcommand{\CellBYE}{160}
\newcommand{\CellBYF}{25.6/33.1/66.2/90.0/95.6/95.6/96.2}
\newcommand{\CellBYG}{436.9}
\newcommand{\CellBYH}{440.1}
\newcommand{\CellBYI}{7}
\newcommand{\CellBYJ}{Qwen3.5-9B}
\newcommand{\CellBYK}{160}
\newcommand{\CellBYL}{31.9/28.1/44.4/41.2/41.2/41.2/44.4}
\newcommand{\CellBYM}{1024.0}
\newcommand{\CellBYN}{1217.5}
\newcommand{\CellBYO}{160}
\newcommand{\CellBYP}{Qwen3.5-9B}
\newcommand{\CellBYQ}{160}
\newcommand{\CellBYR}{31.9/28.1/43.8/41.9/38.1/36.2/38.8}
\newcommand{\CellBYS}{508.3}
\newcommand{\CellBYT}{543.6}
\newcommand{\CellBYU}{23}
\newcommand{\CellBZH}{Gemma-4-E2B}
\newcommand{\CellBZI}{43.11}
\newcommand{\CellBZJ}{-38.82}
\newcommand{\CellBZK}{22.33}
\newcommand{\CellBZL}{-14.99}
\newcommand{\CellBZM}{Gemma-4-E4B}
\newcommand{\CellBZN}{73.45}
\newcommand{\CellBZO}{-19.71}
\newcommand{\CellBZP}{22.27}
\newcommand{\CellBZQ}{-11.35}
\newcommand{\CellBZR}{Gemma-4-12B}
\newcommand{\CellBZS}{19.45}
\newcommand{\CellBZT}{-11.40}
\newcommand{\CellBZU}{15.84}
\newcommand{\CellBZV}{-9.20}
\newcommand{\CellBZW}{MiniCPM5-2B}
\newcommand{\CellBZX}{9.13}
\newcommand{\CellBZY}{-17.86}
\newcommand{\CellBZZ}{18.48}
\newcommand{\CellCAA}{-21.67}
\newcommand{\CellCAB}{Qwen3.5-2B}
\newcommand{\CellCAC}{43.96}
\newcommand{\CellCAD}{-26.87}
\newcommand{\CellCAE}{56.76}
\newcommand{\CellCAF}{-36.51}
\newcommand{\CellCAG}{Qwen3.5-4B}
\newcommand{\CellCAH}{37.12}
\newcommand{\CellCAI}{-19.31}
\newcommand{\CellCAJ}{68.38}
\newcommand{\CellCAK}{-30.95}
\newcommand{\CellCAL}{Qwen3.5-9B}
\newcommand{\CellCAM}{28.83}
\newcommand{\CellCAN}{-14.14}
\newcommand{\CellCAO}{46.96}
\newcommand{\CellCAP}{-22.65}

\newcommand{\TailDraws}{1000}
\newcommand{\TailK}{10}
\newcommand{\TailKMid}{6}
\newcommand{\TailKMild}{3}
\newcommand{\TailMSOutDiff}{+0.4468}
\newcommand{\TailMSOutDiffCI}{[+0.2748,+0.6169]}
\newcommand{\TailMSOutFree}{+0.4511}
\newcommand{\TailMSOutFreeCI}{[+0.2788,+0.6277]}
\newcommand{\TailMSOutExt}{+0.0043}
\newcommand{\TailMSOutExtCI}{[-0.0059,+0.0138]}
\newcommand{\TailMSOutDiffMid}{+0.2626}
\newcommand{\TailMSOutDiffMidCI}{[+0.1532,+0.3711]}
\newcommand{\TailMSOutFreeMid}{+0.2669}
\newcommand{\TailMSOutFreeMidCI}{[+0.1590,+0.3789]}
\newcommand{\TailMSOutExtMid}{+0.0043}
\newcommand{\TailMSOutExtMidCI}{[-0.0059,+0.0138]}
\newcommand{\TailMSOutDiffMild}{+0.1246}
\newcommand{\TailMSOutDiffMildCI}{[+0.0639,+0.1869]}
\newcommand{\TailMSOutFreeMild}{+0.1289}
\newcommand{\TailMSOutFreeMildCI}{[+0.0660,+0.1951]}
\newcommand{\TailMSOutExtMild}{+0.0043}
\newcommand{\TailMSOutExtMildCI}{[-0.0059,+0.0138]}
\newcommand{\TailMSLowDiff}{-0.0050}
\newcommand{\TailMSLowDiffCI}{[-0.0254,+0.0192]}
\newcommand{\TailMSLowFree}{+0.0025}
\newcommand{\TailMSLowFreeCI}{[-0.0064,+0.0110]}
\newcommand{\TailMSLowExt}{+0.0076}
\newcommand{\TailMSLowExtCI}{[-0.0202,+0.0332]}
\newcommand{\TailMSLowDiffMid}{-0.0050}
\newcommand{\TailMSLowDiffMidCI}{[-0.0254,+0.0192]}
\newcommand{\TailMSLowFreeMid}{+0.0025}
\newcommand{\TailMSLowFreeMidCI}{[-0.0064,+0.0110]}
\newcommand{\TailMSLowExtMid}{+0.0076}
\newcommand{\TailMSLowExtMidCI}{[-0.0202,+0.0332]}
\newcommand{\TailMSLowDiffMild}{-0.0050}
\newcommand{\TailMSLowDiffMildCI}{[-0.0254,+0.0192]}
\newcommand{\TailMSLowFreeMild}{+0.0025}
\newcommand{\TailMSLowFreeMildCI}{[-0.0064,+0.0110]}
\newcommand{\TailMSLowExtMild}{+0.0076}
\newcommand{\TailMSLowExtMildCI}{[-0.0202,+0.0332]}
\newcommand{\TailMSHighDiff}{+0.6728}
\newcommand{\TailMSHighDiffCI}{[+0.4189,+0.9362]}
\newcommand{\TailMSHighFree}{+0.6754}
\newcommand{\TailMSHighFreeCI}{[+0.4210,+0.9404]}
\newcommand{\TailMSHighExt}{+0.0027}
\newcommand{\TailMSHighExtCI}{[-0.0011,+0.0063]}
\newcommand{\TailMSHighDiffMid}{+0.3964}
\newcommand{\TailMSHighDiffMidCI}{[+0.2346,+0.5631]}
\newcommand{\TailMSHighFreeMid}{+0.3991}
\newcommand{\TailMSHighFreeMidCI}{[+0.2370,+0.5665]}
\newcommand{\TailMSHighExtMid}{+0.0027}
\newcommand{\TailMSHighExtMidCI}{[-0.0011,+0.0063]}
\newcommand{\TailMSHighDiffMild}{+0.1894}
\newcommand{\TailMSHighDiffMildCI}{[+0.0968,+0.2855]}
\newcommand{\TailMSHighFreeMild}{+0.1921}
\newcommand{\TailMSHighFreeMildCI}{[+0.0990,+0.2904]}
\newcommand{\TailMSHighExtMild}{+0.0027}
\newcommand{\TailMSHighExtMildCI}{[-0.0011,+0.0063]}

\newcommand{\TailGSOutDiff}{+0.7782}
\newcommand{\TailGSOutDiffCI}{[+0.4868,+1.0822]}
\newcommand{\TailGSOutFree}{+0.7767}
\newcommand{\TailGSOutFreeCI}{[+0.4785,+1.0904]}
\newcommand{\TailGSOutExt}{-0.0016}
\newcommand{\TailGSOutExtCI}{[-0.0119,+0.0086]}
\newcommand{\TailGSOutDiffMid}{+0.4328}
\newcommand{\TailGSOutDiffMidCI}{[+0.2653,+0.6102]}
\newcommand{\TailGSOutFreeMid}{+0.4313}
\newcommand{\TailGSOutFreeMidCI}{[+0.2549,+0.6189]}
\newcommand{\TailGSOutExtMid}{-0.0016}
\newcommand{\TailGSOutExtMidCI}{[-0.0119,+0.0086]}
\newcommand{\TailGSOutDiffMild}{+0.1741}
\newcommand{\TailGSOutDiffMildCI}{[+0.0972,+0.2578]}
\newcommand{\TailGSOutFreeMild}{+0.1725}
\newcommand{\TailGSOutFreeMildCI}{[+0.0862,+0.2659]}
\newcommand{\TailGSOutExtMild}{-0.0016}
\newcommand{\TailGSOutExtMildCI}{[-0.0119,+0.0086]}

\newcommand{\RmbMiniOrigCapA}{50.6}
\newcommand{\RmbMiniOrigCapB}{58.1}
\newcommand{\RmbMiniOrigCapD}{52.5}
\newcommand{\RmbMiniOrigCapE}{51.9}
\newcommand{\RmbMiniOrigCapF}{53.8}
\newcommand{\RmbMiniStripCapA}{51.2}
\newcommand{\RmbMiniStripCapB}{58.1}
\newcommand{\RmbMiniStripCapD}{56.2}
\newcommand{\RmbMiniStripCapE}{56.2}
\newcommand{\RmbMiniStripCapF}{58.1}
\newcommand{\RmbQwenOrigCapA}{31.9}
\newcommand{\RmbQwenOrigCapB}{28.1}
\newcommand{\RmbQwenOrigCapD}{41.9}
\newcommand{\RmbQwenOrigCapE}{38.1}
\newcommand{\RmbQwenOrigCapF}{36.2}
\newcommand{\RmbQwenStripCapA}{47.5}
\newcommand{\RmbQwenStripCapB}{48.1}
\newcommand{\RmbQwenStripCapD}{59.4}
\newcommand{\RmbQwenStripCapE}{60.6}
\newcommand{\RmbQwenStripCapF}{62.5}
\newcommand{\Rmb}[3]{\csname Rmb#1#2#3\endcsname}
\newcommand{\RmbMiniOrigStart}{51.2}
\newcommand{\RmbMiniOrigEnd}{58.1}

\newcommand{\RmbMiniOrigLost}{3}
\newcommand{\RmbMiniOrigGained}{14}
\newcommand{\RmbMiniOrigP}{0.013}
\newcommand{\RmbMiniStripStart}{53.1}
\newcommand{\RmbMiniStripEnd}{62.5}

\newcommand{\RmbMiniStripLost}{0}
\newcommand{\RmbMiniStripGained}{15}
\newcommand{\RmbMiniStripP}{<0.001}

\newcommand{\RmbQwenOrigStart}{43.8}
\newcommand{\RmbQwenOrigEnd}{38.8}

\newcommand{\RmbQwenOrigLost}{23}
\newcommand{\RmbQwenOrigGained}{15}
\newcommand{\RmbQwenOrigP}{0.256}
\newcommand{\RmbQwenStripStart}{56.9}
\newcommand{\RmbQwenStripEnd}{66.9}

\newcommand{\RmbQwenStripLost}{4}
\newcommand{\RmbQwenStripGained}{20}
\newcommand{\RmbQwenStripP}{0.002}

\newcommand{\GTN}{160}
\newcommand{\GTStrict}{0.63}
\newcommand{\GTRelaxed}{96.25}
\newcommand{\GTFHits}{40}

\newcommand{\GTMathFAic}{+63.94}
\newcommand{\GTMathFJump}{+49.75}
\newcommand{\GTMathFRates}{35.0/52.5/86.2/93.8/95.6/96.2/95.6}
\newcommand{\GTMathFTrace}{1024.0}
\newcommand{\GTMathFTotal}{1065.2}
\newcommand{\GTMathFSuffix}{160}
\newcommand{\GTCodeFEnd}{28.75}

\newcommand{\GTCodeFSplit}{384}
\newcommand{\GTCodeFAic}{+76.50}
\newcommand{\GTCodeFJump}{+18.59}
\newcommand{\GTCodeFRates}{1.2/0.0/2.5/10.6/16.2/23.8/28.8}
\newcommand{\GTCodeFTrace}{1024.0}
\newcommand{\GTCodeFTotal}{1239.7}
\newcommand{\GTCodeFSuffix}{160}
\newcommand{\GTStripFEnd}{50.625}

\newcommand{\GTStripFSplit}{768}
\newcommand{\GTStripFAic}{+26.74}
\newcommand{\GTStripFJump}{+22.38}
\newcommand{\GTStripFRates}{36.2/26.2/10.0/33.1/35.6/50.6/50.6}
\newcommand{\GTNHits}{139}

\newcommand{\GTMathNEnd}{96.25}

\newcommand{\GTMathNSplit}{256}
\newcommand{\GTMathNAic}{+65.09}
\newcommand{\GTMathNJump}{+50.12}
\newcommand{\GTMathNRates}{35.0/52.5/86.2/94.4/96.2/96.2/96.2}
\newcommand{\GTMathNTrace}{329.1}
\newcommand{\GTMathNTotal}{329.6}
\newcommand{\GTMathNSuffix}{2}
\newcommand{\GTMathNW}{83}
\newcommand{\GTMathNL}{1}
\newcommand{\GTMathNP}{\ensuremath{8.79\mathrm{e}{-24}}}
\newcommand{\GTMathNWidth}{1.20}
\newcommand{\GTCodeNEnd}{1.25}

\newcommand{\GTCodeNSplit}{1024}
\newcommand{\GTCodeNAic}{-0.61}
\newcommand{\GTCodeNJump}{+0.83}
\newcommand{\GTCodeNRates}{1.2/0.0/0.6/0.0/0.6/0.0/1.2}
\newcommand{\GTCodeNTrace}{553.1}
\newcommand{\GTCodeNTotal}{582.1}
\newcommand{\GTCodeNSuffix}{19}
\newcommand{\GTCodeNW}{1}
\newcommand{\GTCodeNL}{2}
\newcommand{\GTCodeNP}{1.000}
\newcommand{\GTCodeNLost}{1}
\newcommand{\GTCodeNGain}{2}
\newcommand{\GTCodeNLongP}{1.000}
\newcommand{\GTCodeNCapA}{1.2}
\newcommand{\GTCodeNCapB}{0.0}
\newcommand{\GTCodeNCapC}{0.6}
\newcommand{\GTCodeNCapD}{0.0}
\newcommand{\GTCodeNCapE}{0.6}
\newcommand{\GTCodeNCapF}{0.0}
\newcommand{\GTCodeNCapG}{1.2}
\newcommand{\GTStripNEnd}{69.375}

\newcommand{\GTStripNSplit}{768}
\newcommand{\GTStripNAic}{+74.59}
\newcommand{\GTStripNJump}{+37.88}

\newcommand{\GTStripNW}{7}
\newcommand{\GTStripNL}{48}
\newcommand{\GTStripNP}{\ensuremath{1.31\mathrm{e}{-8}}}
\newcommand{\GTStripNLost}{0}
\newcommand{\GTStripNGain}{94}
\newcommand{\GTStripNLongP}{\ensuremath{1.01\mathrm{e}{-28}}}
\newcommand{\GTStripNCapA}{36.2}
\newcommand{\GTStripNCapB}{26.2}
\newcommand{\GTStripNCapC}{10.6}
\newcommand{\GTStripNCapD}{33.8}
\newcommand{\GTStripNCapE}{44.4}
\newcommand{\GTStripNCapF}{66.9}
\newcommand{\GTStripNCapG}{69.4}

\newcommand{\ForecastMSSigLoss}{0.0110}
\newcommand{\ForecastMSSigCI}{[0.0013,0.0211]}

\newcommand{\ForecastMSFlatCI}{[0.0004,0.0215]}

\newcommand{\ForecastGSSigLoss}{0.0120}
\newcommand{\ForecastGSSigCI}{[-0.0002,0.0248]}

\newcommand{\ForecastGSFlatCI}{[0.0005,0.0257]}

\newcommand{\CtrlItems}{160}

\newcommand{\CtrlSeed}{42}
\newcommand{\CtrlSeeds}{42, 43, 44}

\newcommand{\CtrlNativeFit}{64, 128, 256, 512}
\newcommand{\CtrlNativeTest}{1024, 2048, 4096}
\newcommand{\CtrlNativeEnd}{512}

\newcommand{\CtrlDenseFit}{128, 192, 256, 384}
\newcommand{\CtrlDenseTest}{512, 640, 1024, 1536, 2048}

\newcommand{\CtrlModelA}{Qwen3.5-9B}

\newcommand{\CtrlAMATHAccA}{20.000}

\newcommand{\CtrlAMATHAccB}{24.375}

\newcommand{\CtrlAMATHAccC}{22.500}

\newcommand{\CtrlAMATHAccD}{40.625}

\newcommand{\CtrlAMATHAccE}{68.125}

\newcommand{\CtrlAMATHAccF}{73.125}

\newcommand{\CtrlAMATHAccG}{77.500}

\newcommand{\CtrlAMATHLog}{4.23}

\newcommand{\CtrlAMATHLogit}{21.45}

\newcommand{\CtrlAMATHPower}{29.05}

\newcommand{\CtrlAMATHFlat}{32.29}

\newcommand{\CtrlAMATHRaw}{19.95}

\newcommand{\CtrlAGsmAccA}{21.875}

\newcommand{\CtrlAGsmAccB}{25.000}

\newcommand{\CtrlAGsmAccC}{31.875}

\newcommand{\CtrlAGsmAccD}{68.750}

\newcommand{\CtrlAGsmAccE}{86.250}

\newcommand{\CtrlAGsmAccF}{93.750}

\newcommand{\CtrlAGsmAccG}{91.250}

\newcommand{\CtrlAGsmLog}{7.85}

\newcommand{\CtrlAGsmLogit}{6.76}

\newcommand{\CtrlAGsmPower}{21.56}

\newcommand{\CtrlAGsmFlat}{21.67}

\newcommand{\CtrlAGsmRaw}{9.34}

\newcommand{\CtrlADenseAAccA}{22.500}

\newcommand{\CtrlADenseAAccB}{25.625}

\newcommand{\CtrlADenseAAccC}{30.625}

\newcommand{\CtrlADenseAAccD}{40.000}

\newcommand{\CtrlADenseAAccE}{43.125}

\newcommand{\CtrlADenseAAccF}{48.125}

\newcommand{\CtrlADenseAAccG}{57.500}

\newcommand{\CtrlADenseAAccH}{65.000}

\newcommand{\CtrlADenseAAccI}{81.250}

\newcommand{\CtrlADenseAAccJ}{85.000}

\newcommand{\CtrlADenseAAccK}{88.125}
\newcommand{\CtrlADenseASeed}{42}

\newcommand{\CtrlADenseALog}{8.03}

\newcommand{\CtrlADenseALogit}{13.40}

\newcommand{\CtrlADenseAPower}{23.08}

\newcommand{\CtrlADenseAFlat}{32.25}

\newcommand{\CtrlADenseARaw}{16.43}

\newcommand{\CtrlADenseBAccA}{25.000}

\newcommand{\CtrlADenseBAccB}{27.500}

\newcommand{\CtrlADenseBAccC}{31.250}

\newcommand{\CtrlADenseBAccD}{43.750}

\newcommand{\CtrlADenseBAccE}{48.750}

\newcommand{\CtrlADenseBAccF}{55.625}

\newcommand{\CtrlADenseBAccG}{58.750}

\newcommand{\CtrlADenseBAccH}{67.500}

\newcommand{\CtrlADenseBAccI}{76.250}

\newcommand{\CtrlADenseBAccJ}{82.500}

\newcommand{\CtrlADenseBAccK}{86.250}
\newcommand{\CtrlADenseBSeed}{43}

\newcommand{\CtrlADenseBLog}{15.09}

\newcommand{\CtrlADenseBLogit}{7.32}

\newcommand{\CtrlADenseBPower}{17.77}

\newcommand{\CtrlADenseBFlat}{25.50}

\newcommand{\CtrlADenseBRaw}{11.55}

\newcommand{\CtrlADenseCAccA}{27.500}

\newcommand{\CtrlADenseCAccB}{25.000}

\newcommand{\CtrlADenseCAccC}{31.250}

\newcommand{\CtrlADenseCAccD}{41.875}

\newcommand{\CtrlADenseCAccE}{43.125}

\newcommand{\CtrlADenseCAccF}{53.750}

\newcommand{\CtrlADenseCAccG}{58.125}

\newcommand{\CtrlADenseCAccH}{63.750}

\newcommand{\CtrlADenseCAccI}{79.375}

\newcommand{\CtrlADenseCAccJ}{84.375}

\newcommand{\CtrlADenseCAccK}{85.625}
\newcommand{\CtrlADenseCSeed}{44}

\newcommand{\CtrlADenseCLog}{31.12}

\newcommand{\CtrlADenseCLogit}{17.95}

\newcommand{\CtrlADenseCPower}{25.14}

\newcommand{\CtrlADenseCFlat}{31.12}

\newcommand{\CtrlADenseCRaw}{31.13}
\newcommand{\CtrlModelB}{Qwen3.5-4B}

\newcommand{\CtrlBMATHAccA}{15.625}

\newcommand{\CtrlBMATHAccB}{18.750}

\newcommand{\CtrlBMATHAccC}{19.375}

\newcommand{\CtrlBMATHAccD}{33.125}

\newcommand{\CtrlBMATHAccE}{58.750}

\newcommand{\CtrlBMATHAccF}{66.250}

\newcommand{\CtrlBMATHAccG}{74.375}

\newcommand{\CtrlBMATHLog}{19.22}

\newcommand{\CtrlBMATHLogit}{21.39}

\newcommand{\CtrlBMATHPower}{29.37}

\newcommand{\CtrlBMATHFlat}{33.33}

\newcommand{\CtrlBMATHRaw}{28.79}

\newcommand{\CtrlBGsmAccA}{11.875}

\newcommand{\CtrlBGsmAccB}{16.250}

\newcommand{\CtrlBGsmAccC}{23.750}

\newcommand{\CtrlBGsmAccD}{57.500}

\newcommand{\CtrlBGsmAccE}{84.375}

\newcommand{\CtrlBGsmAccF}{91.875}

\newcommand{\CtrlBGsmAccG}{91.250}

\newcommand{\CtrlBGsmLog}{6.46}

\newcommand{\CtrlBGsmLogit}{7.42}

\newcommand{\CtrlBGsmPower}{29.87}

\newcommand{\CtrlBGsmFlat}{31.67}

\newcommand{\CtrlBGsmRaw}{9.84}

\newcommand{\CtrlBDenseAAccA}{18.750}

\newcommand{\CtrlBDenseAAccB}{21.250}

\newcommand{\CtrlBDenseAAccC}{28.125}

\newcommand{\CtrlBDenseAAccD}{36.875}

\newcommand{\CtrlBDenseAAccE}{44.375}

\newcommand{\CtrlBDenseAAccF}{49.375}

\newcommand{\CtrlBDenseAAccG}{58.750}

\newcommand{\CtrlBDenseAAccH}{68.125}

\newcommand{\CtrlBDenseAAccI}{76.250}

\newcommand{\CtrlBDenseAAccJ}{79.375}

\newcommand{\CtrlBDenseAAccK}{81.875}
\newcommand{\CtrlBDenseASeed}{42}

\newcommand{\CtrlBDenseALog}{20.83}

\newcommand{\CtrlBDenseALogit}{5.70}

\newcommand{\CtrlBDenseAPower}{19.30}

\newcommand{\CtrlBDenseAFlat}{28.50}

\newcommand{\CtrlBDenseARaw}{25.58}

\newcommand{\CtrlBDenseBAccA}{18.750}

\newcommand{\CtrlBDenseBAccB}{23.125}

\newcommand{\CtrlBDenseBAccC}{31.875}

\newcommand{\CtrlBDenseBAccD}{39.375}

\newcommand{\CtrlBDenseBAccE}{45.000}

\newcommand{\CtrlBDenseBAccF}{51.250}

\newcommand{\CtrlBDenseBAccG}{55.625}

\newcommand{\CtrlBDenseBAccH}{61.875}

\newcommand{\CtrlBDenseBAccI}{71.875}

\newcommand{\CtrlBDenseBAccJ}{78.125}

\newcommand{\CtrlBDenseBAccK}{80.000}
\newcommand{\CtrlBDenseBSeed}{43}

\newcommand{\CtrlBDenseBLog}{19.80}

\newcommand{\CtrlBDenseBLogit}{2.77}

\newcommand{\CtrlBDenseBPower}{12.97}

\newcommand{\CtrlBDenseBFlat}{24.50}

\newcommand{\CtrlBDenseBRaw}{22.50}

\newcommand{\CtrlBDenseCAccA}{19.375}

\newcommand{\CtrlBDenseCAccB}{21.250}

\newcommand{\CtrlBDenseCAccC}{28.125}

\newcommand{\CtrlBDenseCAccD}{37.500}

\newcommand{\CtrlBDenseCAccE}{48.750}

\newcommand{\CtrlBDenseCAccF}{53.750}

\newcommand{\CtrlBDenseCAccG}{54.375}

\newcommand{\CtrlBDenseCAccH}{64.375}

\newcommand{\CtrlBDenseCAccI}{75.000}

\newcommand{\CtrlBDenseCAccJ}{78.125}

\newcommand{\CtrlBDenseCAccK}{81.875}
\newcommand{\CtrlBDenseCSeed}{44}

\newcommand{\CtrlBDenseCLog}{13.70}

\newcommand{\CtrlBDenseCLogit}{3.07}

\newcommand{\CtrlBDenseCPower}{13.97}

\newcommand{\CtrlBDenseCFlat}{22.00}

\newcommand{\CtrlBDenseCRaw}{19.00}

\newcommand{\CtrlWins}{5}
\newcommand{\CtrlTrials}{6}

\newcommand{\CtrlBudgetA}{64}
\newcommand{\CtrlBudgetB}{128}
\newcommand{\CtrlBudgetC}{192}
\newcommand{\CtrlBudgetD}{256}
\newcommand{\CtrlBudgetE}{320}
\newcommand{\CtrlBudgetF}{384}
\newcommand{\CtrlBudgetG}{448}
\newcommand{\CtrlBudgetH}{512}
\newcommand{\CtrlBudgetI}{640}
\newcommand{\CtrlBudgetJ}{1024}
\newcommand{\CtrlBudgetK}{1536}
\newcommand{\CtrlBudgetL}{2048}
\newcommand{\CtrlBudgetM}{4096}
\newcommand{\CtrlTable}{
\begin{table*}[t]\centering\small
\begin{tabular*}{\textwidth}{@{\extracolsep{\fill}}rrrrrrrrrrr@{}}\toprule
 & \multicolumn{4}{c}{Native thinking} & \multicolumn{6}{c}{Dense MATH} \\
\cmidrule(lr){2-5}\cmidrule(l){6-11}
 & \multicolumn{2}{c}{\CtrlModelA} & \multicolumn{2}{c}{\CtrlModelB} & \multicolumn{3}{c}{\CtrlModelA} & \multicolumn{3}{c}{\CtrlModelB} \\
Tokens & MATH & GSM8K & MATH & GSM8K & \CtrlADenseASeed{} & \CtrlADenseBSeed{} & \CtrlADenseCSeed{} & \CtrlBDenseASeed{} & \CtrlBDenseBSeed{} & \CtrlBDenseCSeed{} \\
\midrule
\CtrlBudgetA{} & \CtrlAMATHAccA{} & \CtrlAGsmAccA{} & \CtrlBMATHAccA{} & \CtrlBGsmAccA{} & -- & -- & -- & -- & -- & -- \\
\CtrlBudgetB{} & \CtrlAMATHAccB{} & \CtrlAGsmAccB{} & \CtrlBMATHAccB{} & \CtrlBGsmAccB{} & \CtrlADenseAAccA{} & \CtrlADenseBAccA{} & \CtrlADenseCAccA{} & \CtrlBDenseAAccA{} & \CtrlBDenseBAccA{} & \CtrlBDenseCAccA{} \\
\CtrlBudgetC{} & -- & -- & -- & -- & \CtrlADenseAAccB{} & \CtrlADenseBAccB{} & \CtrlADenseCAccB{} & \CtrlBDenseAAccB{} & \CtrlBDenseBAccB{} & \CtrlBDenseCAccB{} \\
\CtrlBudgetD{} & \CtrlAMATHAccC{} & \CtrlAGsmAccC{} & \CtrlBMATHAccC{} & \CtrlBGsmAccC{} & \CtrlADenseAAccC{} & \CtrlADenseBAccC{} & \CtrlADenseCAccC{} & \CtrlBDenseAAccC{} & \CtrlBDenseBAccC{} & \CtrlBDenseCAccC{} \\
\CtrlBudgetE{} & -- & -- & -- & -- & \CtrlADenseAAccD{} & \CtrlADenseBAccD{} & \CtrlADenseCAccD{} & \CtrlBDenseAAccD{} & \CtrlBDenseBAccD{} & \CtrlBDenseCAccD{} \\
\CtrlBudgetF{} & -- & -- & -- & -- & \CtrlADenseAAccE{} & \CtrlADenseBAccE{} & \CtrlADenseCAccE{} & \CtrlBDenseAAccE{} & \CtrlBDenseBAccE{} & \CtrlBDenseCAccE{} \\
\CtrlBudgetG{} & -- & -- & -- & -- & \CtrlADenseAAccF{} & \CtrlADenseBAccF{} & \CtrlADenseCAccF{} & \CtrlBDenseAAccF{} & \CtrlBDenseBAccF{} & \CtrlBDenseCAccF{} \\
\CtrlBudgetH{} & \CtrlAMATHAccD{} & \CtrlAGsmAccD{} & \CtrlBMATHAccD{} & \CtrlBGsmAccD{} & \CtrlADenseAAccG{} & \CtrlADenseBAccG{} & \CtrlADenseCAccG{} & \CtrlBDenseAAccG{} & \CtrlBDenseBAccG{} & \CtrlBDenseCAccG{} \\
\CtrlBudgetI{} & -- & -- & -- & -- & \CtrlADenseAAccH{} & \CtrlADenseBAccH{} & \CtrlADenseCAccH{} & \CtrlBDenseAAccH{} & \CtrlBDenseBAccH{} & \CtrlBDenseCAccH{} \\
\CtrlBudgetJ{} & \CtrlAMATHAccE{} & \CtrlAGsmAccE{} & \CtrlBMATHAccE{} & \CtrlBGsmAccE{} & \CtrlADenseAAccI{} & \CtrlADenseBAccI{} & \CtrlADenseCAccI{} & \CtrlBDenseAAccI{} & \CtrlBDenseBAccI{} & \CtrlBDenseCAccI{} \\
\CtrlBudgetK{} & -- & -- & -- & -- & \CtrlADenseAAccJ{} & \CtrlADenseBAccJ{} & \CtrlADenseCAccJ{} & \CtrlBDenseAAccJ{} & \CtrlBDenseBAccJ{} & \CtrlBDenseCAccJ{} \\
\CtrlBudgetL{} & \CtrlAMATHAccF{} & \CtrlAGsmAccF{} & \CtrlBMATHAccF{} & \CtrlBGsmAccF{} & \CtrlADenseAAccK{} & \CtrlADenseBAccK{} & \CtrlADenseCAccK{} & \CtrlBDenseAAccK{} & \CtrlBDenseBAccK{} & \CtrlBDenseCAccK{} \\
\CtrlBudgetM{} & \CtrlAMATHAccG{} & \CtrlAGsmAccG{} & \CtrlBMATHAccG{} & \CtrlBGsmAccG{} & -- & -- & -- & -- & -- & -- \\
\bottomrule\end{tabular*}\par\medskip
\begin{tabular*}{\textwidth}{@{\extracolsep{\fill}}llrrrrr@{}}\toprule
Model & Task or seed & Log sigmoid & Logit & Power & Flat tail & Raw sigmoid \\
\midrule
\CtrlModelA{} & MATH & \CtrlAMATHLog{} & \CtrlAMATHLogit{} & \CtrlAMATHPower{} & \CtrlAMATHFlat{} & \CtrlAMATHRaw{} \\
\CtrlModelA{} & GSM8K & \CtrlAGsmLog{} & \CtrlAGsmLogit{} & \CtrlAGsmPower{} & \CtrlAGsmFlat{} & \CtrlAGsmRaw{} \\
\CtrlModelB{} & MATH & \CtrlBMATHLog{} & \CtrlBMATHLogit{} & \CtrlBMATHPower{} & \CtrlBMATHFlat{} & \CtrlBMATHRaw{} \\
\CtrlModelB{} & GSM8K & \CtrlBGsmLog{} & \CtrlBGsmLogit{} & \CtrlBGsmPower{} & \CtrlBGsmFlat{} & \CtrlBGsmRaw{} \\
\midrule
\CtrlModelA{} & \CtrlADenseASeed{} & \CtrlADenseALog{} & \CtrlADenseALogit{} & \CtrlADenseAPower{} & \CtrlADenseAFlat{} & \CtrlADenseARaw{} \\
\CtrlModelA{} & \CtrlADenseBSeed{} & \CtrlADenseBLog{} & \CtrlADenseBLogit{} & \CtrlADenseBPower{} & \CtrlADenseBFlat{} & \CtrlADenseBRaw{} \\
\CtrlModelA{} & \CtrlADenseCSeed{} & \CtrlADenseCLog{} & \CtrlADenseCLogit{} & \CtrlADenseCPower{} & \CtrlADenseCFlat{} & \CtrlADenseCRaw{} \\
\CtrlModelB{} & \CtrlBDenseASeed{} & \CtrlBDenseALog{} & \CtrlBDenseALogit{} & \CtrlBDenseAPower{} & \CtrlBDenseAFlat{} & \CtrlBDenseARaw{} \\
\CtrlModelB{} & \CtrlBDenseBSeed{} & \CtrlBDenseBLog{} & \CtrlBDenseBLogit{} & \CtrlBDenseBPower{} & \CtrlBDenseBFlat{} & \CtrlBDenseBRaw{} \\
\CtrlModelB{} & \CtrlBDenseCSeed{} & \CtrlBDenseCLog{} & \CtrlBDenseCLogit{} & \CtrlBDenseCPower{} & \CtrlBDenseCFlat{} & \CtrlBDenseCRaw{} \\
\bottomrule\end{tabular*}
\caption{Strict accuracy (\%) by cap and mean absolute error (MAE, percentage points) across held-out caps. Dashes mark unmeasured caps. Task names identify native thinking at seed \CtrlSeed. Seed numbers identify dense MATH with thinking disabled.}\label{tab:thinking}
\end{table*}
}

\newcommand{\SweepN}{500}
\newcommand{\SweepCount}{3}
\newcommand{\SweepSeeds}{42, 43, 44}
\newcommand{\SweepFit}{64, 128, 256, 512}
\newcommand{\SweepTest}{1024, 2048, 4096}
\newcommand{\SweepCapA}{64}
\newcommand{\SweepCapB}{128}
\newcommand{\SweepCapC}{256}
\newcommand{\SweepCapD}{512}
\newcommand{\SweepCapE}{1024}
\newcommand{\SweepCapF}{2048}
\newcommand{\SweepCapG}{4096}
\newcommand{\SweepCapH}{8192}
\newcommand{\SweepASize}{9B}
\newcommand{\SweepBatch}{16}
\newcommand{\SweepSuffix}{128}

\newcommand{\SweepASeedA}{42}

\newcommand{\SweepASeedACapA}{24.00}

\newcommand{\SweepASeedACapB}{23.60}

\newcommand{\SweepASeedACapC}{24.60}

\newcommand{\SweepASeedACapD}{38.60}

\newcommand{\SweepASeedACapE}{61.20}

\newcommand{\SweepASeedACapF}{72.20}

\newcommand{\SweepASeedACapG}{76.40}

\newcommand{\SweepASeedACapH}{49.00}

\newcommand{\SweepASeedACapI}{37.20}

\newcommand{\SweepASeedALog}{8.02}

\newcommand{\SweepASeedALogit}{24.46}

\newcommand{\SweepASeedAPower}{29.26}

\newcommand{\SweepASeedAFlat}{31.33}

\newcommand{\SweepASeedARaw}{6.91}

\newcommand{\SweepASeedB}{43}

\newcommand{\SweepASeedBCapA}{22.00}

\newcommand{\SweepASeedBCapB}{21.60}

\newcommand{\SweepASeedBCapC}{25.00}

\newcommand{\SweepASeedBCapD}{40.60}

\newcommand{\SweepASeedBCapE}{60.60}

\newcommand{\SweepASeedBCapF}{69.40}

\newcommand{\SweepASeedBCapG}{73.20}

\newcommand{\SweepASeedBCapH}{52.40}

\newcommand{\SweepASeedBCapI}{38.00}

\newcommand{\SweepASeedBLog}{27.13}

\newcommand{\SweepASeedBLogit}{16.33}

\newcommand{\SweepASeedBPower}{23.98}

\newcommand{\SweepASeedBFlat}{27.13}

\newcommand{\SweepASeedBRaw}{6.67}

\newcommand{\SweepASeedC}{44}

\newcommand{\SweepASeedCCapA}{23.80}

\newcommand{\SweepASeedCCapB}{26.00}

\newcommand{\SweepASeedCCapC}{25.20}

\newcommand{\SweepASeedCCapD}{38.80}

\newcommand{\SweepASeedCCapE}{61.60}

\newcommand{\SweepASeedCCapF}{71.00}

\newcommand{\SweepASeedCCapG}{76.80}

\newcommand{\SweepASeedCCapH}{47.60}

\newcommand{\SweepASeedCCapI}{41.40}

\newcommand{\SweepASeedCLog}{18.07}

\newcommand{\SweepASeedCLogit}{23.96}

\newcommand{\SweepASeedCPower}{28.27}

\newcommand{\SweepASeedCFlat}{31.00}

\newcommand{\SweepASeedCRaw}{18.23}

\newcommand{\SweepAAccA}{23.27}

\newcommand{\SweepAAccB}{23.73}

\newcommand{\SweepAAccC}{24.93}

\newcommand{\SweepAAccD}{39.33}

\newcommand{\SweepAAccE}{61.13}

\newcommand{\SweepAAccF}{70.87}

\newcommand{\SweepAAccG}{75.47}

\newcommand{\SweepAGap}{+55.3}

\newcommand{\SweepAFreeA}{0.00}

\newcommand{\SweepAFreeB}{0.00}

\newcommand{\SweepAFreeC}{0.00}

\newcommand{\SweepAFreeD}{0.00}

\newcommand{\SweepAFreeE}{0.40}

\newcommand{\SweepAFreeF}{6.53}

\newcommand{\SweepAFreeG}{20.20}

\newcommand{\SweepAFreeH}{49.67}

\newcommand{\SweepAGain}{+29.5}

\newcommand{\SweepAOpenA}{100.00}

\newcommand{\SweepAOpenB}{100.00}

\newcommand{\SweepAOpenC}{100.00}

\newcommand{\SweepAOpenD}{100.00}

\newcommand{\SweepAOpenE}{98.20}

\newcommand{\SweepAOpenF}{90.00}

\newcommand{\SweepAOpenG}{70.87}

\newcommand{\SweepAOpenH}{38.87}

\newcommand{\SweepASD}{1.97}

\newcommand{\SweepALog}{17.74}

\newcommand{\SweepALogit}{21.58}

\newcommand{\SweepAPower}{27.17}

\newcommand{\SweepAFlat}{29.82}

\newcommand{\SweepARaw}{10.60}
\newcommand{\SweepBSize}{9B}

\newcommand{\SweepBSeedA}{42}

\newcommand{\SweepBSeedACapA}{23.60}

\newcommand{\SweepBSeedACapB}{26.20}

\newcommand{\SweepBSeedACapC}{35.00}

\newcommand{\SweepBSeedACapD}{71.20}

\newcommand{\SweepBSeedACapE}{88.00}

\newcommand{\SweepBSeedACapF}{92.80}

\newcommand{\SweepBSeedACapG}{91.40}

\newcommand{\SweepBSeedACapH}{54.00}

\newcommand{\SweepBSeedACapI}{42.20}

\newcommand{\SweepBSeedALog}{7.54}

\newcommand{\SweepBSeedALogit}{6.12}

\newcommand{\SweepBSeedAPower}{19.32}

\newcommand{\SweepBSeedAFlat}{19.53}

\newcommand{\SweepBSeedARaw}{9.01}

\newcommand{\SweepBSeedB}{43}

\newcommand{\SweepBSeedBCapA}{23.60}

\newcommand{\SweepBSeedBCapB}{26.00}

\newcommand{\SweepBSeedBCapC}{38.20}

\newcommand{\SweepBSeedBCapD}{72.80}

\newcommand{\SweepBSeedBCapE}{89.80}

\newcommand{\SweepBSeedBCapF}{91.80}

\newcommand{\SweepBSeedBCapG}{89.80}

\newcommand{\SweepBSeedBCapH}{54.00}

\newcommand{\SweepBSeedBCapI}{40.80}

\newcommand{\SweepBSeedBLog}{7.51}

\newcommand{\SweepBSeedBLogit}{5.95}

\newcommand{\SweepBSeedBPower}{16.83}

\newcommand{\SweepBSeedBFlat}{17.67}

\newcommand{\SweepBSeedBRaw}{12.26}

\newcommand{\SweepBSeedC}{44}

\newcommand{\SweepBSeedCCapA}{22.40}

\newcommand{\SweepBSeedCCapB}{24.60}

\newcommand{\SweepBSeedCCapC}{36.40}

\newcommand{\SweepBSeedCCapD}{71.00}

\newcommand{\SweepBSeedCCapE}{89.20}

\newcommand{\SweepBSeedCCapF}{92.60}

\newcommand{\SweepBSeedCCapG}{92.00}

\newcommand{\SweepBSeedCCapH}{54.00}

\newcommand{\SweepBSeedCCapI}{41.40}

\newcommand{\SweepBSeedCLog}{6.52}

\newcommand{\SweepBSeedCLogit}{5.80}

\newcommand{\SweepBSeedCPower}{19.35}

\newcommand{\SweepBSeedCFlat}{20.27}

\newcommand{\SweepBSeedCRaw}{15.28}

\newcommand{\SweepBAccA}{23.20}

\newcommand{\SweepBAccB}{25.60}

\newcommand{\SweepBAccC}{36.53}

\newcommand{\SweepBAccD}{71.67}

\newcommand{\SweepBAccE}{89.00}

\newcommand{\SweepBAccF}{92.40}

\newcommand{\SweepBAccG}{91.07}

\newcommand{\SweepBGap}{+65.0}

\newcommand{\SweepBFreeA}{0.00}

\newcommand{\SweepBFreeB}{0.00}

\newcommand{\SweepBFreeC}{0.00}

\newcommand{\SweepBFreeD}{0.07}

\newcommand{\SweepBFreeE}{1.93}

\newcommand{\SweepBFreeF}{12.07}

\newcommand{\SweepBFreeG}{26.07}

\newcommand{\SweepBFreeH}{54.00}

\newcommand{\SweepBGain}{+27.9}

\newcommand{\SweepBOpenA}{100.00}

\newcommand{\SweepBOpenB}{100.00}

\newcommand{\SweepBOpenC}{100.00}

\newcommand{\SweepBOpenD}{99.80}

\newcommand{\SweepBOpenE}{95.53}

\newcommand{\SweepBOpenF}{84.73}

\newcommand{\SweepBOpenG}{69.27}

\newcommand{\SweepBOpenH}{41.47}

\newcommand{\SweepBSD}{1.14}

\newcommand{\SweepBLog}{7.19}

\newcommand{\SweepBLogit}{5.96}

\newcommand{\SweepBPower}{18.50}

\newcommand{\SweepBFlat}{19.16}

\newcommand{\SweepBRaw}{12.19}
\newcommand{\SweepCSize}{4B}

\newcommand{\SweepCSeedA}{42}

\newcommand{\SweepCSeedACapA}{16.80}

\newcommand{\SweepCSeedACapB}{17.20}

\newcommand{\SweepCSeedACapC}{19.00}

\newcommand{\SweepCSeedACapD}{32.20}

\newcommand{\SweepCSeedACapE}{54.20}

\newcommand{\SweepCSeedACapF}{65.00}

\newcommand{\SweepCSeedACapG}{71.60}

\newcommand{\SweepCSeedACapH}{52.20}

\newcommand{\SweepCSeedACapI}{37.40}

\newcommand{\SweepCSeedALog}{3.84}

\newcommand{\SweepCSeedALogit}{21.36}

\newcommand{\SweepCSeedAPower}{28.57}

\newcommand{\SweepCSeedAFlat}{31.40}

\newcommand{\SweepCSeedARaw}{14.57}

\newcommand{\SweepCSeedB}{43}

\newcommand{\SweepCSeedBCapA}{14.60}

\newcommand{\SweepCSeedBCapB}{18.00}

\newcommand{\SweepCSeedBCapC}{19.20}

\newcommand{\SweepCSeedBCapD}{30.80}

\newcommand{\SweepCSeedBCapE}{55.00}

\newcommand{\SweepCSeedBCapF}{66.60}

\newcommand{\SweepCSeedBCapG}{70.60}

\newcommand{\SweepCSeedBCapH}{49.60}

\newcommand{\SweepCSeedBCapI}{37.20}

\newcommand{\SweepCSeedBLog}{12.20}

\newcommand{\SweepCSeedBLogit}{21.30}

\newcommand{\SweepCSeedBPower}{28.69}

\newcommand{\SweepCSeedBFlat}{33.27}

\newcommand{\SweepCSeedBRaw}{24.95}

\newcommand{\SweepCSeedC}{44}

\newcommand{\SweepCSeedCCapA}{20.20}

\newcommand{\SweepCSeedCCapB}{18.20}

\newcommand{\SweepCSeedCCapC}{19.60}

\newcommand{\SweepCSeedCCapD}{30.80}

\newcommand{\SweepCSeedCCapE}{56.40}

\newcommand{\SweepCSeedCCapF}{64.80}

\newcommand{\SweepCSeedCCapG}{71.60}

\newcommand{\SweepCSeedCCapH}{49.80}

\newcommand{\SweepCSeedCCapI}{37.40}

\newcommand{\SweepCSeedCLog}{26.24}

\newcommand{\SweepCSeedCLogit}{28.50}

\newcommand{\SweepCSeedCPower}{32.31}

\newcommand{\SweepCSeedCFlat}{33.47}

\newcommand{\SweepCSeedCRaw}{10.57}

\newcommand{\SweepCAccA}{17.20}

\newcommand{\SweepCAccB}{17.80}

\newcommand{\SweepCAccC}{19.27}

\newcommand{\SweepCAccD}{31.27}

\newcommand{\SweepCAccE}{55.20}

\newcommand{\SweepCAccF}{65.47}

\newcommand{\SweepCAccG}{71.27}

\newcommand{\SweepCGap}{+50.5}

\newcommand{\SweepCFreeA}{0.00}

\newcommand{\SweepCFreeB}{0.00}

\newcommand{\SweepCFreeC}{0.00}

\newcommand{\SweepCFreeD}{0.00}

\newcommand{\SweepCFreeE}{0.20}

\newcommand{\SweepCFreeF}{5.93}

\newcommand{\SweepCFreeG}{20.73}

\newcommand{\SweepCFreeH}{50.53}

\newcommand{\SweepCGain}{+29.8}

\newcommand{\SweepCOpenA}{100.00}

\newcommand{\SweepCOpenB}{100.00}

\newcommand{\SweepCOpenC}{100.00}

\newcommand{\SweepCOpenD}{100.00}

\newcommand{\SweepCOpenE}{98.73}

\newcommand{\SweepCOpenF}{89.13}

\newcommand{\SweepCOpenG}{69.53}

\newcommand{\SweepCOpenH}{37.33}

\newcommand{\SweepCSD}{0.58}

\newcommand{\SweepCLog}{14.09}

\newcommand{\SweepCLogit}{23.72}

\newcommand{\SweepCPower}{29.85}

\newcommand{\SweepCFlat}{32.71}

\newcommand{\SweepCRaw}{16.70}
\newcommand{\SweepDSize}{4B}

\newcommand{\SweepDSeedA}{42}

\newcommand{\SweepDSeedACapA}{13.40}

\newcommand{\SweepDSeedACapB}{17.00}

\newcommand{\SweepDSeedACapC}{25.40}

\newcommand{\SweepDSeedACapD}{64.20}

\newcommand{\SweepDSeedACapE}{86.80}

\newcommand{\SweepDSeedACapF}{92.20}

\newcommand{\SweepDSeedACapG}{90.80}

\newcommand{\SweepDSeedACapH}{79.80}

\newcommand{\SweepDSeedACapI}{13.00}

\newcommand{\SweepDSeedALog}{7.61}

\newcommand{\SweepDSeedALogit}{6.27}

\newcommand{\SweepDSeedAPower}{26.05}

\newcommand{\SweepDSeedAFlat}{25.73}

\newcommand{\SweepDSeedARaw}{9.66}

\newcommand{\SweepDSeedB}{43}

\newcommand{\SweepDSeedBCapA}{11.60}

\newcommand{\SweepDSeedBCapB}{18.40}

\newcommand{\SweepDSeedBCapC}{26.20}

\newcommand{\SweepDSeedBCapD}{65.80}

\newcommand{\SweepDSeedBCapE}{86.60}

\newcommand{\SweepDSeedBCapF}{91.00}

\newcommand{\SweepDSeedBCapG}{90.80}

\newcommand{\SweepDSeedBCapH}{78.80}

\newcommand{\SweepDSeedBCapI}{14.60}

\newcommand{\SweepDSeedBLog}{7.86}

\newcommand{\SweepDSeedBLogit}{4.68}

\newcommand{\SweepDSeedBPower}{23.29}

\newcommand{\SweepDSeedBFlat}{23.67}

\newcommand{\SweepDSeedBRaw}{10.02}

\newcommand{\SweepDSeedC}{44}

\newcommand{\SweepDSeedCCapA}{11.60}

\newcommand{\SweepDSeedCCapB}{13.80}

\newcommand{\SweepDSeedCCapC}{21.60}

\newcommand{\SweepDSeedCCapD}{63.40}

\newcommand{\SweepDSeedCCapE}{87.00}

\newcommand{\SweepDSeedCCapF}{91.80}

\newcommand{\SweepDSeedCCapG}{92.00}

\newcommand{\SweepDSeedCCapH}{81.40}

\newcommand{\SweepDSeedCCapI}{13.40}

\newcommand{\SweepDSeedCLog}{7.80}

\newcommand{\SweepDSeedCLogit}{5.57}

\newcommand{\SweepDSeedCPower}{29.09}

\newcommand{\SweepDSeedCFlat}{26.87}

\newcommand{\SweepDSeedCRaw}{9.49}

\newcommand{\SweepDAccA}{12.20}

\newcommand{\SweepDAccB}{16.40}

\newcommand{\SweepDAccC}{24.40}

\newcommand{\SweepDAccD}{64.47}

\newcommand{\SweepDAccE}{86.80}

\newcommand{\SweepDAccF}{91.67}

\newcommand{\SweepDAccG}{91.20}

\newcommand{\SweepDGap}{+33.5}

\newcommand{\SweepDFreeA}{0.00}

\newcommand{\SweepDFreeB}{0.00}

\newcommand{\SweepDFreeC}{0.00}

\newcommand{\SweepDFreeD}{0.00}

\newcommand{\SweepDFreeE}{1.60}

\newcommand{\SweepDFreeF}{22.33}

\newcommand{\SweepDFreeG}{57.73}

\newcommand{\SweepDFreeH}{80.00}

\newcommand{\SweepDGain}{+22.3}

\newcommand{\SweepDOpenA}{100.00}

\newcommand{\SweepDOpenB}{100.00}

\newcommand{\SweepDOpenC}{100.00}

\newcommand{\SweepDOpenD}{99.80}

\newcommand{\SweepDOpenE}{94.73}

\newcommand{\SweepDOpenF}{70.33}

\newcommand{\SweepDOpenG}{34.80}

\newcommand{\SweepDOpenH}{13.67}

\newcommand{\SweepDSD}{0.69}

\newcommand{\SweepDLog}{7.76}

\newcommand{\SweepDLogit}{5.51}

\newcommand{\SweepDPower}{26.15}

\newcommand{\SweepDFlat}{25.42}

\newcommand{\SweepDRaw}{9.72}
\newcommand{\SweepRows}{48,000}

\newcommand{\SweepGapMin}{33.5}

\newcommand{\SweepGapMax}{65.0}

\newcommand{\SweepGainMin}{22.3}

\newcommand{\SweepGainMax}{29.8}
\newcommand{\SweepCurves}{\begin{tabular*}{\textwidth}{@{\extracolsep{\fill}}llrrrrrrrrrr@{}}\toprule
Qwen3.5 & Task & Readout & \SweepCapA{} & \SweepCapB{} & \SweepCapC{} & \SweepCapD{} & \SweepCapE{} & \SweepCapF{} & \SweepCapG{} & \SweepCapH{} & $\Delta$ \\\midrule
\SweepASize{} & MATH & Closed & \SweepAAccA{} & \SweepAAccB{} & \SweepAAccC{} & \SweepAAccD{} & \SweepAAccE{} & \SweepAAccF{} & \SweepAAccG{} & -- & \SweepAGap{} \\
\SweepASize{} & MATH & Unassisted & \SweepAFreeA{} & \SweepAFreeB{} & \SweepAFreeC{} & \SweepAFreeD{} & \SweepAFreeE{} & \SweepAFreeF{} & \SweepAFreeG{} & \SweepAFreeH{} & \SweepAGain{} \\
\SweepASize{} & MATH & Open\% & \SweepAOpenA{} & \SweepAOpenB{} & \SweepAOpenC{} & \SweepAOpenD{} & \SweepAOpenE{} & \SweepAOpenF{} & \SweepAOpenG{} & \SweepAOpenH{} & -- \\
\SweepBSize{} & GSM8K & Closed & \SweepBAccA{} & \SweepBAccB{} & \SweepBAccC{} & \SweepBAccD{} & \SweepBAccE{} & \SweepBAccF{} & \SweepBAccG{} & -- & \SweepBGap{} \\
\SweepBSize{} & GSM8K & Unassisted & \SweepBFreeA{} & \SweepBFreeB{} & \SweepBFreeC{} & \SweepBFreeD{} & \SweepBFreeE{} & \SweepBFreeF{} & \SweepBFreeG{} & \SweepBFreeH{} & \SweepBGain{} \\
\SweepBSize{} & GSM8K & Open\% & \SweepBOpenA{} & \SweepBOpenB{} & \SweepBOpenC{} & \SweepBOpenD{} & \SweepBOpenE{} & \SweepBOpenF{} & \SweepBOpenG{} & \SweepBOpenH{} & -- \\
\SweepCSize{} & MATH & Closed & \SweepCAccA{} & \SweepCAccB{} & \SweepCAccC{} & \SweepCAccD{} & \SweepCAccE{} & \SweepCAccF{} & \SweepCAccG{} & -- & \SweepCGap{} \\
\SweepCSize{} & MATH & Unassisted & \SweepCFreeA{} & \SweepCFreeB{} & \SweepCFreeC{} & \SweepCFreeD{} & \SweepCFreeE{} & \SweepCFreeF{} & \SweepCFreeG{} & \SweepCFreeH{} & \SweepCGain{} \\
\SweepCSize{} & MATH & Open\% & \SweepCOpenA{} & \SweepCOpenB{} & \SweepCOpenC{} & \SweepCOpenD{} & \SweepCOpenE{} & \SweepCOpenF{} & \SweepCOpenG{} & \SweepCOpenH{} & -- \\
\SweepDSize{} & GSM8K & Closed & \SweepDAccA{} & \SweepDAccB{} & \SweepDAccC{} & \SweepDAccD{} & \SweepDAccE{} & \SweepDAccF{} & \SweepDAccG{} & -- & \SweepDGap{} \\
\SweepDSize{} & GSM8K & Unassisted & \SweepDFreeA{} & \SweepDFreeB{} & \SweepDFreeC{} & \SweepDFreeD{} & \SweepDFreeE{} & \SweepDFreeF{} & \SweepDFreeG{} & \SweepDFreeH{} & \SweepDGain{} \\
\SweepDSize{} & GSM8K & Open\% & \SweepDOpenA{} & \SweepDOpenB{} & \SweepDOpenC{} & \SweepDOpenD{} & \SweepDOpenE{} & \SweepDOpenF{} & \SweepDOpenG{} & \SweepDOpenH{} & -- \\
\bottomrule\end{tabular*}}
\newcommand{\SweepErrors}{\begin{tabular*}{\textwidth}{@{\extracolsep{\fill}}llrrrrrr@{}}\toprule
Qwen3.5 & Task & SD & Log sigmoid & Logit & Power & Flat tail & Raw sigmoid \\\midrule
\SweepASize{} & MATH & \SweepASD{} & \SweepALog{} & \SweepALogit{} & \SweepAPower{} & \SweepAFlat{} & \SweepARaw{} \\
\SweepBSize{} & GSM8K & \SweepBSD{} & \SweepBLog{} & \SweepBLogit{} & \SweepBPower{} & \SweepBFlat{} & \SweepBRaw{} \\
\SweepCSize{} & MATH & \SweepCSD{} & \SweepCLog{} & \SweepCLogit{} & \SweepCPower{} & \SweepCFlat{} & \SweepCRaw{} \\
\SweepDSize{} & GSM8K & \SweepDSD{} & \SweepDLog{} & \SweepDLogit{} & \SweepDPower{} & \SweepDFlat{} & \SweepDRaw{} \\
\bottomrule\end{tabular*}}
\newcommand{\SweepDetail}{\begin{tabular*}{\textwidth}{@{\extracolsep{\fill}}llrrrrrrrrrr@{}}\toprule
Qwen3.5 & Task & Seed & \SweepCapA{} & \SweepCapB{} & \SweepCapC{} & \SweepCapD{} & \SweepCapE{} & \SweepCapF{} & \SweepCapG{} & \SweepCapH{} & Open \\\midrule
\SweepASize{} & MATH & \SweepASeedA{} & \SweepASeedACapA{} & \SweepASeedACapB{} & \SweepASeedACapC{} & \SweepASeedACapD{} & \SweepASeedACapE{} & \SweepASeedACapF{} & \SweepASeedACapG{} & \SweepASeedACapH{} & \SweepASeedACapI{} \\
\SweepASize{} & MATH & \SweepASeedB{} & \SweepASeedBCapA{} & \SweepASeedBCapB{} & \SweepASeedBCapC{} & \SweepASeedBCapD{} & \SweepASeedBCapE{} & \SweepASeedBCapF{} & \SweepASeedBCapG{} & \SweepASeedBCapH{} & \SweepASeedBCapI{} \\
\SweepASize{} & MATH & \SweepASeedC{} & \SweepASeedCCapA{} & \SweepASeedCCapB{} & \SweepASeedCCapC{} & \SweepASeedCCapD{} & \SweepASeedCCapE{} & \SweepASeedCCapF{} & \SweepASeedCCapG{} & \SweepASeedCCapH{} & \SweepASeedCCapI{} \\
\SweepBSize{} & GSM8K & \SweepBSeedA{} & \SweepBSeedACapA{} & \SweepBSeedACapB{} & \SweepBSeedACapC{} & \SweepBSeedACapD{} & \SweepBSeedACapE{} & \SweepBSeedACapF{} & \SweepBSeedACapG{} & \SweepBSeedACapH{} & \SweepBSeedACapI{} \\
\SweepBSize{} & GSM8K & \SweepBSeedB{} & \SweepBSeedBCapA{} & \SweepBSeedBCapB{} & \SweepBSeedBCapC{} & \SweepBSeedBCapD{} & \SweepBSeedBCapE{} & \SweepBSeedBCapF{} & \SweepBSeedBCapG{} & \SweepBSeedBCapH{} & \SweepBSeedBCapI{} \\
\SweepBSize{} & GSM8K & \SweepBSeedC{} & \SweepBSeedCCapA{} & \SweepBSeedCCapB{} & \SweepBSeedCCapC{} & \SweepBSeedCCapD{} & \SweepBSeedCCapE{} & \SweepBSeedCCapF{} & \SweepBSeedCCapG{} & \SweepBSeedCCapH{} & \SweepBSeedCCapI{} \\
\SweepCSize{} & MATH & \SweepCSeedA{} & \SweepCSeedACapA{} & \SweepCSeedACapB{} & \SweepCSeedACapC{} & \SweepCSeedACapD{} & \SweepCSeedACapE{} & \SweepCSeedACapF{} & \SweepCSeedACapG{} & \SweepCSeedACapH{} & \SweepCSeedACapI{} \\
\SweepCSize{} & MATH & \SweepCSeedB{} & \SweepCSeedBCapA{} & \SweepCSeedBCapB{} & \SweepCSeedBCapC{} & \SweepCSeedBCapD{} & \SweepCSeedBCapE{} & \SweepCSeedBCapF{} & \SweepCSeedBCapG{} & \SweepCSeedBCapH{} & \SweepCSeedBCapI{} \\
\SweepCSize{} & MATH & \SweepCSeedC{} & \SweepCSeedCCapA{} & \SweepCSeedCCapB{} & \SweepCSeedCCapC{} & \SweepCSeedCCapD{} & \SweepCSeedCCapE{} & \SweepCSeedCCapF{} & \SweepCSeedCCapG{} & \SweepCSeedCCapH{} & \SweepCSeedCCapI{} \\
\SweepDSize{} & GSM8K & \SweepDSeedA{} & \SweepDSeedACapA{} & \SweepDSeedACapB{} & \SweepDSeedACapC{} & \SweepDSeedACapD{} & \SweepDSeedACapE{} & \SweepDSeedACapF{} & \SweepDSeedACapG{} & \SweepDSeedACapH{} & \SweepDSeedACapI{} \\
\SweepDSize{} & GSM8K & \SweepDSeedB{} & \SweepDSeedBCapA{} & \SweepDSeedBCapB{} & \SweepDSeedBCapC{} & \SweepDSeedBCapD{} & \SweepDSeedBCapE{} & \SweepDSeedBCapF{} & \SweepDSeedBCapG{} & \SweepDSeedBCapH{} & \SweepDSeedBCapI{} \\
\SweepDSize{} & GSM8K & \SweepDSeedC{} & \SweepDSeedCCapA{} & \SweepDSeedCCapB{} & \SweepDSeedCCapC{} & \SweepDSeedCCapD{} & \SweepDSeedCCapE{} & \SweepDSeedCCapF{} & \SweepDSeedCCapG{} & \SweepDSeedCCapH{} & \SweepDSeedCCapI{} \\
\bottomrule\end{tabular*}}
\newcommand{\SweepForecasts}{\begin{tabular*}{\textwidth}{@{\extracolsep{\fill}}llrrrrrr@{}}\toprule
Qwen3.5 & Task & Seed & Log sigmoid & Logit & Power & Flat tail & Raw sigmoid \\\midrule
\SweepASize{} & MATH & \SweepASeedA{} & \SweepASeedALog{} & \SweepASeedALogit{} & \SweepASeedAPower{} & \SweepASeedAFlat{} & \SweepASeedARaw{} \\
\SweepASize{} & MATH & \SweepASeedB{} & \SweepASeedBLog{} & \SweepASeedBLogit{} & \SweepASeedBPower{} & \SweepASeedBFlat{} & \SweepASeedBRaw{} \\
\SweepASize{} & MATH & \SweepASeedC{} & \SweepASeedCLog{} & \SweepASeedCLogit{} & \SweepASeedCPower{} & \SweepASeedCFlat{} & \SweepASeedCRaw{} \\
\SweepBSize{} & GSM8K & \SweepBSeedA{} & \SweepBSeedALog{} & \SweepBSeedALogit{} & \SweepBSeedAPower{} & \SweepBSeedAFlat{} & \SweepBSeedARaw{} \\
\SweepBSize{} & GSM8K & \SweepBSeedB{} & \SweepBSeedBLog{} & \SweepBSeedBLogit{} & \SweepBSeedBPower{} & \SweepBSeedBFlat{} & \SweepBSeedBRaw{} \\
\SweepBSize{} & GSM8K & \SweepBSeedC{} & \SweepBSeedCLog{} & \SweepBSeedCLogit{} & \SweepBSeedCPower{} & \SweepBSeedCFlat{} & \SweepBSeedCRaw{} \\
\SweepCSize{} & MATH & \SweepCSeedA{} & \SweepCSeedALog{} & \SweepCSeedALogit{} & \SweepCSeedAPower{} & \SweepCSeedAFlat{} & \SweepCSeedARaw{} \\
\SweepCSize{} & MATH & \SweepCSeedB{} & \SweepCSeedBLog{} & \SweepCSeedBLogit{} & \SweepCSeedBPower{} & \SweepCSeedBFlat{} & \SweepCSeedBRaw{} \\
\SweepCSize{} & MATH & \SweepCSeedC{} & \SweepCSeedCLog{} & \SweepCSeedCLogit{} & \SweepCSeedCPower{} & \SweepCSeedCFlat{} & \SweepCSeedCRaw{} \\
\SweepDSize{} & GSM8K & \SweepDSeedA{} & \SweepDSeedALog{} & \SweepDSeedALogit{} & \SweepDSeedAPower{} & \SweepDSeedAFlat{} & \SweepDSeedARaw{} \\
\SweepDSize{} & GSM8K & \SweepDSeedB{} & \SweepDSeedBLog{} & \SweepDSeedBLogit{} & \SweepDSeedBPower{} & \SweepDSeedBFlat{} & \SweepDSeedBRaw{} \\
\SweepDSize{} & GSM8K & \SweepDSeedC{} & \SweepDSeedCLog{} & \SweepDSeedCLogit{} & \SweepDSeedCPower{} & \SweepDSeedCFlat{} & \SweepDSeedCRaw{} \\
\bottomrule\end{tabular*}}

\newcommand{\StudyLoss}{362.747}
\newcommand{\StudyPred}{0.2216, 0.2217, 0.2254, 0.4062}
\newcommand{\StudyParam}{0.2216, 0.5750, 2.0659, 0.1504}
\newcommand{\StudyTail}{22.50}
\newcommand{\StudyAnchor}{2.18}
\newcommand{\StudySpan}{10.67--32.92}
\newcommand{\StudyMoves}{0}
\newcommand{\StudyCapG}{1024}
\newcommand{\StudyCapF}{768}
\newcommand{\StudyCapE}{512}
\newcommand{\StudyCapD}{384}
\newcommand{\StudyCapC}{256}
\newcommand{\StudyCapB}{128}
\newcommand{\StudyCapA}{64}
\newcommand{\StudyGtest}{512, 1024}
\newcommand{\StudyGtrain}{128, 192, 256, 320}
\newcommand{\StudyMtest}{512, 1024, 2048}
\newcommand{\StudyMtrain}{192, 256, 320, 384}
\newcommand{\StudyDenseHold}{640, 1024, 1536, 2048}
\newcommand{\StudyDenseAdd}{512}
\newcommand{\StudyNativeHold}{2048, 4096}
\newcommand{\StudyNativeAdd}{1024}
\newcommand{\StudyRuns}{10}
\newcommand{\StudyDF}{1}
\newcommand{\StudySeed}{2026}
\newcommand{\StudyDraws}{1000}
\newcommand{\StudyMixed}{\begin{tabular*}{\textwidth}{@{\extracolsep{\fill}}llrrrrrr@{}}\toprule
Model & Task & L & S & F & L$-$S & F$-$S & L$-$F \\\midrule
MiniCPM5-2B & MATH & 4.00 & 1.52 & 2.71 & $[0.4,4.1]$ & $[-1.0,2.5]$ & $[-0.8,3.0]$ \\
Qwen3.5-4B & MATH & 3.35 & 3.08 & 2.59 & $[-1.2,2.8]$ & $[-3.1,2.8]$ & $[-2.0,3.6]$ \\
Gemma-4-E4B & MATH & 7.81 & 2.10 & 2.54 & $[2.0,7.2]$ & $[-1.9,1.7]$ & $[1.6,7.2]$ \\
Qwen3.5-9B & MATH & 4.48 & 4.30 & 2.66 & $[-0.8,2.4]$ & $[-3.2,1.7]$ & $[-1.4,3.6]$ \\
Gemma-4-12B & MATH & 6.22 & 4.04 & 1.34 & $[1.1,5.0]$ & $[-3.8,0.6]$ & $[3.0,6.2]$ \\
MiniCPM5-2B & GSM8K & 2.62 & 2.07 & 3.09 & $[-2.6,2.7]$ & $[-1.2,1.6]$ & $[-2.9,1.9]$ \\
Qwen3.5-4B & GSM8K & 4.31 & 2.65 & 1.28 & $[0.7,4.8]$ & $[-1.7,1.1]$ & $[1.2,4.6]$ \\
Gemma-4-E4B & GSM8K & 8.05 & 2.78 & 2.16 & $[1.8,7.3]$ & $[-2.2,1.0]$ & $[1.9,8.1]$ \\
\bottomrule\end{tabular*}}
\newcommand{\StudyRelax}{\begin{tabular*}{\textwidth}{@{\extracolsep{\fill}}llrrrrrr@{}}\toprule
Model & Task & L & S & F & L$-$S & F$-$S & L$-$F \\\midrule
MiniCPM5-2B & MATH & 4.00 & 1.52 & 2.71 & $[0.4,4.1]$ & $[-1.0,2.5]$ & $[-0.8,3.0]$ \\
Qwen3.5-4B & MATH & 3.35 & 3.08 & 2.59 & $[-1.2,2.8]$ & $[-3.1,2.8]$ & $[-2.0,3.6]$ \\
Gemma-4-E4B & MATH & 6.12 & 2.59 & 3.69 & $[0.5,5.9]$ & $[-1.6,2.9]$ & $[-0.6,5.2]$ \\
Qwen3.5-9B & MATH & 4.48 & 4.30 & 2.66 & $[-0.8,2.4]$ & $[-3.2,1.7]$ & $[-1.4,3.6]$ \\
Gemma-4-12B & MATH & 5.84 & 2.82 & 1.33 & $[0.9,4.1]$ & $[-3.5,0.2]$ & $[2.5,5.8]$ \\
MiniCPM5-2B & GSM8K & 2.62 & 2.07 & 3.09 & $[-2.6,2.7]$ & $[-1.2,1.6]$ & $[-2.9,1.9]$ \\
Qwen3.5-4B & GSM8K & 3.70 & 1.12 & 1.18 & $[-0.2,4.1]$ & $[-1.8,1.0]$ & $[0.7,4.1]$ \\
Gemma-4-E4B & GSM8K & 6.53 & 3.62 & 2.58 & $[0.8,6.4]$ & $[-2.7,2.0]$ & $[0.4,6.4]$ \\
\bottomrule\end{tabular*}}
\newcommand{\StudyEarly}{\begin{tabular*}{\textwidth}{@{\extracolsep{\fill}}llrrrrrrrr@{}}\toprule
Model & Task/seed & L & S & F & U & Raw & L$-$S & F$-$S & L$-$F \\\midrule
Qwen3.5-9B & MATH & 21.45 & 14.48 & 32.29 & 4.23 & 19.95 & $[-4.5,13.2]$ & $[8.3,23.2]$ & $[-17.1,-4.7]$ \\
Qwen3.5-9B & GSM8K & 6.76 & 7.43 & 21.67 & 7.85 & 9.34 & $[-7.3,8.4]$ & $[5.5,24.5]$ & $[-19.0,-9.6]$ \\
Qwen3.5-4B & MATH & 21.39 & 19.66 & 33.33 & 19.22 & 28.79 & $[-9.5,8.0]$ & $[4.7,20.2]$ & $[-19.7,-6.0]$ \\
Qwen3.5-4B & GSM8K & 7.42 & 7.51 & 31.67 & 6.46 & 9.84 & $[-12.8,10.1]$ & $[10.6,33.9]$ & $[-28.5,-18.6]$ \\
\midrule
Qwen3.5-9B & 42 & 13.40 & 18.89 & 32.25 & 8.03 & 16.43 & $[-14.9,3.0]$ & $[6.1,21.6]$ & $[-25.5,-12.3]$ \\
Qwen3.5-9B & 43 & 7.32 & 11.06 & 25.50 & 15.09 & 11.55 & $[-10.6,5.1]$ & $[8.6,21.9]$ & $[-22.9,-11.3]$ \\
Qwen3.5-9B & 44 & 17.95 & 17.89 & 31.12 & 31.12 & 31.13 & $[-10.8,7.5]$ & $[5.4,19.9]$ & $[-20.5,-4.7]$ \\
Qwen3.5-4B & 42 & 5.70 & 4.12 & 28.50 & 20.83 & 25.58 & $[-15.9,4.1]$ & $[7.0,24.7]$ & $[-26.2,-15.8]$ \\
Qwen3.5-4B & 43 & 2.77 & 4.36 & 24.50 & 19.80 & 22.50 & $[-17.4,3.9]$ & $[4.1,22.6]$ & $[-25.6,-12.2]$ \\
Qwen3.5-4B & 44 & 3.07 & 7.35 & 22.00 & 13.70 & 19.00 & $[-13.0,3.2]$ & $[3.7,21.7]$ & $[-23.8,-7.3]$ \\
\midrule
Qwen3.5-9B & Seed SD & 5.33 & 4.26 & 3.62 & 11.83 & 10.19 & -- & -- & -- \\
Qwen3.5-4B & Seed SD & 1.61 & 1.80 & 3.28 & 3.86 & 3.29 & -- & -- & -- \\
\bottomrule\end{tabular*}}
\newcommand{\StudySensitivity}{\begin{tabular*}{\textwidth}{@{\extracolsep{\fill}}llrrrrrrrrrr@{}}\toprule
Qwen3.5 & Task/seed & Anchor & Last & Tight MAE & S4 & S5 & L5 & F5 & L$-$S & F$-$S & L$-$F \\\midrule
9B & MATH & 2.18 & 22.50 & 10.67--32.92 & 15.60 & 1.65 & 2.63 & 7.19 & $[-16.4,3.3]$ & $[-13.4,8.1]$ & $[-8.7,2.5]$ \\
9B & GSM8K & 0.53 & 29.96 & 2.06--20.42 & 7.11 & 2.78 & 3.73 & 6.25 & $[-6.8,2.8]$ & $[-2.5,6.4]$ & $[-7.9,2.4]$ \\
4B & MATH & 1.49 & 17.47 & 15.16--31.47 & 21.61 & 18.69 & 1.47 & 11.56 & $[-19.0,3.4]$ & $[-12.2,12.5]$ & $[-13.6,-1.3]$ \\
4B & GSM8K & 0.30 & 22.24 & 0.66--12.69 & 7.82 & 5.10 & 3.06 & 7.19 & $[-6.0,4.2]$ & $[-3.8,8.8]$ & $[-8.9,3.3]$ \\
\midrule
9B & 42 & 1.38 & 22.21 & 12.95--30.48 & 21.76 & 5.30 & 5.71 & 22.34 & $[-10.9,7.6]$ & $[5.6,23.3]$ & $[-20.6,-11.7]$ \\
9B & 43 & 1.30 & 24.97 & 5.74--24.27 & 13.71 & 13.74 & 2.29 & 19.37 & $[-16.3,4.3]$ & $[0.9,20.2]$ & $[-20.1,-9.6]$ \\
9B & 44 & 1.11 & 5.00 & 26.92--31.75 & 20.31 & 3.93 & 6.71 & 20.16 & $[-10.8,9.4]$ & $[3.4,21.5]$ & $[-17.9,-7.8]$ \\
4B & 42 & 1.24 & 27.35 & 5.31--27.90 & 4.88 & 0.81 & 4.91 & 17.66 & $[-10.4,5.4]$ & $[0.1,19.5]$ & $[-18.7,-4.6]$ \\
4B & 43 & 1.29 & 28.83 & 1.62--22.16 & 4.95 & 7.05 & 3.89 & 17.34 & $[-12.9,5.6]$ & $[0.7,18.5]$ & $[-20.1,-3.1]$ \\
4B & 44 & 1.84 & 32.44 & 4.91--20.77 & 7.08 & 15.25 & 3.72 & 20.47 & $[-20.3,1.9]$ & $[-0.6,17.5]$ & $[-22.4,-6.7]$ \\
\bottomrule\end{tabular*}}
\newcommand{\StudyMatched}{\begin{tabular*}{\textwidth}{@{\extracolsep{\fill}}llrrrrr@{}}\toprule
Model & Task/seed & Wider MAE & F (five) & L$-$F (five) & L$-$S (four) & F$-$S (four) \\\midrule
Qwen3.5-9B & MATH & 3.69--35.42 & 7.19 & $-4.6\,[-8.7,2.5]$ & $4.4\,[-7.6,10.2]$ & $19.1\,[9.2,24.7]$ \\
Qwen3.5-9B & GSM8K & 2.06--25.42 & 6.25 & $-2.5\,[-7.9,2.4]$ & $-2.6\,[-11.4,6.1]$ & $16.6\,[5.6,27.2]$ \\
Qwen3.5-4B & MATH & 7.97--36.46 & 11.56 & $-10.1\,[-13.6,-1.3]$ & $-0.3\,[-13.4,5.4]$ & $15.6\,[5.0,22.1]$ \\
Qwen3.5-4B & GSM8K & 0.66--34.17 & 7.19 & $-4.1\,[-8.9,3.3]$ & $-3.5\,[-17.7,6.6]$ & $26.2\,[11.1,37.5]$ \\
Qwen3.5-9B & 42 & 10.58--35.38 & 22.34 & $-16.6\,[-20.6,-11.7]$ & $-7.5\,[-18.1,1.8]$ & $15.0\,[6.7,24.7]$ \\
Qwen3.5-9B & 43 & 5.18--29.25 & 19.37 & $-17.1\,[-20.1,-9.6]$ & $-6.2\,[-13.2,4.9]$ & $15.7\,[9.5,25.3]$ \\
Qwen3.5-9B & 44 & 8.89--34.25 & 20.16 & $-13.4\,[-17.9,-7.8]$ & $-1.2\,[-13.5,6.5]$ & $14.9\,[6.0,22.1]$ \\
Qwen3.5-4B & 42 & 1.76--32.88 & 17.66 & $-12.7\,[-18.7,-4.6]$ & $0.1\,[-19.4,4.1]$ & $27.2\,[7.3,28.0]$ \\
Qwen3.5-4B & 43 & 0.45--27.02 & 17.34 & $-13.5\,[-20.1,-3.1]$ & $-2.3\,[-20.6,4.8]$ & $23.0\,[4.3,26.0]$ \\
Qwen3.5-4B & 44 & 4.91--25.75 & 20.47 & $-16.7\,[-22.4,-6.7]$ & $-3.3\,[-15.6,5.1]$ & $19.0\,[6.7,26.3]$ \\
\bottomrule\end{tabular*}}

\newcommand{\perThousand}[1]{\expandafter\scaleGain#1\relax}
\def\scaleGain#1.#2#3#4#5#6#7\relax{\number\numexpr#2#3#4\relax.#5#6#7}
\newtheorem{assumption}{Assumption}
\newtheorem{theorem}{Theorem}
\newtheorem{proposition}{Proposition}
\newtheorem{corollary}{Corollary}
\newcommand{\ind}{\mathbb{I}}
\newcommand{\E}{\mathbb E}
\newcommand{\AIC}{\mathrm{AIC}}

\title{Forecasting Short-Budget Reasoning Accuracy:\\ Grid Artifacts, Extrapolation Limits, and Readout Sensitivity}
\author{%
  \textbf{\FirstAuthor}$^{*,1,2}$\qquad\textbf{\SecondAuthor}$^{*,3}$\\[4pt]
  \begin{minipage}{\textwidth}
    \centering\normalfont\small
    $^{1}$\FirstAffiliation\\[2pt]
    $^{2}$\SecondAffiliation\\[2pt]
    $^{3}$\ThirdAffiliation\\[3pt]
    \footnotesize $^{*}$Equal contribution.
  \end{minipage}}
\begin{document}
\maketitle
\begin{abstract}

How far can early measurements predict reasoning accuracy? We evaluate \SweepRows{} native thinking outputs from two Qwen checkpoints on MATH and GSM8K, with \SweepN{} questions per task and \SweepCount{} seeds. With four short anchors in this setting, sigmoids outperform flat tails on MATH and logit gives the lowest mean error on GSM8K. We fit curves on short prefixes and test them on longer prefixes of the same questions. We rescore the same traces at each token cap. Without intervention, doubling the cap from \SweepCapG{} to \SweepCapH{} raises strict accuracy by \SweepGainMin{} to \SweepGainMax{} percentage points. At \SweepCapG{}, closing unfinished blocks and prompting for an answer adds \SweepGapMin{} to \SweepGapMax{} points over unassisted readout. On MBPP, changing how a sandbox treats self-tests reverses the sign of a budget gain on identical programs.
\end{abstract}

\section{Introduction}
\label{sec:intro}
\begin{figure*}[t]
\centering
\includegraphics[width=\textwidth]{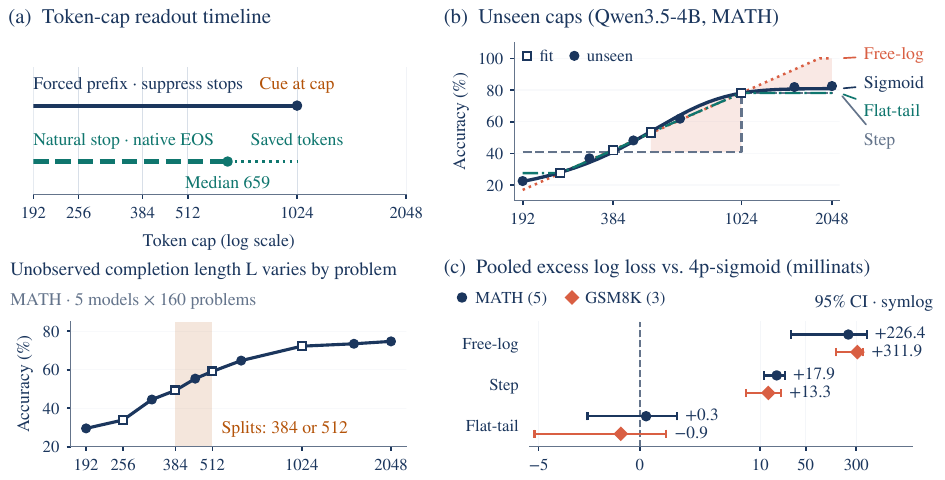}
\caption{(a) The median observed Qwen3.5-4B prefix at \CapF{} differs from latent $L$. (b) Squares mark fit anchors and dots mark held-out MATH caps. (c) Excess log loss relative to the sigmoid, with paired refit intervals across questions (\RefitN{} draws). Flat tails remain competitive on both tasks.}
\label{fig:teaser}
\end{figure*}

How many reasoning tokens does a math problem need? Suppose a solver improves sharply between \CapB{} and \CapD{} tokens, then makes smaller gains. A fitted step gives a simple answer, the first cap on its upper plateau. Yet if the solver improves steadily with each doubling, a coarse sweep may yield exactly the same split. The distinction matters when predicting accuracy at a cap that was never measured (Figure~\ref{fig:teaser}).

A forecast requires two choices. First, which observations should constrain the unmeasured tail? A flat continuation assumes the last observation captures all remaining progress. A sigmoid can learn a plateau, but several plateau heights may explain the same early measurements. Second, what counts as success? Longer traces are more likely to finish before the cap. That changes how often the model gets a separate request for an answer, and how often a program includes its own tests.

We follow one sampled path per question and seed, holding questions fixed across budgets. Our primary comparison measures mean absolute error (MAE) at caps withheld from fitting. We contrast early forecasts with grids that already cover much of the rise.

A practical choice arises when the budget expires inside a \texttt{<think>} block. Should the system ask for an answer now or let the model keep working? On MATH \citep{hendrycks2021math} and GSM8K we compare these choices by scoring the same prefix with and without an answer request.
\section{A Completion-Threshold Model}
\label{sec:theory}
Write $\E$ for expectation and $\ind$ for an indicator. Fix a model, a distribution over problems $x$, and a readout procedure. Write $s(x,B)$ for the probability of success when the procedure receives a prefix of length $B$, and $A(B)=\E_x s(x,B)$.
\begin{assumption}[Completion]\label{ass:thresh}
Each problem has a positive sufficient length $L$ and success rates $0\le q_0\le q_1\le1$, all functions of $x$, such that
\[
s(x,B)=q_0+(q_1-q_0)\ind\{L\le B\}.
\]
\end{assumption}
\begin{assumption}[Gain independence]\label{ass:indep}
The gain $D=q_1-q_0$ is independent of $L$.
\end{assumption}

\begin{proposition}[Accuracy as a distribution function]\label{prop:cdf}
Let $a_0=\E q_0$, $\Delta=\E D>0$ and $F(B)=\Pr(L\le B)$. Under Assumptions~\ref{ass:thresh} and~\ref{ass:indep},
\[
A(B)=a_0+\Delta F(B).
\]
\end{proposition}
Let $T$ be native stop time and $Y$ natural success at cap $B$. Set $c(x,B)=\E[Y\mid x,T\le B]$. Assume $\E[Y\mid x,T>B]=s(x,B)$, the marginal forced success given $x$. This excludes selection on unfinished paths.
\begin{proposition}[Stopping coupling]\label{prop:eos}
In this coupling the change in natural relative to forced accuracy $\Gamma=A_{\rm nat}-A$ satisfies
\[
 \Gamma(B)=\E[\ind\{T\le B\}(c(x,B)-s(x,B))].
\]
For $\rho=\Pr(T<L)$, $|\Gamma(B)|\le\min\{\Pr(T\le B),F(B)+\rho\}$. The error in replacing $s$ by $q_1$ in the display is at most $1-F(B)$.
\end{proposition}

Proposition~\ref{prop:cdf} predicts nondecreasing population accuracy. Individual draws may still lose correctness. Proposition~\ref{prop:eos} bounds the policy gap by the fraction that stop under the coupling. Native stopping alone gives no sign prediction because completed answers can be harder to parse.

\paragraph{Location and grid resolution.}
If $\log L$ is normal or logistic with mean $\mu$ and standard deviation $\sigma$, Theorem~\ref{thm:logistic} puts both half the rise and maximum slope in log budget at $B=e^\mu$. Shrinking $\sigma$ yields a step away from the midpoint. Without independence, the rise weights lengths by their expected gain. A monotone curve alone cannot identify this mechanism.

For ordered caps $B_i$, index a split after cap $j$ by $h_i=\ind\{i>j\}$. Put $t_i=\log(1+B_i)$ and define the residual of the best affine approximation to a unit step by
\[
 c_j=\min_{\alpha,\beta}\sum_i(h_i-\alpha-\beta t_i)^2.
\]
If the probabilities are exactly $a_0+\Delta h_i$, Theorem~\ref{thm:aic} bounds the log-line criterion minus the step criterion below by $4nc_j\Delta^2-2$ for $n$ trials per cap. Here the Akaike criterion is twice the parameter count minus twice the maximized expected Bernoulli log likelihood, counting two line parameters and three for the step including its split \citep{akaike1974aic,burnham2002model}. The bound depends on the grid. It gives no guarantee for noisy data or sloping plateaus.
\section{Experimental Protocol}
\label{sec:protocol}
\paragraph{Panel.}
We use the MATH questions from the mathematics subset of ProcessBench \citep{zheng2025processbench}. Each correct reference solution with an extractable answer was paired with an erroneous solution to a different question from the same generator and a similar length range. Generation uses the question and gold answer from the correct side, with only the question visible to the solver. Because matching selects for extractable answers, the resulting accuracy may differ from what a random benchmark sample would yield.

\paragraph{Models and budgets.}
The coarse grid is $\{\Grid\}$ tokens. A separate dense MATH sweep fits $\{\Anchors\}$ and tests $\{\HeldCaps\}$, including caps below and above the fitted range.

We evaluate Qwen3.5 \citep{qwen2026qwen35}, Gemma 4 \citep{gemmateam2026gemma4} and MiniCPM5-2B \citep{openbmb2026minicpm5}. The coarse panel covers \ModelA{}, \ModelB{}, \ModelC{}, \ModelD{}, \ModelE{}, \ModelF{} and \ModelG{}. The denser sweeps cover the subsets in Table~\ref{tab:mixed}. For GSM8K \citep{cobbe2021gsm8k} we fit $\{\GsmAnchors\}$ and test $\{\GsmHeld\}$. Each task has \NItems{} questions. These sweeps use seed \BaseSeed{} for dense forecasts, temperature \Temperature{} and nucleus probability \TopP{}. We disable native thinking and append \verb!\nReasoning:\n! to the chat template. We separately test native thinking on both Qwen checkpoints in Table~\ref{tab:early}. A budget counts generated prefix tokens, including the first stop if present, and excludes prompts and answer suffixes.

\paragraph{Coupled generation.}
For each problem we slice a draw at the largest coarse cap with stop tokens suppressed and a separate draw with native stopping enabled, using the same seed for both draws within a batch. For an unfinished prefix the model receives the cue \verb!\nFinal answer: \boxed{! and up to \LongCap{} additional tokens.
Identical prefixes share the sampled suffix, whereas we score a completed natural trace directly without a box cue and count any missing extraction as an error. Sharing draws improves comparability but creates dependence both across caps and across arms.

\paragraph{Estimation.}
At each split we fit the two group means, pooling them if the first exceeds the second. We maximize the sum of marginal Bernoulli log likelihoods, taking the earliest split on ties. A flat fit has no identifiable location. Shared paths make this a descriptive score. We retain question clusters when estimating uncertainty.
\paragraph{Pairing.}
For each model we count which problems change status between natural caps and condition the exact two-sided McNemar test on that discordant count \citep{mcnemar1947}. We use Holm adjustment over the full set of model comparisons and report the contrast between policies at each cap as a separate descriptive series.

\section{What the coarse grid measures}
\label{sec:results}
\subsection{A common split with different slopes}
\paragraph{Why the splits cluster.}
All \NCells{} fitted steps put the first upper cap at \SplitLo{} or \SplitHi{} tokens. The underlying changes are less uniform. Across \PairCount{} natural question--model pairs, extending the cap from \CapB{} to \CapD{} corrects \Win{} errors but introduces \Loss{} new ones. A model that simply crossed a fixed threshold on each problem and always stayed correct thereafter could not produce these reversals. The completion model describes a change in success probability, so a better chance of success can coexist with a worse answer on an individual draw.

A step averages all caps on each side of the split.
Central splits separate many low and high scores even when gains begin early.
For \ModelD{}, the first doubling yields more than the next, which crosses the natural split.

The split obscures the return over a particular interval, which we can estimate without fitting a curve.
For the doubling in the introduction, natural accuracy gains $\PoolGain$ percentage points (pp) with a question-cluster interval (\BootReps{} draws) of $[\PoolLow,\PoolHigh]$. The gain remains significant after Holm adjustment for every model.
To compare intervals of unequal width, we divide each accuracy gain by the number of additional tokens allowed. The last gain has a 95\% bootstrap interval (\BootReps{} draws) of $[\TailLower,\TailUpper]$ pp per \CapA{} tokens.
The largest estimated marginal return occurs before either fitted split, although adjacent intervals overlap and remain statistically uncertain.

The successive pooled gains per \CapA{} tokens are \SlopeList{} pp. To check how much the grid itself contributes to the split, we replace every curve by a noiseless line in $\log B$ through its endpoints. All \NCells{} lines select \ControlCap{} tokens. The split therefore cannot distinguish a threshold from gradual improvement on this design. As a sanity check, requiring a valid line at zero artificially limits its slope and reverses every observed-range line versus step ranking.

\section{Forecasting withheld caps}\label{sec:forecast}
We forecast the fraction correct at each test cap under natural stopping. The error is the absolute difference between predicted and measured accuracy, averaged equally across withheld caps and reported in percentage points. This target gives a missed gain the same weight as an overshoot of the same size. A score based on the log probability of each answer can instead depend heavily on how we clip a prediction near certainty.

\paragraph{Three forecasts.}
Let $x=\log(B/B_{\min})$ where $B_{\min}$ is the smallest anchor, and let $g(v)=1/(1+\exp(-v))$. Logit (L) fits $g(\alpha+\beta x)$ by Bernoulli likelihood with free intercept and slope. Flat tail (F) connects adjacent measured accuracies linearly in $x$ and carries each endpoint outward. Our regularized log-budget sigmoid (S) fits
\[
 p(B)=a+(u-a)g((x-c)/w).
\]
Here $a,u$ are the lower and upper probabilities, $c$ is the midpoint and $w$ sets the width. Logit fixes the asymptotes at zero and one for an increasing fit. S allows incomplete saturation but penalizes very narrow or broad transitions.

We minimize total negative Bernoulli log likelihood plus half the square of $\log(w/0.5)$. We search ordered levels $0\le a<u\le1$ in increments of $.05$, equally space 17 centers across the observed log range and try widths $.08,.125,.2,.32,.5,.8,1.25,2,4$. A finite grid makes every refit reproducible. Both the grid and penalty restrict which forecasts are available. We use the same settings throughout this exploratory analysis.

\paragraph{Paired uncertainty.}
We resample \NItems{} question indices with replacement within each task. Each draw carries all caps, checkpoints, seeds and scoring rules together. We reestimate every L coefficient, repeat the full S search and reconstruct F from the new means. We recompute test accuracies on the same indices and subtract MAEs within each draw. Tables report pointwise percentile intervals from \StudyDraws{} draws (seed \StudySeed). They describe variation over problems conditional on the sampled traces. Shared problems preclude treating rows as independent replications.

\begin{table*}[t]
\centering\footnotesize\setlength{\tabcolsep}{1.5pt}
\StudyMixed
\caption{Mixed interpolation and extrapolation. Logit (L), regularized log sigmoid (S) and flat tail (F) give MAE in pp. Difference columns give paired refitted 95\% intervals. We use strict scores throughout this table. Negative differences favor the first forecast.}
\label{tab:mixed}
\end{table*}

\subsection{When anchors cover the rise}\label{sec:robust}
Table~\ref{tab:mixed} includes both interior and exterior caps. The same test budget can serve different purposes. At \LowCap{} tokens we extrapolate below the first MATH anchor but interpolate on GSM8K. For an interior cap, the neighboring observations constrain the size of a monotone rise. Beyond the fitted range the upper limit can be almost arbitrary.

This distinction also affects the interpretation of a low average error. Several easy interpolation targets can offset a poor forecast at the largest cap. For a deployment at a single unmeasured budget, the relevant comparison should emphasize targets at a similar distance from the fitted range. We therefore report a separate experiment in which every target is above every anchor.

 All strict flat-tail versus regularized intervals on the mixed grid include zero. This leaves room for meaningful differences in either direction. Logit sometimes pays for extending a rise past the last anchor. The clearest strict example is Gemma E4B on MATH, where a nearly flat observed tail makes a continuing increase costly.

\begin{figure*}[t]
\centering
\includegraphics[width=\textwidth]{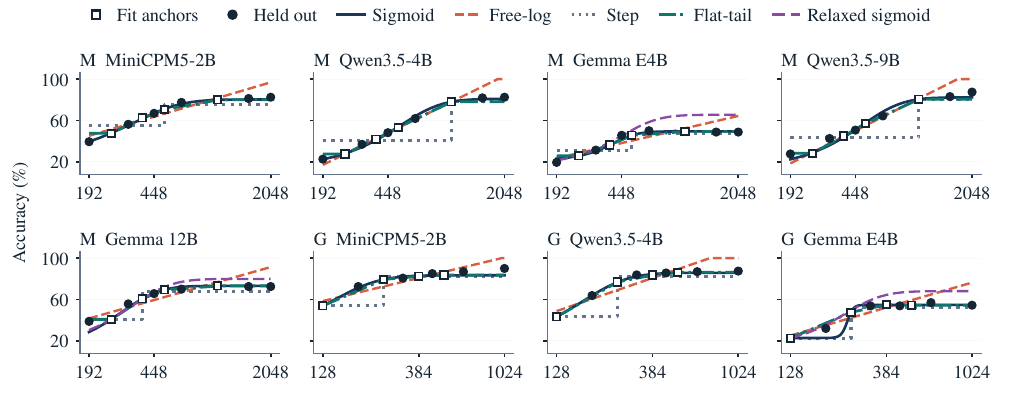}
\caption{\textbf{Forecasts on MATH (M) and GSM8K (G).} Squares mark fit anchors and dots mark held-out caps on \NItems{} questions per task at seed \BaseSeed. On this log axis, Flat-tail joins anchor means and stays constant outside them. Free-log continues its slope up to the probability bounds. All curves use strict scores except the relaxed Gemma sigmoid.}

\label{fig:hero}
\end{figure*}
A line in probability gives a more extreme illustration (Figure~\ref{fig:hero}). Extending a constant slope can push the forecast all the way to the probability boundary. A second diagnostic uses an unregularized sigmoid in raw budget, replacing $x$ by $B/H$ with $H$ the largest anchor. Using natural logarithms to score predicted probabilities, the strict step costs $\MathPenalty$ nats per outcome on MATH and $\GsmPenalty$ on GSM8K relative to that sigmoid. The refitted 95\% intervals are $\CellAGI$ and $\CellAOF$, respectively. The choice between smooth forecasts is harder than the comparison with a step.

\subsection{Forecasting native thinking}
\begin{table*}[t]
\centering\small\setlength{\tabcolsep}{2pt}
\SweepCurves
\caption{Strict accuracy (\%) over \SweepCount{} seeds. Closed forces \texttt{</think>} when needed and cues an answer. Unassisted scores the prefix alone. Open\% counts prefixes missing the tag. $\Delta$ (pp) compares Closed with Unassisted at \SweepCapG{} on Closed rows and \SweepCapH{} with \SweepCapG{} on Unassisted rows.}
\label{tab:early}
\end{table*}

We enable native \texttt{<think>} on \CtrlModelA{} and \CtrlModelB{}. Each seed (\SweepSeeds{}) covers the same \SweepN{} questions per task. Table~\ref{tab:early} averages strict accuracy across seeds. Appendix~\ref{app:B} reports individual runs.

Through \SweepCapG{} tokens we close open blocks and cue a boxed answer on paths without a stop. We fit each closed curve at \SweepFit{} and average absolute errors over \SweepTest{} and then seeds.

\paragraph{Where the rise occurs.}
Table~\ref{tab:early} shows an S-shaped rise on MATH. The larger checkpoint moves from \SweepAAccA\% to \SweepAAccC\% over the first two doublings. It reaches \SweepAAccD\% at the last anchor and \SweepAAccE\% at the first test cap. The final doubling adds less than the preceding one. At \SweepCapG{} tokens, mean accuracy and sample standard deviation across seeds are $\SweepAAccG\pm\SweepASD$\% for \SweepASize{} and $\SweepCAccG\pm\SweepCSD$\% for \SweepCSize{}.

On GSM8K much more of the rise occurs within the anchor grid. By \SweepCapD{} tokens the two models already reach \SweepBAccD\% and \SweepDAccD\%. Both peak at \SweepCapF{} and decline slightly at \SweepCapG{}. A forecast that holds the last anchor fixed still misses the improvement between the anchor and the peak.

\begin{table*}[t]
\centering\small\setlength{\tabcolsep}{2pt}
\SweepErrors
\caption{Native thinking forecasts in percentage points. SD measures variation in strict accuracy across seeds at \SweepCapG{} tokens. The remaining columns report mean absolute error on \SweepTest{} tokens. Neither sigmoid uses the regularization in Table~\ref{tab:mixed}.}
\label{tab:errors}
\end{table*}

\paragraph{Which forecast has the lowest error?}
On MATH both raw- and log-budget sigmoids beat the power law and flat tail for both checkpoints (Table~\ref{tab:errors}). The choice of scale matters. On \SweepASize{} the raw sigmoid has the lowest MAE at \SweepARaw{} pp. On \SweepCSize{} the log sigmoid wins at \SweepCLog{} pp. A common ranking across checkpoints would obscure this reversal.

GSM8K favors logit over the log sigmoid by a smaller margin. Their errors are \SweepBLogit{} versus \SweepBLog{} pp on \SweepBSize{} and \SweepDLogit{} versus \SweepDLog{} pp on \SweepDSize{}. These are descriptive differences. The seed SD measures variability of accuracy at one budget, so it cannot establish that one forecast reliably beats another. Appendix~\ref{app:B} examines how closely matched fits can diverge beyond the anchors.

\paragraph{Do the rankings repeat?}
The small GSM8K advantage repeats more consistently than the larger differences on MATH. Logit has lower error than the log sigmoid on every GSM8K seed for both models. On MATH the ordering of the two sigmoids changes with the seed even when the observed accuracy at the final cap changes little.

Consider \SweepCSize{} MATH. At seed \SweepCSeedA{} the log sigmoid forecasts the held-out caps with an error of \SweepCSeedALog{} pp, compared with \SweepCSeedARaw{} pp for the raw sigmoid. At seed \SweepCSeedC{} the log error grows to \SweepCSeedCLog{} pp and the raw error falls to \SweepCSeedCRaw{} pp. Yet the two runs end at \SweepCSeedACapG\% and \SweepCSeedCCapG\% accuracy. Looking only at agreement between the endpoints would miss the instability of the forecast.

One reason for this sensitivity is the location of the last anchor. If the first few anchors sit near the lower plateau, the final anchor must constrain both the location and the width of the rise. A narrow transition late in the interval can pass through the same observed value as a wider transition that starts earlier. These fits imply different amounts of progress at the next cap. Sampling more questions can sharpen the estimate at each anchor while leaving the interval between anchors unobserved.

\subsection{Separating budget and readout}
We truncate each \SweepCapH{}-token draw at every earlier cap, counting the first stop if present. We score only text after the last native \texttt{</think>}. An open block scores zero. These unassisted prefixes share every generated token with the corresponding closed run up to the cap.

Unassisted mean accuracy never decreases across caps in any panel. On \SweepBSize{} GSM8K it rises from \SweepBFreeG\% at \SweepCapG{} to \SweepBFreeH\% at \SweepCapH{}, a change of \SweepBGain{} pp. The open fraction falls from \SweepBOpenG\% to \SweepBOpenH\%.

At the same \SweepCapG{} prefix, the closed protocol reaches \SweepBAccG\%, a difference of \SweepBGap{} pp from unassisted scoring. It allows up to \SweepSuffix{} extra answer tokens. The gap includes both the cue and this allowance.

The two contrasts explain why a direct comparison of the last closed score with the longest unassisted score can be misleading. On GSM8K the \SweepBSize{} model gains \SweepBGain{} pp from extra tokens but gives up the larger benefit of the answer request. The \SweepDSize{} model already closes most blocks by \SweepCapG{} and gains less from the request (\SweepDGap{} pp). It reaches \SweepDFreeH\% without assistance at \SweepCapH{}.

At the shortest caps every block remains open. A positive closed score there measures the ability to answer on request while the model is still reasoning. A forecast trained on those scores therefore answers a different question from a forecast of when correct boxes will appear spontaneously.

\paragraph{Separating prediction from policy.}
Write $C$ for the event that a trace closes its thinking block and $Y$ for a correct strict answer. Under the policy without a closing cue, the success probability is
\begin{align*}
\Pr(Y) &= \Pr(Y,C) + \Pr(Y,C^{c}).
\end{align*}
Even when an evaluator rejects every open block, the resulting product $\Pr(C)\Pr(Y\mid C)$ involves selection. Problems on which the model closes early may also be easier to solve. Applying the observed success rate among closed blocks to all open blocks would assume away this dependence.

For example, a trace can close just before the cap and run out of tokens inside a box. Extending the prefix can complete that answer without changing the open fraction.

A service with a fixed total allowance could reserve tokens for the answer. A larger reserve gives the model more room to express a result but leaves fewer tokens for reasoning.

\subsection{Choosing a budget from a forecast}
A flat tail makes a strong decision even when its errors look small. If a service reserves the full cap and pays a positive price per token, every cap beyond the last anchor has the same predicted benefit and a higher cost. The service will always choose the shortest of those caps. That decision can be expensive when the last anchor lies below a sustained rise.

To see the distinction, suppose each correct answer is worth one unit and each reserved token costs $c$ units. The service maximizes predicted accuracy minus $cB$. Its regret is the difference in measured utility between the best available cap and its chosen cap. The measured best is itself noisy. This retrospective comparison describes the consequences of a forecast on these questions without claiming that a measured optimum would transfer to new ones.

A service that pays for generated tokens faces a different decision. Many paths end before the cap. Others need a separate answer suffix whose cost disappears when the solver finishes on its own. Using the full cap as a proxy for realized cost can therefore distort both sides of the calculation. In the coarse natural MATH sweep, increasing the cap from \CapD{} to \CapF{} raises measured accuracy from \CellBAU\% to \CellBBC\%. Mean generated tokens including the suffix rise from \CellBAT{} to \CellBBB{}. The difference in caps overstates the additional work.

A measurement between these endpoints changes the decision. At \CapE{} tokens, mean accuracy is \CellBAY\% for \CellBAX{} generated tokens. For a constant price per thousand generated tokens between $\perThousand{\CellBBD}$ and $\perThousand{\CellBAZ}$ units of success probability, this intermediate cap has the highest estimated utility of the three. This calculation uses observed costs and accuracies. It illustrates why a forecast of a plateau alone does not settle a budget choice.

\section{Controlled Measurement \& Readout Sensitivity}\label{sec:cross}
A forecaster learns the success rate of the entire evaluation procedure. To measure how the procedure shapes the target, we keep the sampled text and denominator fixed at every cap. We change only the rule for obtaining a number or admitting a program to the test harness. We perform each intervention at every cap because an evaluator that rejects the same fraction of correct answers everywhere can lower the entire curve while preserving some comparisons. What changes the estimated gain is the difference between the two scoring corrections at the endpoints. These are post-hoc comparisons. Replaying outputs cannot tell us how a solver would respond to a different prompt.

\begin{table*}[t]
\centering\small
\begin{tabular*}{\textwidth}{@{\extracolsep{\fill}}llrrrr@{}}
\toprule
Model & Evaluator & \CapB{} tokens & \CapF{} tokens & Change (pp) & Paired $p$ \\
\midrule
\ModelG{} & Original & \Rmb{Qwen}{Orig}{Start} & \Rmb{Qwen}{Orig}{End} & $\Rmb{Qwen}{Orig}{Delta}$ & $\Rmb{Qwen}{Orig}{P}$ \\
\ModelG{} & Remove guards & \Rmb{Qwen}{Strip}{Start} & \Rmb{Qwen}{Strip}{End} & $\Rmb{Qwen}{Strip}{Delta}$ & $\Rmb{Qwen}{Strip}{P}$ \\
\ModelD{} & Original & \Rmb{Mini}{Orig}{Start} & \Rmb{Mini}{Orig}{End} & $\Rmb{Mini}{Orig}{Delta}$ & $\Rmb{Mini}{Orig}{P}$ \\
\ModelD{} & Remove guards & \Rmb{Mini}{Strip}{Start} & \Rmb{Mini}{Strip}{End} & $\Rmb{Mini}{Strip}{Delta}$ & $\Rmb{Mini}{Strip}{P}$ \\
\bottomrule
\end{tabular*}
\caption{Natural MBPP pass rates (\%) before and after removing self-test guards. Each test compares caps under one evaluator. A difference in significance does not test the difference in gains.}
\label{tab:guards}
\end{table*}

\paragraph{MATH.}
The cue for unfinished paths opens a box. A natural stop bypasses that cue, leaving the solver responsible for the marker. For \ModelB{} the stopped fraction rises from \ModelBEOSA{} at \CapA{} tokens to \ModelBEOSF{} at \CapF{}. Strict scoring therefore puts a growing share of answers at risk of failing for lack of a box.

Across the Gemma checkpoints, \BoxMiss{} of \BoxLoss{} cases where forced scoring passes and natural scoring fails at \CapF{} lack a box. An initial extraction summary reports \BoxGold{} reference matches among these omissions. Its parser version and individual decisions are unavailable. Taking the last signed decimal in the saved response instead gives \ReplayGold{} matches. Neither count measures how many correct derivations the model produced. A coincidental intermediate number can match the answer.

\paragraph{GSM8K.}
The transfer prompt explicitly permits a number inside \verb!\boxed{}! or after \verb!####!. A box-only rule rejects a hash-marked answer without a box even when it follows the prompt. At \CapF{} tokens, natural \ModelC{} accuracy is \GTStrict\% under strict scoring and \GTRelaxed\% with alternative markers and a last-number fallback. The original transfer score is \GTMathNEnd\%. The strict comparison diagnoses a prompt--parser mismatch. The aggregate gain cannot be attributed entirely to either the hash marker or the fallback.

In the dense evaluation, relaxing extraction raises \ModelB{} accuracy by $\MathSmallGain$ pp on MATH at \LastCap{} and $\GsmGemGain$ pp on GSM8K at \GsmLast{}. We refit on both sets of labels. A large change in measured accuracy need not imply a comparable change in prediction error when the anchors move too.

\paragraph{MBPP \citep{austin2021mbpp}.}
We give the first assertion as a signature example and test the extracted Python solution. Our custom abstract syntax tree check rejects names beginning with \texttt{\_\_}. It therefore rejects the common self-test guard
\begin{center}
\verb|if __name__ == "__main__":|
\end{center}
even though the harness sets the module name to \texttt{solution} and would skip the tests inside the guard. We remove only top-level guards of this form without an else branch, retain the remaining checks and rerun changed programs against the original assertions. Missing programs still fail. This intervention diagnoses a defect in our harness.

In Table~\ref{tab:guards}, natural \ModelG{} passes change from \Rmb{Qwen}{Orig}{StartN} to \Rmb{Qwen}{Orig}{EndN} as the cap grows from \CapB{} to \CapF{}. The estimated change of $\Rmb{Qwen}{Orig}{Delta}$ pp is inconclusive (paired two-sided McNemar $p=\Rmb{Qwen}{Orig}{P}$). Removing guards raises both counts, to \Rmb{Qwen}{Strip}{StartN} and \Rmb{Qwen}{Strip}{EndN}. The estimated gain becomes $\Rmb{Qwen}{Strip}{Delta}$ pp ($p=\Rmb{Qwen}{Strip}{P}$). Replaying only the final cap would overstate that gain. MiniCPM5-2B improves under either rule.

At \CapF{} the same check rejects \GTNHits{} of \GTN{} natural \ModelC{} programs and \GTFHits{} forced programs for using \texttt{\_\_name\_\_}. Natural and forced pass rates change from \GTCodeNEnd\% and \GTCodeFEnd\% to \GTStripNEnd\% and \GTStripFEnd\%, reversing their ranking. This comparison holds the outputs within each policy fixed. Comparing the policies themselves still mixes different stopping behavior and different opportunities for a prompted suffix.
A change in the mix of completed and unfinished paths can affect both the fitted curve and the test target. Resampling questions together preserves this dependence. A fixed forecast would miss the contribution of the fit to that uncertainty.

\section{Related Work}
\label{sec:related}

\paragraph{Test-time compute.}
Sampling and search distribute compute across candidates \citep{brown2024monkeys,wang2023selfconsistency,yao2023tot}, sometimes adaptively \citep{snell2025scaling,setlur2025suboptimal}. Other methods interleave reasoning and actions \citep{welleck2024metageneration,yao2023react}. In long reasoning systems, generation can continue well past the caps we evaluate \citep{jaech2024o1,deepseek2025r1}. The allocation problem also changes when an inference budget can buy more attempts \citep{wu2025inference}. Our forecasts concern the return from extending one path. A curve measured by drawing more candidates at a fixed length would answer a different question.

\paragraph{Chain-of-thought length and budget control.}
Prompting \citep{wei2022cot,kojima2022zeroshot} and training \citep{zelikman2022star,singh2024restem} can improve reasoning, with task-dependent gains \citep{sprague2025tocot}. Accuracy can peak at intermediate lengths \citep{jin2024steplength,wu2025moreisless}. Methods control length through stop tokens \citep{muennighoff2025s1}, rewards \citep{aggarwal2025l1}, budget prompts \citep{han2025tokenbudget}, compressed drafts \citep{xu2025chainofdraft} or adaptive allocation \citep{damani2024hard}. Studies of wasted or insufficient reasoning \citep{chen2024overthinking,wang2025underthinking} ask when to skip thinking \citep{ma2025nothinking} and why extra steps hurt \citep{zhou2026overthinking,zhang2026trace}. Budget instructions \citep{li2025budgetguidance} and complexity-based allocation \citep{gao2026economically} can change the generated path. We reuse prefixes across caps.

\paragraph{Reasoning-length theory and phase transitions.}
Longer traces extend transformer expressivity \citep{feng2023revealing,merrill2024expressive}. Apparent thresholds in model scale \citep{wei2022emergent,srivastava2023bigbench} can depend on scoring \citep{schaeffer2023mirage}. We vary generated tokens, complementing work on training resources \citep{kaplan2020scaling,hoffmann2022chinchilla} and latent steps \citep{hao2024coconut,geiping2025recurrent}.

\paragraph{Verifier versus generator scaling.}
Answer checks \citep{cobbe2021gsm8k,uesato2022process} and step verification \citep{lightman2024verify,wang2024mathshepherd} compete with self-correction \citep{madaan2023selfrefine,zelikman2022star}. We fix the question \citep{shen2025mathqverify} and vary answer extraction before verification \citep{kydlicek2025mathverify}.

\paragraph{Faithfulness of reasoning traces.}
Traces may misrepresent computation \citep{turpin2023unfaithful,lanham2023faithfulness}. Our thresholds describe scores under task-specific math \citep{lewkowycz2022minerva} and code \citep{chen2021codex} readouts. Training differences \citep{dubey2024llama3,gemmateam2026gemma4} limit comparisons across checkpoints.

\section{Conclusion}
Forecast rankings vary with the thinking mode and the choice of anchors. Doubling the unassisted budget improves all four panels. At \SweepCapG{} tokens the answer request yields a larger gain in each panel. Budget recommendations should specify the answer allowance and scoring rule.
\section*{Limitations}
These experiments predict unseen budgets on fixed questions. MATH matching favors extractable references. The model subsets vary with the sweep, and the partial expert panel follows processing order. We exclude it from pooled estimates. Results need not transfer to new questions or tokenizers.

The \SweepRows{} native observations cover two related checkpoints and \SweepCount{} seeds on the same \SweepN{} questions per task. Prefixes share a draw. The matched comparison cannot isolate the closing tag from the answer cue and suffix. We do not observe when reasoning suffices for a correct answer.

The profiles and matched-target comparisons are exploratory. Width regularization and the search grid influence extrapolation. The question bootstrap conditions on sampled paths, and its pointwise intervals provide no simultaneous guarantee across comparisons. We did not randomize the answer cue on completed paths or validate the precision of incidental numeric matches. Guard removal changes script behavior, and passing supplied assertions does not establish program correctness.
\paragraph{Broader impact.}
Budget controls can reduce latency and energy use, but a uniform cap may disproportionately reduce accuracy on tasks that require longer explanations or less compact tokenizations. A service adopting such controls should measure errors and costs across the populations it serves, provide a way to request additional computation, and retain independent checks for consequential answers. A benchmark threshold alone gives no assurance that a particular answer is correct.

\clearpage
\bibliography{references}
\clearpage
\appendix
\counterwithin{table}{section}
\counterwithin{figure}{section}
\section{Theory Proofs and Coarse-Grid Diagnostics}\label{app:A}
We derive the population curves in Section~\ref{sec:theory} and document the paired outcomes in Section~\ref{sec:results}.
\subsection{Theory and proofs}\label{app:proofs}
\paragraph{Location and width}
A continuous approximation suffices because rounding a latent length up to the next token leaves its distribution function at integer caps unchanged.
\begin{assumption}[Log length]\label{ass:logn}
The latent $\log L$ has location $\mu$ and standard deviation $\sigma>0$, with a normal or logistic distribution.
\end{assumption}

\begin{theorem}[Median transition]\label{thm:logistic}
Under Assumptions~\ref{ass:thresh}--\ref{ass:logn}, for $B>0$ put $z=(\log B-\mu)/\sigma$. The normalized rise is
\[
\frac{A(B)-a_0}{\Delta} =
\begin{cases}
\Phi(z)&\text{normal},\\
(1+e^{-\pi z/\sqrt{3}})^{-1}&\text{logistic}.
\end{cases}
\]
Both curves have maximal slope in log budget at $\Bstar=e^\mu$, the median latent length. Both converge to a step away from $\Bstar$ as $\sigma$ tends to zero.
\end{theorem}

For the normal case the maximum slope is $\Delta/(\sigma\sqrt{2\pi})$ and the mean length is $\Bstar e^{\sigma^2/2}$.
The interval containing the middle $80\%$ of the rise runs from $\Bstar e^{-z_{.9}\sigma}$ to $\Bstar e^{z_{.9}\sigma}$, where $z_{.9}$ is the standard normal quantile.
For the logistic case let $s=\sigma\sqrt{3}/\pi$. The maximum slope is $\Delta/(4s)$ and the corresponding width in log budget is $2s\log 9$.
A change in dispersion can thus leave the midpoint fixed while altering the gain from a doubling near it. Theorem~\ref{thm:logistic} motivates the log-scale control, while the raw-budget sigmoid we use for prediction remains an empirical choice.

\begin{proposition}[Variation in step counts]\label{prop:steps}
Suppose $L=\sum_{i=1}^{S}\ell_i$, with independent, identically distributed positive lengths of mean $m$ and variance $v$, independent of the count $S$ of mean $\bar S$ and variance $\tau^2$. Then
\[
\mathrm{CV}^2(L)=\frac{v}{m^2\bar S}+\frac{\tau^2}{\bar S^2}.
\]
As this expression tends to zero, any median divided by $m\bar S$ tends to one.
\end{proposition}

As solutions require more steps, the first term shrinks while the second can stay large even for long solutions if a panel mixes elementary and advanced problems.
Concentration therefore requires control over variation in step counts without specifying a particular distribution for log length.

\paragraph{What can a step comparison establish?}
We distinguish the latent midpoint $\Bstar$ from a discrete estimate $\widehat B$, the first sampled budget on the high side of a fitted split. Even with infinite data, these need not coincide.
Let $t_i=\log(1+B_i)$ on an ordered grid and $h_i=\ind\{i>j\}$. Write
\[
 c_j=\min_{a,b}\sum_i(h_i-a-bt_i)^2.
\]
This residual measures the geometric cost of approximating a unit step by a line on the actual design.

\begin{theorem}[Population separation]\label{thm:aic}
Suppose the true grid probabilities are $p_i=a_0+\Delta h_i$ with an interior split. Compare an ordered step with a log baseline affine in $t_i$ and constrained to valid probabilities. At exposure $n$ per point, compute the criteria from maximized expected Bernoulli log likelihoods. Then
\[
 \AIC_{\rm log}-\AIC_{\rm step}
 \ge 4n c_j\Delta^2-2(k_{\rm step}-k_{\rm log}),
\]
where $k$ counts parameters, including the split.
\end{theorem}

The bound requires exact plateaus on the grid because a transition whose tails reach neighboring points incurs some loss even for the best step.
Substituting a fitted height in the expression gives a reference scale for that idealized design, with no guaranteed ordering relative to a finite-sample score.
In particular a sigmoid can beat both models while the step still beats a constrained line.

\begin{corollary}[Task scaling]\label{cor:shift}
If the sufficient length on a second task has the distribution of $\lambda L$ for $\lambda>0$, the normalized curves are translates by $\log\lambda$ and their median ratio is $\lambda$.
\end{corollary}

\begin{proof}[Proof of Proposition~\ref{prop:cdf}]
Taking expectations in the completion assumption gives $A(B)=\E q_0+\E[D\ind\{L\le B\}]$. Independence factors the second term as $\Delta F(B)$. Without independence, replacing the problem measure by the probability measure with density $D/\Delta$ gives the gain-weighted interpretation in the text.
\end{proof}
\begin{proof}[Proof of Theorem~\ref{thm:logistic}]
Monotonicity of the logarithm gives $F(B)=\Pr(\log L\le\log B)$. Standardizing yields the displayed expressions. Both standardized densities are symmetric and strictly unimodal with mode zero, so the midpoint and the steepest point on the log axis coincide. With $t=\log B$, the normal derivative is $\Delta\varphi((t-\mu)/\sigma)/\sigma$. The logistic derivative is $\Delta F(1-F)/s$. Evaluating at $t=\mu$ gives the two slopes. Inverting the normal CDF gives the stated quantiles. For the logistic, the inverse on the log scale is $\mu+s\log(p/(1-p))$, giving width $2s\log 9$. Completing the square in the normal integral for $\E\exp(\log L)$ gives $e^{\mu+\sigma^2/2}$. As $\sigma$ tends to zero, either standardized argument tends to the appropriate signed infinity whenever $B\ne e^\mu$.
\end{proof}
\begin{proof}[Proof of Proposition~\ref{prop:steps}]
Conditionally on $S$, the sum has mean $mS$ and variance $vS$. Total expectation and total variance give $\E L=m\bar S$ and $\mathrm{Var}(L)=v\bar S+m^2\tau^2$. Divide by $(m\bar S)^2$. For every $\epsilon>0$, Chebyshev's inequality bounds $\Pr(|L/\E L-1|\ge\epsilon)$ by $\mathrm{CV}^2(L)/\epsilon^2$. Once this bound is below $1/2$, a median at or below $1-\epsilon$ would place at least half the normalized mass in the lower tail. A median at or above $1+\epsilon$ similarly contradicts the upper tail bound.
\end{proof}
\begin{proof}[Proof of Theorem~\ref{thm:aic}]
The step family contains the true grid vector. For a candidate line with grid probabilities $r_i$, the expected log likelihood gap is the sum of Bernoulli relative entropies. Pinsker's inequality with natural logarithms gives
\[
\begin{aligned}
&n\sum_i {\rm KL}({\rm Bern}(p_i)\Vert{\rm Bern}(r_i))\\
&\quad\ge 2n\sum_i(p_i-r_i)^2\\
&\quad\ge 2n\min_{\alpha,\beta}\sum_i(a_0+\Delta h_i-\alpha-\beta t_i)^2\\
&\quad=2n\Delta^2c_j.
\end{aligned}
\]
The second inequality relaxes the probability and ordering restrictions on the affine coefficients. It requires the fitted probabilities themselves to be affine on the grid. Clipping an unrestricted line pointwise could invalidate that step. Minimizing over the admissible baseline, doubling the likelihood gap and adding the parameter penalty proves the result. For distinct design points with at least three levels and a nonconstant step, a line cannot agree with both repeated and distinct plateau values, hence $c_j>0$.
\end{proof}
\begin{proof}[Proof of Proposition~\ref{prop:eos}]
Write $p_x=\Pr(T\le B\mid x)$. Total expectation gives $\E[Y\mid x]=p_x c(x,B)+(1-p_x)s(x,B)$, with null branches arbitrary. Subtract $s(x,B)$ and average over $x$ to obtain the identity. Matching only on unfinished paths would leave a term $(1-p_x)(\E[Y\mid x,T>B]-s(x,B))$ inside this average. The integrand has magnitude at most $\ind\{T\le B\}$, and $\{T\le B\}\subseteq\{T<L\}\cup\{L\le B\}$. By Assumption~\ref{ass:thresh}, replacing $s$ by $q_1$ changes it by at most $\ind\{L>B\}$.
\end{proof}
\begin{proof}[Proof of Corollary~\ref{cor:shift}]
If $L_b$ has the law of $\lambda L_a$, then $F_b(B)=F_a(B/\lambda)$. Substitute in Proposition~\ref{prop:cdf} and normalize by the respective floors and gains. Quantiles scale by $\lambda$, which shifts log quantiles by $\log\lambda$.
\end{proof}

\paragraph{Dependence on the length law.}
Proposition~\ref{prop:cdf} also admits a Weibull length distribution \citep{weibull1951}. For shape $k>0$ and scale $\eta>0$, the rise is $1-\exp[-(B/\eta)^k]$. Its median is $\eta(\log 2)^{1/k}$, whereas its slope in $\log B$ peaks at $\eta$, since $u e^{-u}$ is maximal at $u=1$ for $u=(B/\eta)^k$. Coincidence of median and maximal log slope in Theorem~\ref{thm:logistic} therefore depends on the chosen distribution.

\subsection{Paired Outcomes by Budget}\label{app:panel}
\begin{figure*}[t]
\centering\includegraphics[width=\textwidth]{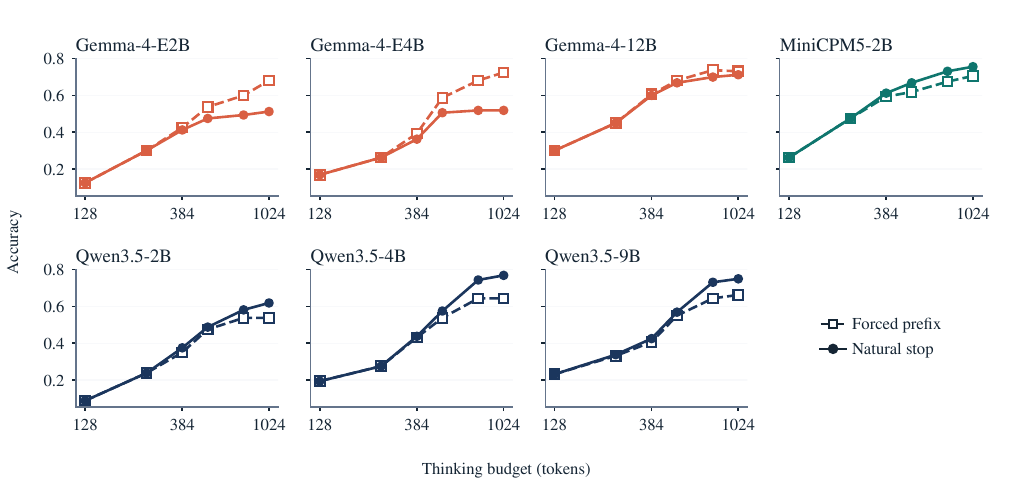}
\caption{\textbf{Accuracy at each cap.} Each pair of curves uses the same problems. Open squares show forced readouts and filled circles allow natural stops. The common vertical scale preserves differences in floor and final accuracy. Lines join measured points on a logarithmic budget axis.}
\label{fig:curves}
\end{figure*}
\subsubsection{Paired budget comparisons}
We hold stopping policy fixed in \mbox{Table~\ref{tab:app-pairs}}. Each pair consists of the same problem evaluated at \CapB{} and \CapD{} tokens under natural stopping. Positive gains favor the larger cap. Holm adjustment uses all complete models.

\subsubsection{Natural and forced outcomes at each cap}
Each row compares natural stopping with a forced readout at fixed cap. EOS is the natural stop fraction. Cut rates condition on a requested suffix. Wins (W) and losses (L) favor and disfavor natural stopping, respectively. The last column gives unadjusted two-sided exact probabilities. Values are rounded only for display.
The policy comparison at each cap appears in \mbox{Table~\ref{tab:app-budget}}.

\subsection{Curve Parameters and Sensitivity}\label{app:fits}
\begin{figure*}[t]
\centering\includegraphics[width=\textwidth]{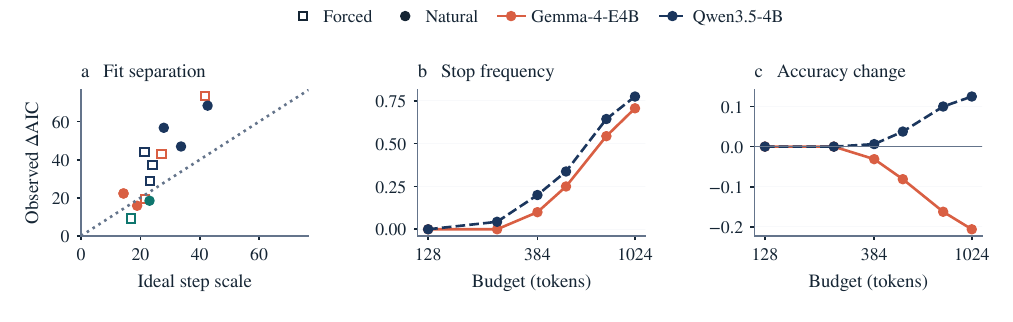}
\caption{\textbf{Testing the completion account.} (a) Ideal step score versus observed score (squares forced, circles natural). (b) Native stop frequency. (c) Natural minus forced accuracy. Similar stop rates can accompany opposite accuracy changes.}
\label{fig:fit}
\end{figure*}
The fitted logistic uses $\log B$ as in Theorem~\ref{thm:logistic}. Width is the distance from the lower to the upper decile of the fitted rise. Scale is the ideal-step expression evaluated at the measured jump. The last two columns give AIC differences relative to the sigmoid. Positive entries favor the sigmoid.
For the fitted widths and midpoints, see \mbox{Table~\ref{tab:app-fits}}.

\subsubsection{Dependence on the log baseline}
Both AIC baselines use $\log(1+B)$ and have ordered endpoints. The constrained fit imposes a valid probability at zero budget. The free fit imposes that restriction only from the first observed cap onward. Entries subtract the step score from the corresponding baseline score.
The endpoint constraint changes the model ranking in \mbox{Table~\ref{tab:app-baseline}}.

\begin{table*}[t]
\centering\small\begin{tabular*}{\linewidth}{@{\extracolsep{\fill}}lrrrr@{\hspace{2em}}r@{}}
\toprule
Model & Wins & Losses & Gain & Exact $p$ & Holm $p$ \\
\midrule
\ModelA{} & \CellHF{} & \CellHG{} & \CellHH{} & \CellHI{} & \CellHJ{} \\
\ModelB{} & \CellKG{} & \CellKH{} & \CellKI{} & \CellKJ{} & \CellKK{} \\
\ModelC{} & \CellNH{} & \CellNI{} & \CellNJ{} & \CellNK{} & \CellNL{} \\
\ModelD{} & \CellQI{} & \CellQJ{} & \CellQK{} & \CellQL{} & \CellQM{} \\
\ModelE{} & \CellTJ{} & \CellTK{} & \CellTL{} & \CellTM{} & \CellTN{} \\
\ModelF{} & \CellWK{} & \CellWL{} & \CellWM{} & \CellWN{} & \CellWO{} \\
\ModelG{} & \CellZL{} & \CellZM{} & \CellZN{} & \CellZO{} & \CellZP{} \\
\bottomrule
\end{tabular*}

\caption{Natural stopping on MATH, \CapD{} versus \CapB{} tokens. Positive gains favor the larger cap.}\label{tab:app-pairs}
\end{table*}
\begin{table*}[t]
\centering\small\setlength{\tabcolsep}{3pt}
\begin{tabular*}{\linewidth}{@{\extracolsep{\fill}}lrrrrrrrrr@{}}
\toprule
Model & $B$ & $A_F$ & $A_N$ & EOS & Cut F & Cut N & W & L & $p$ \\
\midrule
\ModelA{} & \CellHW{} & \CellHX{} & \CellHY{} & \CellHZ{} & \CellIA{} & \CellIB{} & \CellIC{} & \CellID{} & \CellIE{} \\
 & \CellIF{} & \CellIG{} & \CellIH{} & \CellII{} & \CellIJ{} & \CellIK{} & \CellIL{} & \CellIM{} & \CellIN{} \\
 & \CellIO{} & \CellIP{} & \CellIQ{} & \CellIR{} & \CellIS{} & \CellIT{} & \CellIU{} & \CellIV{} & \CellIW{} \\
 & \CellIX{} & \CellIY{} & \CellIZ{} & \CellJA{} & \CellJB{} & \CellJC{} & \CellJD{} & \CellJE{} & \CellJF{} \\
 & \CellJG{} & \CellJH{} & \CellJI{} & \CellJJ{} & \CellJK{} & \CellJL{} & \CellJM{} & \CellJN{} & \CellJO{} \\
 & \CellJP{} & \CellJQ{} & \CellJR{} & \CellJS{} & \CellJT{} & \CellJU{} & \CellJV{} & \CellJW{} & \CellJX{} \\
\ModelB{} & \CellKX{} & \CellKY{} & \CellKZ{} & \CellLA{} & \CellLB{} & \CellLC{} & \CellLD{} & \CellLE{} & \CellLF{} \\
 & \CellLG{} & \CellLH{} & \CellLI{} & \CellLJ{} & \CellLK{} & \CellLL{} & \CellLM{} & \CellLN{} & \CellLO{} \\
 & \CellLP{} & \CellLQ{} & \CellLR{} & \CellLS{} & \CellLT{} & \CellLU{} & \CellLV{} & \CellLW{} & \CellLX{} \\
 & \CellLY{} & \CellLZ{} & \CellMA{} & \CellMB{} & \CellMC{} & \CellMD{} & \CellME{} & \CellMF{} & \CellMG{} \\
 & \CellMH{} & \CellMI{} & \CellMJ{} & \CellMK{} & \CellML{} & \CellMM{} & \CellMN{} & \CellMO{} & \CellMP{} \\
 & \CellMQ{} & \CellMR{} & \CellMS{} & \CellMT{} & \CellMU{} & \CellMV{} & \CellMW{} & \CellMX{} & \CellMY{} \\
\ModelC{} & \CellNY{} & \CellNZ{} & \CellOA{} & \CellOB{} & \CellOC{} & \CellOD{} & \CellOE{} & \CellOF{} & \CellOG{} \\
 & \CellOH{} & \CellOI{} & \CellOJ{} & \CellOK{} & \CellOL{} & \CellOM{} & \CellON{} & \CellOO{} & \CellOP{} \\
 & \CellOQ{} & \CellOR{} & \CellOS{} & \CellOT{} & \CellOU{} & \CellOV{} & \CellOW{} & \CellOX{} & \CellOY{} \\
 & \CellOZ{} & \CellPA{} & \CellPB{} & \CellPC{} & \CellPD{} & \CellPE{} & \CellPF{} & \CellPG{} & \CellPH{} \\
 & \CellPI{} & \CellPJ{} & \CellPK{} & \CellPL{} & \CellPM{} & \CellPN{} & \CellPO{} & \CellPP{} & \CellPQ{} \\
 & \CellPR{} & \CellPS{} & \CellPT{} & \CellPU{} & \CellPV{} & \CellPW{} & \CellPX{} & \CellPY{} & \CellPZ{} \\
\ModelD{} & \CellQZ{} & \CellRA{} & \CellRB{} & \CellRC{} & \CellRD{} & \CellRE{} & \CellRF{} & \CellRG{} & \CellRH{} \\
 & \CellRI{} & \CellRJ{} & \CellRK{} & \CellRL{} & \CellRM{} & \CellRN{} & \CellRO{} & \CellRP{} & \CellRQ{} \\
 & \CellRR{} & \CellRS{} & \CellRT{} & \CellRU{} & \CellRV{} & \CellRW{} & \CellRX{} & \CellRY{} & \CellRZ{} \\
 & \CellSA{} & \CellSB{} & \CellSC{} & \CellSD{} & \CellSE{} & \CellSF{} & \CellSG{} & \CellSH{} & \CellSI{} \\
 & \CellSJ{} & \CellSK{} & \CellSL{} & \CellSM{} & \CellSN{} & \CellSO{} & \CellSP{} & \CellSQ{} & \CellSR{} \\
 & \CellSS{} & \CellST{} & \CellSU{} & \CellSV{} & \CellSW{} & \CellSX{} & \CellSY{} & \CellSZ{} & \CellTA{} \\
\ModelE{} & \CellUA{} & \CellUB{} & \CellUC{} & \CellUD{} & \CellUE{} & \CellUF{} & \CellUG{} & \CellUH{} & \CellUI{} \\
 & \CellUJ{} & \CellUK{} & \CellUL{} & \CellUM{} & \CellUN{} & \CellUO{} & \CellUP{} & \CellUQ{} & \CellUR{} \\
 & \CellUS{} & \CellUT{} & \CellUU{} & \CellUV{} & \CellUW{} & \CellUX{} & \CellUY{} & \CellUZ{} & \CellVA{} \\
 & \CellVB{} & \CellVC{} & \CellVD{} & \CellVE{} & \CellVF{} & \CellVG{} & \CellVH{} & \CellVI{} & \CellVJ{} \\
 & \CellVK{} & \CellVL{} & \CellVM{} & \CellVN{} & \CellVO{} & \CellVP{} & \CellVQ{} & \CellVR{} & \CellVS{} \\
 & \CellVT{} & \CellVU{} & \CellVV{} & \CellVW{} & \CellVX{} & \CellVY{} & \CellVZ{} & \CellWA{} & \CellWB{} \\
\ModelF{} & \CellXB{} & \CellXC{} & \CellXD{} & \CellXE{} & \CellXF{} & \CellXG{} & \CellXH{} & \CellXI{} & \CellXJ{} \\
 & \CellXK{} & \CellXL{} & \CellXM{} & \CellXN{} & \CellXO{} & \CellXP{} & \CellXQ{} & \CellXR{} & \CellXS{} \\
 & \CellXT{} & \CellXU{} & \CellXV{} & \CellXW{} & \CellXX{} & \CellXY{} & \CellXZ{} & \CellYA{} & \CellYB{} \\
 & \CellYC{} & \CellYD{} & \CellYE{} & \CellYF{} & \CellYG{} & \CellYH{} & \CellYI{} & \CellYJ{} & \CellYK{} \\
 & \CellYL{} & \CellYM{} & \CellYN{} & \CellYO{} & \CellYP{} & \CellYQ{} & \CellYR{} & \CellYS{} & \CellYT{} \\
 & \CellYU{} & \CellYV{} & \CellYW{} & \CellYX{} & \CellYY{} & \CellYZ{} & \CellZA{} & \CellZB{} & \CellZC{} \\
\ModelG{} & \CellAAC{} & \CellAAD{} & \CellAAE{} & \CellAAF{} & \CellAAG{} & \CellAAH{} & \CellAAI{} & \CellAAJ{} & \CellAAK{} \\
 & \CellAAL{} & \CellAAM{} & \CellAAN{} & \CellAAO{} & \CellAAP{} & \CellAAQ{} & \CellAAR{} & \CellAAS{} & \CellAAT{} \\
 & \CellAAU{} & \CellAAV{} & \CellAAW{} & \CellAAX{} & \CellAAY{} & \CellAAZ{} & \CellABA{} & \CellABB{} & \CellABC{} \\
 & \CellABD{} & \CellABE{} & \CellABF{} & \CellABG{} & \CellABH{} & \CellABI{} & \CellABJ{} & \CellABK{} & \CellABL{} \\
 & \CellABM{} & \CellABN{} & \CellABO{} & \CellABP{} & \CellABQ{} & \CellABR{} & \CellABS{} & \CellABT{} & \CellABU{} \\
 & \CellABV{} & \CellABW{} & \CellABX{} & \CellABY{} & \CellABZ{} & \CellACA{} & \CellACB{} & \CellACC{} & \CellACD{} \\
\bottomrule
\end{tabular*}

\caption{Paired MATH outcomes by cap. Cut rates condition on a suffix request. Wins and losses compare natural (N) with forced (F) readout.}\label{tab:app-budget}
\end{table*}
\begin{table*}[t]
\centering\small\setlength{\tabcolsep}{2pt}
\begin{tabular*}{\linewidth}{@{\extracolsep{\fill}}llrrrrrr@{}}
\toprule
Model & Arm & $\mu$ & $\sigma$ & Width & Scale & Step $-$ sigmoid & Power $-$ sigmoid \\
\midrule
\ModelA{} & F & \CellHK{} & \CellHL{} & \CellHM{} & \CellHN{} & \CellHO{} & \CellHP{} \\
\ModelA{} & N & \CellHQ{} & \CellHR{} & \CellHS{} & \CellHT{} & \CellHU{} & \CellHV{} \\
\ModelB{} & F & \CellKL{} & \CellKM{} & \CellKN{} & \CellKO{} & \CellKP{} & \CellKQ{} \\
\ModelB{} & N & \CellKR{} & \CellKS{} & \CellKT{} & \CellKU{} & \CellKV{} & \CellKW{} \\
\ModelC{} & F & \CellNM{} & \CellNN{} & \CellNO{} & \CellNP{} & \CellNQ{} & \CellNR{} \\
\ModelC{} & N & \CellNS{} & \CellNT{} & \CellNU{} & \CellNV{} & \CellNW{} & \CellNX{} \\
\ModelD{} & F & \CellQN{} & \CellQO{} & \CellQP{} & \CellQQ{} & \CellQR{} & \CellQS{} \\
\ModelD{} & N & \CellQT{} & \CellQU{} & \CellQV{} & \CellQW{} & \CellQX{} & \CellQY{} \\
\ModelE{} & F & \CellTO{} & \CellTP{} & \CellTQ{} & \CellTR{} & \CellTS{} & \CellTT{} \\
\ModelE{} & N & \CellTU{} & \CellTV{} & \CellTW{} & \CellTX{} & \CellTY{} & \CellTZ{} \\
\ModelF{} & F & \CellWP{} & \CellWQ{} & \CellWR{} & \CellWS{} & \CellWT{} & \CellWU{} \\
\ModelF{} & N & \CellWV{} & \CellWW{} & \CellWX{} & \CellWY{} & \CellWZ{} & \CellXA{} \\
\ModelG{} & F & \CellZQ{} & \CellZR{} & \CellZS{} & \CellZT{} & \CellZU{} & \CellZV{} \\
\ModelG{} & N & \CellZW{} & \CellZX{} & \CellZY{} & \CellZZ{} & \CellAAA{} & \CellAAB{} \\
\bottomrule
\end{tabular*}

\caption{Log-budget fits on MATH. Positive AIC differences favor the sigmoid. Width spans the middle 80\% of the rise.}\label{tab:app-fits}
\end{table*}
\begin{table*}[t]
\centering\small\begin{tabular*}{\linewidth}{@{\extracolsep{\fill}}lrrrr@{}}
\toprule
Model & Constrained F & Free F & Constrained N & Free N \\
\midrule
\CellBZH{} & \CellBZI{} & \CellBZJ{} & \CellBZK{} & \CellBZL{} \\
\CellBZM{} & \CellBZN{} & \CellBZO{} & \CellBZP{} & \CellBZQ{} \\
\CellBZR{} & \CellBZS{} & \CellBZT{} & \CellBZU{} & \CellBZV{} \\
\CellBZW{} & \CellBZX{} & \CellBZY{} & \CellBZZ{} & \CellCAA{} \\
\CellCAB{} & \CellCAC{} & \CellCAD{} & \CellCAE{} & \CellCAF{} \\
\CellCAG{} & \CellCAH{} & \CellCAI{} & \CellCAJ{} & \CellCAK{} \\
\CellCAL{} & \CellCAM{} & \CellCAN{} & \CellCAO{} & \CellCAP{} \\
\bottomrule
\end{tabular*}

\caption{Constrained and free log AIC minus step AIC on MATH under forced (F) and natural (N) readout.}\label{tab:app-baseline}
\end{table*}

\section{Held-Out Budgets, Controls and Seed Stability}\label{app:B}
We give the forecasts from Section~\ref{sec:forecast} and test their robustness (Section~\ref{sec:robust}).

\subsection{Prediction at Held-Out Budgets}\label{app:pred}
At seed \BaseSeed{} we score natural prefixes on \NItems{} questions per task. On MATH we fit $\{\Anchors\}$ and test $\{\HeldCaps\}$. On GSM8K we fit $\{\GsmAnchors\}$ and test $\{\GsmHeld\}$. The step switches at the first upper anchor. Free-log is affine in $\log B$ with probabilities clipped to $[0,1]$. With $H$ the largest anchor, the raw sigmoid is
\[
p(B)=a+(1-a)f\,\mathrm{logistic}((B/H-c)/w),
\]
where $a,f\in[0,1]$, $c\in[0,2]$ and $w\in[1/H,4]$.
The first four scores are unseen RMSE (pp) for sigmoid, step, free-log and constant-tail log interpolation. The final columns give mean Bernoulli log losses and their paired difference (nats). Negative differences favor interpolation. We clip scoring probabilities to the unit interval with a floor of one ten-billionth at either end.
Table~\ref{tab:refit} gives pooled contrasts. We give individual forecasts in \mbox{Table~\ref{tab:app-holdout}}.
\begin{table}[t]
\caption{\textbf{Excess log loss over the raw sigmoid (nats).} M/G denote MATH/GSM8K and S/R strict/relaxed scores. In and Out split test caps at the anchor boundaries. All pools test caps with fixed fits. Its 95\% CI uses \RefitN{} question draws with refitting. Bold and underline mark the best and second-best strict means.}
\centering\footnotesize\setlength{\tabcolsep}{1.1pt}\renewcommand{\arraystretch}{1.15}

\begin{tabular*}{\linewidth}{@{\extracolsep{\fill}}llrrrr@{}}
\toprule
Set & Curve & In $\downarrow$ & Out $\downarrow$ & All $\downarrow$ & Refit 95\% CI \\
\midrule
M/S & Raw sig. & 0.0000 & \textbf{0.0000} & \textbf{0.0000} & -- \\
M/S & Step & \CellAGG{} & \CellAGH{} & \CellASI{} & \CellAGI{} \\
M/S & Free-log & \CellAGJ{} & \CellAGK{} & \CellASO{} & \CellAGL{} \\
M/S & Flat & \underline{\CellAGM{}} & \underline{\CellAGN{}} & \underline{\CellASU{}} & \CellAGO{} \\
M/S & Log sig. & \textbf{\CellAGP{}} & \CellAGQ{} & \CellATA{} & \CellAGR{} \\
M/S & Power & \underline{\CellAGS{}} & \CellAGT{} & \CellATG{} & \CellAGU{} \\
M/R & Flat & \CellALE{} & \CellALF{} & \CellATY{} & \CellALG{} \\
G/S & Raw sig. & \underline{0.0000} & 0.0000 & 0.0000 & -- \\
G/S & Step & \CellAOD{} & \CellAOE{} & \CellAUT{} & \CellAOF{} \\
G/S & Free-log & \CellAOG{} & \CellAOH{} & \CellAUZ{} & \CellAOI{} \\
G/S & Flat & \textbf{\CellAOJ{}} & \underline{\CellAOK{}} & \textbf{\CellAVF{}} & \CellAOL{} \\
G/S & Log sig. & \CellAOM{} & \textbf{\CellAON{}} & \CellAVL{} & \CellAOO{} \\
G/S & Power & \CellAOP{} & \textbf{\CellAOQ{}} & \underline{\CellAVR{}} & \CellAOR{} \\
G/R & Flat & \CellARN{} & \CellARO{} & \CellAWJ{} & \CellARP{} \\
\bottomrule
\end{tabular*}

\label{tab:refit}
\end{table}
\begin{table*}[t]
\centering\footnotesize\setlength{\tabcolsep}{2pt}\begin{tabular*}{\linewidth}{@{\extracolsep{\fill}}lllrrrrrrr@{}}
\toprule
Task & Model & Rule & Sig. & Step & Log & Flat & Sig. loss & Flat loss & Flat $-$ sig. \\
\midrule
\CellBBW{} & \CellBBX{} & strict & \CellBBY{} & \CellBBZ{} & \CellBCA{} & \CellBCB{} & \CellBCC{} & \CellBCD{} & \CellBCE{} \\
\CellBCF{} & \CellBCG{} & relaxed & \CellBCH{} & \CellBCI{} & \CellBCJ{} & \CellBCK{} & \CellBCL{} & \CellBCM{} & \CellBCN{} \\
\CellBCU{} & \CellBCV{} & strict & \CellBCW{} & \CellBCX{} & \CellBCY{} & \CellBCZ{} & \CellBDA{} & \CellBDB{} & \CellBDC{} \\
\CellBDD{} & \CellBDE{} & relaxed & \CellBDF{} & \CellBDG{} & \CellBDH{} & \CellBDI{} & \CellBDJ{} & \CellBDK{} & \CellBDL{} \\
\CellBDS{} & \CellBDT{} & strict & \CellBDU{} & \CellBDV{} & \CellBDW{} & \CellBDX{} & \CellBDY{} & \CellBDZ{} & \CellBEA{} \\
\CellBEB{} & \CellBEC{} & relaxed & \CellBED{} & \CellBEE{} & \CellBEF{} & \CellBEG{} & \CellBEH{} & \CellBEI{} & \CellBEJ{} \\
\CellBES{} & \CellBET{} & strict & \CellBEU{} & \CellBEV{} & \CellBEW{} & \CellBEX{} & \CellBEY{} & \CellBEZ{} & \CellBFA{} \\
\CellBFB{} & \CellBFC{} & relaxed & \CellBFD{} & \CellBFE{} & \CellBFF{} & \CellBFG{} & \CellBFH{} & \CellBFI{} & \CellBFJ{} \\
\CellBFQ{} & \CellBFR{} & strict & \CellBFS{} & \CellBFT{} & \CellBFU{} & \CellBFV{} & \CellBFW{} & \CellBFX{} & \CellBFY{} \\
\CellBFZ{} & \CellBGA{} & relaxed & \CellBGB{} & \CellBGC{} & \CellBGD{} & \CellBGE{} & \CellBGF{} & \CellBGG{} & \CellBGH{} \\
\CellBHE{} & \CellBHF{} & strict & \CellBHG{} & \CellBHH{} & \CellBHI{} & \CellBHJ{} & \CellBHK{} & \CellBHL{} & \CellBHM{} \\
\CellBHN{} & \CellBHO{} & relaxed & \CellBHP{} & \CellBHQ{} & \CellBHR{} & \CellBHS{} & \CellBHT{} & \CellBHU{} & \CellBHV{} \\
\CellBIC{} & \CellBID{} & strict & \CellBIE{} & \CellBIF{} & \CellBIG{} & \CellBIH{} & \CellBII{} & \CellBIJ{} & \CellBIK{} \\
\CellBIL{} & \CellBIM{} & relaxed & \CellBIN{} & \CellBIO{} & \CellBIP{} & \CellBIQ{} & \CellBIR{} & \CellBIS{} & \CellBIT{} \\
\CellBJA{} & \CellBJB{} & strict & \CellBJC{} & \CellBJD{} & \CellBJE{} & \CellBJF{} & \CellBJG{} & \CellBJH{} & \CellBJI{} \\
\CellBJJ{} & \CellBJK{} & relaxed & \CellBJL{} & \CellBJM{} & \CellBJN{} & \CellBJO{} & \CellBJP{} & \CellBJQ{} & \CellBJR{} \\
\bottomrule
\end{tabular*}

\caption{Held-out RMSE (pp) and log loss (nats) by scoring rule at seed \BaseSeed{}. Negative differences favor constant tails.}\label{tab:app-holdout}
\end{table*}
\paragraph{Pooled excess log loss.}
Equal-weight model means and 95\% cluster intervals use \BootReps{} problem resamples within each task. Each draw keeps all caps and models together. Columns subtract raw sigmoid loss with fits fixed across draws.
The pooled comparisons in \mbox{Table~\ref{tab:app-pooled}} weight models equally within task.
\begin{table*}[t]
\centering\footnotesize\setlength{\tabcolsep}{1pt}\begin{tabular*}{\linewidth}{@{\extracolsep{\fill}}llrrr@{}}
\toprule
Task & Rule & Step & Free-log & Flat \\
\midrule
\CellBGU{} & strict & \CellBGR{} & \CellBGS{} & \CellBGT{} \\
\CellBGY{} & relaxed & \CellBGV{} & \CellBGW{} & \CellBGX{} \\
\CellBKE{} & strict & \CellBKB{} & \CellBKC{} & \CellBKD{} \\
\CellBKI{} & relaxed & \CellBKF{} & \CellBKG{} & \CellBKH{} \\
\bottomrule
\end{tabular*}

\caption{Pooled excess loss over the raw sigmoid in nats, with fixed-fit 95\% intervals (\BootReps{} draws).}\label{tab:app-pooled}
\end{table*}

\paragraph{Split stability.}
In the anchor stability study, seeds \SeedsUsed{} use \SeedPanel{} questions, reusing the initial draw and repeating only anchors. We take alternate MATH rows in panel order and alternate GSM8K rows sorted by question length. Sample SD follows anchor order. Move estimates the chance of a changing split across as many repeats under a smooth strict sigmoid. For each model, simulate \BootReps{} sets of independent binomial counts at the fitted anchor probabilities with \SeedPanel{} trials per count, seed \BootSeed{}. This grid diagnostic ignores within-question correlation. It cannot measure seed variation on unseen caps.
The seed analysis in \mbox{Table~\ref{tab:app-stability}} concerns variation in the fitted split.
\begin{table*}[t]
\centering\small\begin{tabular*}{\linewidth}{@{\extracolsep{\fill}}lllllr@{}}
\toprule
Task & Model & Strict splits & Relaxed splits & Strict SD (pp) & Move \\
\midrule
\CellBCO{} & \CellBCP{} & \CellBCQ{} & \CellBCR{} & \CellBCS{} & \CellBCT{} \\
\CellBDM{} & \CellBDN{} & \CellBDO{} & \CellBDP{} & \CellBDQ{} & \CellBDR{} \\
\CellBEK{} & \CellBEL{} & \CellBEM{} & \CellBEN{} & \CellBEO{} & \CellBEP{} \\
\CellBFK{} & \CellBFL{} & \CellBFM{} & \CellBFN{} & \CellBFO{} & \CellBFP{} \\
\CellBGI{} & \CellBGJ{} & \CellBGK{} & \CellBGL{} & \CellBGM{} & \CellBGN{} \\
\CellBHW{} & \CellBHX{} & \CellBHY{} & \CellBHZ{} & \CellBIA{} & \CellBIB{} \\
\CellBIU{} & \CellBIV{} & \CellBIW{} & \CellBIX{} & \CellBIY{} & \CellBIZ{} \\
\CellBJS{} & \CellBJT{} & \CellBJU{} & \CellBJV{} & \CellBJW{} & \CellBJX{} \\
\bottomrule
\end{tabular*}

\caption{Anchor splits across seeds. Move gives the estimated probability of a split change under the fitted sigmoid.}\label{tab:app-stability}
\end{table*}
\paragraph{Extraction at the last cap.}
Each tuple lists strict extraction and accuracy followed by relaxed extraction and accuracy (\%). At \LastCap{} tokens on MATH, Gemma E4B gives \MathSmallRead{} and 12B gives \MathLargeRead{}. At \GsmLast{} on GSM8K, E4B gives \GsmGemRead{}.
\paragraph{Paired log loss on the original MATH pair under strict scoring.}
Entries are mean differences in nats, with probabilities clipped to the unit interval with a floor of one ten-billionth at either end for scoring. Positive values favor the second curve. Short denotes $\{\NearCaps\}$, including the below-anchor cap \LowCap{}. Intervals use \BootReps{} question resamples, keeping models and caps together and predictions fixed. The pooled mean weights models equally.
Removing high caps changes the ranking margins in \mbox{Table~\ref{tab:app-losses}}.
\begin{table*}[t]
\centering\small\begin{tabular*}{\linewidth}{@{\extracolsep{\fill}}llrrrr@{}}
\toprule
Caps & Contrast & MiniCPM & Qwen & Pooled & Cluster 95\% CI \\
\midrule
\CellBKP{} & \CellBKQ{} & \CellBKR{} & \CellBKS{} & \CellBKT{} & \CellBKU{} \\
\CellBKX{} & \CellBKY{} & \CellBKZ{} & \CellBLA{} & \CellBLB{} & \CellBLC{} \\
\CellBLF{} & \CellBLG{} & \CellBLH{} & \CellBLI{} & \CellBLJ{} & \CellBLK{} \\
\CellBLN{} & \CellBLO{} & \CellBLP{} & \CellBLQ{} & \CellBLR{} & \CellBLS{} \\
\CellBLV{} & \CellBLW{} & \CellBLX{} & \CellBLY{} & \CellBLZ{} & \CellBMA{} \\
\CellBMD{} & \CellBME{} & \CellBMF{} & \CellBMG{} & \CellBMH{} & \CellBMI{} \\
\bottomrule
\end{tabular*}

\caption{Strict MATH log loss differences in nats for two models, with fixed-fit intervals (\BootReps{} draws).}\label{tab:app-losses}
\end{table*}

\subsubsection{Saturation controls}
Each entry gives RMSE in pp / log loss in nats. M and G denote MATH and GSM8K, S and R strict and relaxed. We fit each rule separately. The three-parameter power curve is $a+(1-a)f(1-e^{-rx})$ with $x=\log(B/B_{\min})$. The log sigmoid replaces $B/H$ by $x$ in the raw forecast. PCHIP fits equal-weight isotonic means and interpolates them with a monotone cubic in $x$, holding both tails flat. Flat tails interpolate unadjusted anchor means in $x$ and hold endpoint values outside the range.
We compare six curve families in \mbox{Table~\ref{tab:app-controls}}.
\begin{table*}[t]
\centering\footnotesize\setlength{\tabcolsep}{1pt}\begin{tabular*}{\linewidth}{@{\extracolsep{\fill}}llrrrrrr@{}}
\toprule
Set & Model & Raw sigmoid & Log sigmoid & Power & PCHIP & Step & Free-log \\
\midrule
M/S & \CellACK{} & \CellACL{} & \CellACM{} & \CellACN{} & \CellACO{} & \CellACP{} & \CellACQ{} \\
M/S & \CellADE{} & \CellADF{} & \CellADG{} & \CellADH{} & \CellADI{} & \CellADJ{} & \CellADK{} \\
M/S & \CellADY{} & \CellADZ{} & \CellAEA{} & \CellAEB{} & \CellAEC{} & \CellAED{} & \CellAEE{} \\
M/S & \CellAES{} & \CellAET{} & \CellAEU{} & \CellAEV{} & \CellAEW{} & \CellAEX{} & \CellAEY{} \\
M/S & \CellAFM{} & \CellAFN{} & \CellAFO{} & \CellAFP{} & \CellAFQ{} & \CellAFR{} & \CellAFS{} \\
M/R & \CellAHI{} & \CellAHJ{} & \CellAHK{} & \CellAHL{} & \CellAHM{} & \CellAHN{} & \CellAHO{} \\
M/R & \CellAIC{} & \CellAID{} & \CellAIE{} & \CellAIF{} & \CellAIG{} & \CellAIH{} & \CellAII{} \\
M/R & \CellAIW{} & \CellAIX{} & \CellAIY{} & \CellAIZ{} & \CellAJA{} & \CellAJB{} & \CellAJC{} \\
M/R & \CellAJQ{} & \CellAJR{} & \CellAJS{} & \CellAJT{} & \CellAJU{} & \CellAJV{} & \CellAJW{} \\
M/R & \CellAKK{} & \CellAKL{} & \CellAKM{} & \CellAKN{} & \CellAKO{} & \CellAKP{} & \CellAKQ{} \\
G/S & \CellALV{} & \CellALW{} & \CellALX{} & \CellALY{} & \CellALZ{} & \CellAMA{} & \CellAMB{} \\
G/S & \CellAMP{} & \CellAMQ{} & \CellAMR{} & \CellAMS{} & \CellAMT{} & \CellAMU{} & \CellAMV{} \\
G/S & \CellANJ{} & \CellANK{} & \CellANL{} & \CellANM{} & \CellANN{} & \CellANO{} & \CellANP{} \\
G/R & \CellAPF{} & \CellAPG{} & \CellAPH{} & \CellAPI{} & \CellAPJ{} & \CellAPK{} & \CellAPL{} \\
G/R & \CellAPZ{} & \CellAQA{} & \CellAQB{} & \CellAQC{} & \CellAQD{} & \CellAQE{} & \CellAQF{} \\
G/R & \CellAQT{} & \CellAQU{} & \CellAQV{} & \CellAQW{} & \CellAQX{} & \CellAQY{} & \CellAQZ{} \\
\bottomrule
\end{tabular*}

\caption{Held-out RMSE (pp) and log loss (nats) for six fits. M and G denote MATH and GSM8K, S and R strict and relaxed scoring.}\label{tab:app-controls}
\end{table*}
\paragraph{Optimization.}
Minimize mean anchor Bernoulli loss. Enumerate ordered step splits, pool reversed levels and choose the earliest tied split. For raw sigmoid use $a,f\in[0,1]$, $c\in[0,2]$, $w\in[1/H,4]$. Start at $(.1,.75,c,w)$ in nested order with $c$ from $(.31,.44,.75)$ on MATH or $(.375,.625,.875)$ on GSM8K, then $w$ from $(.03,.25)$. Free-log interpolates two endpoint probabilities in $[0,1]$ on the log axis, continuing the slope beyond the anchors before clipping. Start at $(.25,.75)$ and $(.5,.5)$. Fixed forecasts use L-BFGS-B with finite differences, relative function tolerance $1\mathrm{e}{-}13$, projected gradient tolerance $1\mathrm{e}{-}5$ and at most 60 line-search steps. Take the first minimum among successful finite fits. Last digits can change across optimizers.

The additional controls and the log-loss fold and bootstrap refits use analytic gradients with SLSQP (tolerance $1\mathrm{e}{-}11$, 200 iterations), retaining these starts and tie rules. For log sigmoid use $(a,f)=(.1,.75)$ initially, $c\in[0,\max x]$ over anchors, $w\in[.01,4]$ and starts $(c,w)=(.3,.08),(.7,.4),(.7,1)$. Power uses the same initial levels and starts $r=.1,1,4$ in $[.001,20]$.
\paragraph{Nonmonotone anchors.}
Strict GSM8K Gemma E4B has means \StrictAnchors{}. Pooling the final pair, setting width to $1/H$ and matching the second anchor with the first as lower asymptote changes anchor loss by less than $1\mathrm{e}{-}8$. The largest prediction change across caps is \SensDelta{} in probability. RMSE moves from \SensBaseR{} to \SensNarrowR{} pp and loss from \SensBaseL{} to \SensNarrowL{}. Both still beat step (\SensStepR{} pp, \SensStepL{}).
\subsubsection{Paired uncertainty and question transfer}
Differences subtract raw sigmoid loss. Intervals are pointwise 95\% percentile limits. Fixed fits use \BootReps{} draws and refitted curves use \RefitN{} draws. Each question contributes every cap and model. Pooling weights these fixed models equally. Shared questions make the win count descriptive. Intervals spanning zero do not establish equivalence.
For paired uncertainty under both fitting protocols, see \mbox{Table~\ref{tab:app-intervals}}.
\begin{table*}[t]
\centering\footnotesize\setlength{\tabcolsep}{1pt}\begin{tabular*}{\linewidth}{@{\extracolsep{\fill}}llrrrrr@{}}
\toprule
Set & Model & Flat fixed & Flat refit & Step refit & Free-log refit & PCHIP refit \\
\midrule
M/S & \CellACK{} & \CellACR{} & \CellACS{} & \CellACT{} & \CellACU{} & \CellACV{} \\
M/S & \CellADE{} & \CellADL{} & \CellADM{} & \CellADN{} & \CellADO{} & \CellADP{} \\
M/S & \CellADY{} & \CellAEF{} & \CellAEG{} & \CellAEH{} & \CellAEI{} & \CellAEJ{} \\
M/S & \CellAES{} & \CellAEZ{} & \CellAFA{} & \CellAFB{} & \CellAFC{} & \CellAFD{} \\
M/S & \CellAFM{} & \CellAFT{} & \CellAFU{} & \CellAFV{} & \CellAFW{} & \CellAFX{} \\
M/S & Pooled & \CellAHD{} & \CellAHE{} & \CellAHF{} & \CellAHG{} & \CellAHH{} \\
M/R & \CellAHI{} & \CellAHP{} & \CellAHQ{} & \CellAHR{} & \CellAHS{} & \CellAHT{} \\
M/R & \CellAIC{} & \CellAIJ{} & \CellAIK{} & \CellAIL{} & \CellAIM{} & \CellAIN{} \\
M/R & \CellAIW{} & \CellAJD{} & \CellAJE{} & \CellAJF{} & \CellAJG{} & \CellAJH{} \\
M/R & \CellAJQ{} & \CellAJX{} & \CellAJY{} & \CellAJZ{} & \CellAKA{} & \CellAKB{} \\
M/R & \CellAKK{} & \CellAKR{} & \CellAKS{} & \CellAKT{} & \CellAKU{} & \CellAKV{} \\
M/R & Pooled & \CellALP{} & \CellALQ{} & \CellALR{} & \CellALS{} & \CellALT{} \\
G/S & \CellALV{} & \CellAMC{} & \CellAMD{} & \CellAME{} & \CellAMF{} & \CellAMG{} \\
G/S & \CellAMP{} & \CellAMW{} & \CellAMX{} & \CellAMY{} & \CellAMZ{} & \CellANA{} \\
G/S & \CellANJ{} & \CellANQ{} & \CellANR{} & \CellANS{} & \CellANT{} & \CellANU{} \\
G/S & Pooled & \CellAPA{} & \CellAPB{} & \CellAPC{} & \CellAPD{} & \CellAPE{} \\
G/R & \CellAPF{} & \CellAPM{} & \CellAPN{} & \CellAPO{} & \CellAPP{} & \CellAPQ{} \\
G/R & \CellAPZ{} & \CellAQG{} & \CellAQH{} & \CellAQI{} & \CellAQJ{} & \CellAQK{} \\
G/R & \CellAQT{} & \CellARA{} & \CellARB{} & \CellARC{} & \CellARD{} & \CellARE{} \\
G/R & Pooled & \CellARY{} & \CellARZ{} & \CellASA{} & \CellASB{} & \CellASC{} \\
\bottomrule
\end{tabular*}

\caption{Paired 95\% intervals for excess log loss over the raw sigmoid in nats. Fixed fits use \BootReps{} draws and refitted curves use \RefitN{} draws.}\label{tab:app-intervals}
\end{table*}
The first two numerical columns of \mbox{Table~\ref{tab:app-folds}} complete the refit intervals. The remaining columns give excess loss on alternating question folds, fitting on even rows and scoring odd rows in panel order and vice versa. Every problem is scored once.
\begin{table*}[t]
\centering\footnotesize\setlength{\tabcolsep}{1pt}\begin{tabular*}{\linewidth}{@{\extracolsep{\fill}}llrrrrrrrr@{}}
\toprule
Set & Model & Log sig. refit & Power refit & Step & Free-log & Flat & Log sig. & Power & PCHIP \\
\midrule
M/S & \CellACK{} & \CellACW{} & \CellACX{} & \CellACY{} & \CellACZ{} & \CellADA{} & \CellADB{} & \CellADC{} & \CellADD{} \\
M/S & \CellADE{} & \CellADQ{} & \CellADR{} & \CellADS{} & \CellADT{} & \CellADU{} & \CellADV{} & \CellADW{} & \CellADX{} \\
M/S & \CellADY{} & \CellAEK{} & \CellAEL{} & \CellAEM{} & \CellAEN{} & \CellAEO{} & \CellAEP{} & \CellAEQ{} & \CellAER{} \\
M/S & \CellAES{} & \CellAFE{} & \CellAFF{} & \CellAFG{} & \CellAFH{} & \CellAFI{} & \CellAFJ{} & \CellAFK{} & \CellAFL{} \\
M/S & \CellAFM{} & \CellAFY{} & \CellAFZ{} & \CellAGA{} & \CellAGB{} & \CellAGC{} & \CellAGD{} & \CellAGE{} & \CellAGF{} \\
M/S & Pooled & \CellAGV{} & \CellAGW{} & \CellAGX{} & \CellAGY{} & \CellAGZ{} & \CellAHA{} & \CellAHB{} & \CellAHC{} \\
M/R & \CellAHI{} & \CellAHU{} & \CellAHV{} & \CellAHW{} & \CellAHX{} & \CellAHY{} & \CellAHZ{} & \CellAIA{} & \CellAIB{} \\
M/R & \CellAIC{} & \CellAIO{} & \CellAIP{} & \CellAIQ{} & \CellAIR{} & \CellAIS{} & \CellAIT{} & \CellAIU{} & \CellAIV{} \\
M/R & \CellAIW{} & \CellAJI{} & \CellAJJ{} & \CellAJK{} & \CellAJL{} & \CellAJM{} & \CellAJN{} & \CellAJO{} & \CellAJP{} \\
M/R & \CellAJQ{} & \CellAKC{} & \CellAKD{} & \CellAKE{} & \CellAKF{} & \CellAKG{} & \CellAKH{} & \CellAKI{} & \CellAKJ{} \\
M/R & \CellAKK{} & \CellAKW{} & \CellAKX{} & \CellAKY{} & \CellAKZ{} & \CellALA{} & \CellALB{} & \CellALC{} & \CellALD{} \\
M/R & Pooled & \CellALH{} & \CellALI{} & \CellALJ{} & \CellALK{} & \CellALL{} & \CellALM{} & \CellALN{} & \CellALO{} \\
G/S & \CellALV{} & \CellAMH{} & \CellAMI{} & \CellAMJ{} & \CellAMK{} & \CellAML{} & \CellAMM{} & \CellAMN{} & \CellAMO{} \\
G/S & \CellAMP{} & \CellANB{} & \CellANC{} & \CellAND{} & \CellANE{} & \CellANF{} & \CellANG{} & \CellANH{} & \CellANI{} \\
G/S & \CellANJ{} & \CellANV{} & \CellANW{} & \CellANX{} & \CellANY{} & \CellANZ{} & \CellAOA{} & \CellAOB{} & \CellAOC{} \\
G/S & Pooled & \CellAOS{} & \CellAOT{} & \CellAOU{} & \CellAOV{} & \CellAOW{} & \CellAOX{} & \CellAOY{} & \CellAOZ{} \\
G/R & \CellAPF{} & \CellAPR{} & \CellAPS{} & \CellAPT{} & \CellAPU{} & \CellAPV{} & \CellAPW{} & \CellAPX{} & \CellAPY{} \\
G/R & \CellAPZ{} & \CellAQL{} & \CellAQM{} & \CellAQN{} & \CellAQO{} & \CellAQP{} & \CellAQQ{} & \CellAQR{} & \CellAQS{} \\
G/R & \CellAQT{} & \CellARF{} & \CellARG{} & \CellARH{} & \CellARI{} & \CellARJ{} & \CellARK{} & \CellARL{} & \CellARM{} \\
G/R & Pooled & \CellARQ{} & \CellARR{} & \CellARS{} & \CellART{} & \CellARU{} & \CellARV{} & \CellARW{} & \CellARX{} \\
\bottomrule
\end{tabular*}

\caption{Refitted 95\% intervals (\RefitN{} draws) for log sigmoid and power, followed by excess loss in nats on held-out questions.}\label{tab:app-folds}
\end{table*}
\paragraph{Regional sensitivity.}
On MATH the first three scores use below, interior and above caps. On GSM8K Near includes \GsmInterior{} and \OuterNear{}, Edge isolates \OuterNear{}, and Far tests \GsmLast{} alone. Near includes one extrapolation since the last anchor is below \OuterNear{}. Table~\ref{tab:refit} uses the actual anchor range. All is the equal-cap fixed-fit mean. Both interval columns cover all caps (\BootReps{} fixed-fit and \RefitN{} refitted draws).
The cap groups in \mbox{Table~\ref{tab:app-regions}} distinguish near and far forecasts.
\begin{table*}[t]
\centering\footnotesize\setlength{\tabcolsep}{1pt}\begin{tabular*}{\linewidth}{@{\extracolsep{\fill}}llrrrrrr@{}}
\toprule
Set & Curve & Low / Near & In / Edge & High / Far & All & Fixed 95\% CI & Refit 95\% CI \\
\midrule
M/S & Step & \CellASF{} & \CellASG{} & \CellASH{} & \CellASI{} & \CellASJ{} & \CellASK{} \\
M/S & Free-log & \CellASL{} & \CellASM{} & \CellASN{} & \CellASO{} & \CellASP{} & \CellASQ{} \\
M/S & Flat & \CellASR{} & \CellASS{} & \CellAST{} & \CellASU{} & \CellASV{} & \CellASW{} \\
M/S & Log sig. & \CellASX{} & \CellASY{} & \CellASZ{} & \CellATA{} & \CellATB{} & \CellATC{} \\
M/S & Power & \CellATD{} & \CellATE{} & \CellATF{} & \CellATG{} & \CellATH{} & \CellATI{} \\
M/R & Step & \CellATJ{} & \CellATK{} & \CellATL{} & \CellATM{} & \CellATN{} & \CellATO{} \\
M/R & Free-log & \CellATP{} & \CellATQ{} & \CellATR{} & \CellATS{} & \CellATT{} & \CellATU{} \\
M/R & Flat & \CellATV{} & \CellATW{} & \CellATX{} & \CellATY{} & \CellATZ{} & \CellAUA{} \\
M/R & Log sig. & \CellAUB{} & \CellAUC{} & \CellAUD{} & \CellAUE{} & \CellAUF{} & \CellAUG{} \\
M/R & Power & \CellAUH{} & \CellAUI{} & \CellAUJ{} & \CellAUK{} & \CellAUL{} & \CellAUM{} \\
G/S & Step & \CellAUQ{} & \CellAUR{} & \CellAUS{} & \CellAUT{} & \CellAUU{} & \CellAUV{} \\
G/S & Free-log & \CellAUW{} & \CellAUX{} & \CellAUY{} & \CellAUZ{} & \CellAVA{} & \CellAVB{} \\
G/S & Flat & \CellAVC{} & \CellAVD{} & \CellAVE{} & \CellAVF{} & \CellAVG{} & \CellAVH{} \\
G/S & Log sig. & \CellAVI{} & \CellAVJ{} & \CellAVK{} & \CellAVL{} & \CellAVM{} & \CellAVN{} \\
G/S & Power & \CellAVO{} & \CellAVP{} & \CellAVQ{} & \CellAVR{} & \CellAVS{} & \CellAVT{} \\
G/R & Step & \CellAVU{} & \CellAVV{} & \CellAVW{} & \CellAVX{} & \CellAVY{} & \CellAVZ{} \\
G/R & Free-log & \CellAWA{} & \CellAWB{} & \CellAWC{} & \CellAWD{} & \CellAWE{} & \CellAWF{} \\
G/R & Flat & \CellAWG{} & \CellAWH{} & \CellAWI{} & \CellAWJ{} & \CellAWK{} & \CellAWL{} \\
G/R & Log sig. & \CellAWM{} & \CellAWN{} & \CellAWO{} & \CellAWP{} & \CellAWQ{} & \CellAWR{} \\
G/R & Power & \CellAWS{} & \CellAWT{} & \CellAWU{} & \CellAWV{} & \CellAWW{} & \CellAWX{} \\
\bottomrule
\end{tabular*}

\caption{Excess loss in nats by cap region. Both 95\% intervals pool all test caps (\BootReps{} fixed-fit draws and \RefitN{} refitted draws).}\label{tab:app-regions}
\end{table*}
\paragraph{Matched continuation.}
Table~\ref{tab:tails} compares forecasts on the same exterior caps. For a forecast $p$ and pass fraction $a$ we compute $-a\log p-(1-a)\log(1-p)$, then average differences equally across models and the indicated caps.
We resample questions within task, keeping forecasts fixed. Intervals are pointwise percentile limits. Scoring clips each probability to $[\epsilon,1-\epsilon]$.
\begin{table*}[t]
\centering\footnotesize\setlength{\tabcolsep}{1.5pt}
\begin{tabular*}{\linewidth}{@{\extracolsep{\fill}}llrrrr@{}}
\toprule
Set & Region & $k$ & Free-log $-$ Flat-ext & Free-log $-$ Raw & Flat-ext $-$ Raw \\
\midrule
M/S & Out & \TailK{} & $\TailMSOutDiff\,\TailMSOutDiffCI$ & $\TailMSOutFree\,\TailMSOutFreeCI$ & $\TailMSOutExt\,\TailMSOutExtCI$ \\
M/S & Out & \TailKMid{} & $\TailMSOutDiffMid\,\TailMSOutDiffMidCI$ & $\TailMSOutFreeMid\,\TailMSOutFreeMidCI$ & $\TailMSOutExtMid\,\TailMSOutExtMidCI$ \\
M/S & Out & \TailKMild{} & $\TailMSOutDiffMild\,\TailMSOutDiffMildCI$ & $\TailMSOutFreeMild\,\TailMSOutFreeMildCI$ & $\TailMSOutExtMild\,\TailMSOutExtMildCI$ \\
M/S & Low & \TailK{} & $\TailMSLowDiff\,\TailMSLowDiffCI$ & $\TailMSLowFree\,\TailMSLowFreeCI$ & $\TailMSLowExt\,\TailMSLowExtCI$ \\
M/S & Low & \TailKMid{} & $\TailMSLowDiffMid\,\TailMSLowDiffMidCI$ & $\TailMSLowFreeMid\,\TailMSLowFreeMidCI$ & $\TailMSLowExtMid\,\TailMSLowExtMidCI$ \\
M/S & Low & \TailKMild{} & $\TailMSLowDiffMild\,\TailMSLowDiffMildCI$ & $\TailMSLowFreeMild\,\TailMSLowFreeMildCI$ & $\TailMSLowExtMild\,\TailMSLowExtMildCI$ \\
M/S & High & \TailK{} & $\TailMSHighDiff\,\TailMSHighDiffCI$ & $\TailMSHighFree\,\TailMSHighFreeCI$ & $\TailMSHighExt\,\TailMSHighExtCI$ \\
M/S & High & \TailKMid{} & $\TailMSHighDiffMid\,\TailMSHighDiffMidCI$ & $\TailMSHighFreeMid\,\TailMSHighFreeMidCI$ & $\TailMSHighExtMid\,\TailMSHighExtMidCI$ \\
M/S & High & \TailKMild{} & $\TailMSHighDiffMild\,\TailMSHighDiffMildCI$ & $\TailMSHighFreeMild\,\TailMSHighFreeMildCI$ & $\TailMSHighExtMild\,\TailMSHighExtMildCI$ \\
G/S & Out & \TailK{} & $\TailGSOutDiff\,\TailGSOutDiffCI$ & $\TailGSOutFree\,\TailGSOutFreeCI$ & $\TailGSOutExt\,\TailGSOutExtCI$ \\
G/S & Out & \TailKMid{} & $\TailGSOutDiffMid\,\TailGSOutDiffMidCI$ & $\TailGSOutFreeMid\,\TailGSOutFreeMidCI$ & $\TailGSOutExtMid\,\TailGSOutExtMidCI$ \\
G/S & Out & \TailKMild{} & $\TailGSOutDiffMild\,\TailGSOutDiffMildCI$ & $\TailGSOutFreeMild\,\TailGSOutFreeMildCI$ & $\TailGSOutExtMild\,\TailGSOutExtMildCI$ \\
\bottomrule

\end{tabular*}
\caption{Strict exterior log-loss differences in nats with paired 95\% intervals (\TailDraws{} question draws). Raw denotes the raw sigmoid and $\epsilon=10^{-k}$. MATH (M) uses \LowCap{} tokens below (Low) and \TailCaps{} above (High). Out pools all exterior caps, including \GsmExterior{} for GSM8K (G).}\label{tab:tails}
\end{table*}

\subsubsection{Forecasts from low caps and budget decisions}
Table~\ref{tab:forecastgrid} compares both designs. The low-cap fits use SLSQP for the sigmoid and free-log with tolerance $1\mathrm{e}{-}12$ and up to 500 iterations. Sigmoid centers start at $.31,.5,.75,1,1.5$ with both original widths. We fit logit by BFGS on the unconstrained likelihood.
For the low-cap test we refit on MATH at \StudyMtrain{} tokens and forecast \StudyMtest{}. On GSM8K we fit at \StudyGtrain{} and forecast \StudyGtest{}. No \LastCap{}-token GSM8K observations are available. These grids test early extrapolation without assuming that every model is still improving. Test caps also change, so the difference between columns does not isolate anchor placement.

We pool squared errors across models and test caps before taking the root. Brier scores average squared errors against individual binary outcomes. For each model and price we choose the smallest maximizer $\hat B$ of $\hat p(B)-cB$ among test caps. Regret in pp is
\[
100\bigl[\max_B\{A(B)-cB\}-A(\hat B)+c\hat B\bigr],
\]
where $A$ is measured accuracy. We average equally over models and prices, with $1000c$ taking values $0$, $.01$, $.025$, $.05$, $.1$, $.2$ and $.4$. This exploratory grid prices reserved capacity. The empirical oracle can benefit from sampling noise.

\begin{table*}[t]
\centering\footnotesize\setlength{\tabcolsep}{2pt}
\begin{tabular*}{\textwidth}{@{\extracolsep{\fill}}llrrrrrrrrrrr@{}}
\toprule
 & & \multicolumn{7}{c}{Original anchors} & \multicolumn{4}{c}{Low anchors} \\
\cmidrule(lr){3-9}\cmidrule(l){10-13}
 & Method & RMSE & L10 & L6 & L3 & L2 & Brier & Reg. & RMSE & L10 & Brier & Reg. \\
\midrule
M & Sigmoid & 3.14 & 0.6047 & 0.6047 & 0.6047 & 0.6047 & 0.2084 & 0.40 & 21.31 & 0.6753 & 0.2416 & 7.55 \\
M & Step & 9.67 & 0.6225 & 0.6225 & 0.6225 & 0.6225 & 0.2168 & 2.96 & 24.83 & 0.7096 & 0.2579 & 10.05 \\
M & Free-log & 8.82 & 0.8311 & 0.7390 & 0.6700 & 0.6474 & 0.2152 & 2.65 & 13.69 & 1.2392 & 0.2150 & 2.73 \\
M & Flat-tail & 3.26 & 0.6050 & 0.6050 & 0.6050 & 0.6050 & 0.2085 & 0.84 & 22.91 & 0.6904 & 0.2487 & 10.05 \\
M & Logit & 6.57 & 0.6156 & 0.6156 & 0.6156 & 0.6156 & 0.2118 & 1.52 & 12.29 & 0.6275 & 0.2113 & 2.36 \\
\midrule
G & Sigmoid & 3.29 & 0.5282 & 0.5282 & 0.5282 & 0.5282 & 0.1750 & 1.13 & 4.00 & 0.4934 & 0.1600 & 0.77 \\
G & Step & 8.40 & 0.5415 & 0.5415 & 0.5415 & 0.5415 & 0.1810 & 2.74 & 7.19 & 0.5044 & 0.1635 & 1.13 \\
G & Free-log & 8.48 & 0.8401 & 0.7019 & 0.5984 & 0.5650 & 0.1811 & 3.30 & 20.16 & 1.8335 & 0.1990 & 2.06 \\
G & Flat-tail & 2.81 & 0.5273 & 0.5273 & 0.5273 & 0.5273 & 0.1747 & 1.34 & 4.45 & 0.4948 & 0.1604 & 1.13 \\
G & Logit & 6.93 & 0.5402 & 0.5402 & 0.5402 & 0.5402 & 0.1787 & 2.78 & 16.85 & 0.5997 & 0.1868 & 1.00 \\
\bottomrule
\end{tabular*}

\caption{Strict forecasts on MATH (M) and GSM8K (G). RMSE and regret (Reg.) are in pp. L$k$ is Bernoulli log loss in nats with symmetric clipping at $10^{-k}$. Only log loss uses this floor. Logit uses two coefficients and the sigmoid uses four.}\label{tab:forecastgrid}
\end{table*}

On the original grids the strict logit excess over the sigmoid is \ForecastMSSigLoss{} nats on MATH and \ForecastGSSigLoss{} on GSM8K. Paired 95\% intervals are $\ForecastMSSigCI$ and $\ForecastGSSigCI$. Against Flat-tail they are $\ForecastMSFlatCI$ and $\ForecastGSFlatCI$. We use 10,000 percentile draws of whole questions within task, retaining all models and caps with fits fixed. Under relaxed scoring all four intervals include zero. These pointwise comparisons do not address decoding variability.

\subsection{Checking the Coarse Grid}\label{app:audit}
We regress strict natural accuracy on the empirical native-stop CDF by least squares with an intercept. We also report in \mbox{Table~\ref{tab:app-selection}} natural-arm log loss leaving one interior budget out at a time. Fixed log uses the zero-budget constraint. The last column uses a BIC penalty of $k\log(\NItems)$ on the marginal likelihood. Both criteria score repeated observations on the same problems.
\begin{table*}[t]
\centering\small\begin{tabular*}{\linewidth}{@{\extracolsep{\fill}}lrrrrrrl@{}}
\toprule
Model & Fit & Step & Fixed log & Free log & Sigmoid & Piecewise & BIC winner \\
\midrule
\CellBNK{} & \CellBNL{} & \CellBNM{} & \CellBNN{} & \CellBNO{} & \CellBNP{} & \CellBNQ{} & \CellBNR{} \\
\CellBNS{} & \CellBNT{} & \CellBNU{} & \CellBNV{} & \CellBNW{} & \CellBNX{} & \CellBNY{} & \CellBNZ{} \\
\CellBOA{} & \CellBOB{} & \CellBOC{} & \CellBOD{} & \CellBOE{} & \CellBOF{} & \CellBOG{} & \CellBOH{} \\
\CellBOI{} & \CellBOJ{} & \CellBOK{} & \CellBOL{} & \CellBOM{} & \CellBON{} & \CellBOO{} & \CellBOP{} \\
\CellBOQ{} & \CellBOR{} & \CellBOS{} & \CellBOT{} & \CellBOU{} & \CellBOV{} & \CellBOW{} & \CellBOX{} \\
\CellBOY{} & \CellBOZ{} & \CellBPA{} & \CellBPB{} & \CellBPC{} & \CellBPD{} & \CellBPE{} & \CellBPF{} \\
\CellBPG{} & \CellBPH{} & \CellBPI{} & \CellBPJ{} & \CellBPK{} & \CellBPL{} & \CellBPM{} & \CellBPN{} \\
\bottomrule
\end{tabular*}

\caption{Natural stopping on MATH. Stop-frequency fit (coefficient of determination), leave-one-interior-cap-out log losses and full-grid BIC choice.}\label{tab:app-selection}
\end{table*}
\par\noindent For each question we average paired natural changes across models and divide by interval length in units of \CapA{} tokens. Bounds are pointwise 95\% question-cluster bootstrap limits (\BootReps{} draws). The ordered estimates describe deceleration without testing all adjacent differences.
For the corresponding gains per unit of budget, see \mbox{Table~\ref{tab:app-slopes}}.
\begin{table*}[t]
\centering\small\begin{tabular*}{\linewidth}{@{\extracolsep{\fill}}lrrr@{}}
\toprule
Interval & pp per \CapA{} tokens & Lower & Upper \\
\midrule
\CellBMP{} & \CellBMQ{} & \CellBMR{} & \CellBMS{} \\
\CellBMT{} & \CellBMU{} & \CellBMV{} & \CellBMW{} \\
\CellBMX{} & \CellBMY{} & \CellBMZ{} & \CellBNA{} \\
\CellBNB{} & \CellBNC{} & \CellBND{} & \CellBNE{} \\
\CellBNF{} & \CellBNG{} & \CellBNH{} & \CellBNI{} \\
\bottomrule
\end{tabular*}

\caption{Natural accuracy gains on MATH with paired 95\% limits (\BootReps{} question draws, no curve fitting).}\label{tab:app-slopes}
\end{table*}

\subsection{Native thinking by seed}
\begin{table*}[t]
\centering\small\setlength{\tabcolsep}{2pt}
\SweepDetail
\par\medskip
\SweepForecasts
\caption{Strict accuracy and open blocks (\%, top) and forecast MAE (pp, bottom) by seed. Accuracy is Closed through \SweepCapG{} and Unassisted at $B=\SweepCapH{}$. Open refers to the final budget only. The targets for MAE are \SweepTest{} tokens.}
\label{tab:runs}
\end{table*}
For the \SweepN{}-question runs in Table~\ref{tab:runs}, we fit the unregularized log sigmoid by L-BFGS-B on $\log(B/H)$ with $H=\SweepCapD{}$, $c\in[-3,3]$ and $w\in[.01,5]$. The midpoint $He^c$ can thus exceed the last anchor. Each row uses the same questions across budgets. We compute the changes in Table~\ref{tab:early} before rounding the two endpoint means.
\subsection{Forecasts on the smaller panel}
\begin{table*}[t]
\centering\footnotesize\setlength{\tabcolsep}{1.5pt}
\StudyEarly
\caption{Strict MAE in pp for native \texttt{<think>} at seed \CtrlSeed{} (task names) and dense MATH without thinking (seed numbers). L, S and F are as in Table~\ref{tab:mixed}. U and Raw are the original unregularized log- and raw-budget sigmoid forecasts. Difference columns give paired refitted 95\% intervals. Seed SD is the sample standard deviation of dense MAE.}
\label{tab:aux}
\end{table*}

On a separate panel of \CtrlItems{} questions per task, we enable native \texttt{<think>}, fit \CtrlNativeFit{} tokens and forecast \CtrlNativeTest{}. We close any open thinking block before requesting an answer at the cap. For dense MATH we disable thinking and repeat the entire sweep with seeds \CtrlSeeds{}. We fit \CtrlDenseFit{} and predict \CtrlDenseTest{}. We use strict box extraction in both. Neither design includes interpolation in its error. The templates also differ in their cap grids, so a difference between panels cannot isolate the effect of enabling thinking.

Table~\ref{tab:aux} shows the cost of assuming progress has ended. Every F minus S interval lies above zero across the \StudyRuns{} early holdouts. Every L minus S interval includes zero. The distinction matters for a user choosing a forecast. The data give a reason to allow further gains but little basis for choosing a particular rate of saturation.

The original unregularized log sigmoid looks especially accurate on native \CtrlModelA{} MATH. Accuracy rises from \CtrlAMATHAccD\% at \CtrlNativeEnd{} tokens to \CtrlAMATHAccE\% at \StudyNativeAdd{}. Its MAE is \CtrlAMATHLog{} pp, compared with \CtrlBMATHLog{} on \CtrlModelB{}. On GSM8K, logit has lower error than U for the larger model and higher error for the smaller one. With thinking disabled, logit beats U in \CtrlWins{} of \CtrlTrials{} runs. The seed spread for the larger model helps explain why a single run is a poor guide to the next one.

\subsection{What do the anchors identify?}
\begin{table*}[t]
\centering\footnotesize\setlength{\tabcolsep}{1.5pt}
\StudySensitivity
\caption{Strict errors and forecast spreads in pp. Left, four-anchor sensitivity. Anchor is the largest within-cap prediction range at any anchor and Last is the range at the final target under the tight tolerance. Tight MAE gives the corresponding error range. Right, digits give anchor counts for matched targets. Intervals compare five-anchor MAEs (paired 95\%).}
\label{tab:sensitive}
\end{table*}
A four-parameter sigmoid fitted to four proportions has zero nominal residual degrees of freedom. Even a small residual can conceal a large range of forecasts. To separate uncertainty in the tail from error at observed caps, we profile the upper level $u$ without a penalty. At each multiple of $.025$ through one, we optimize $a,c,w$ from several starts with $0\le a\le u$, $c$ within the anchor range and $.01\le w\le4$. We keep converged solutions within $.1$ or $1$ nat of the smallest total anchor loss found across the search. These tolerances measure sensitivity. Correlated outcomes make a likelihood-ratio confidence interpretation inappropriate.

For native \CtrlModelA{} MATH the tight set spans at most \StudyAnchor{} pp at any anchor but \StudyTail{} pp at the final cap. Held-out MAE ranges from \StudySpan{} pp (Table~\ref{tab:sensitive}). The original unregularized log sigmoid (U) forecast falls outside that tight error range. To see how the ambiguity arises, consider a transition narrow enough that all but the last anchor sit near the lower level. Moving the center slightly changes how much of the rise the last anchor captures. A compensating change in the upper level can preserve the fitted value there while changing every later forecast. In that case observing another early point helps estimate the lower level but does little to constrain the plateau.

 The profile uses an explicit midpoint bound and a finite search, so its extrema describe feasible alternatives and need not exhaust them.

\paragraph{Adding an observation.}
We now evaluate both fits on \StudyNativeHold{} tokens for native thinking and \StudyDenseHold{} for dense MATH. We either withhold the intervening cap entirely or add it to training (\StudyNativeAdd{} and \StudyDenseAdd{}, respectively). Five anchors leave $\mathrm{df}=\StudyDF$ nominal residual degree of freedom before regularization. The center range expands with the new anchor. We compare the same fitting procedure on the same targets.

The extra observation sharply reduces S error on native \CtrlModelA{} MATH. On \CtrlModelB{} the remaining error is large and logit gives a much closer point forecast. Even within dense MATH the additional anchor sometimes increases S error. A positive residual degree of freedom permits a check on fit, but does not ensure precise extrapolation.

Table~\ref{tab:sensitive} shows why the extra measurement changes the comparison with F. All native F minus S intervals now include zero. Once we observe a much higher accuracy, holding that level fixed is less costly. Several dense MATH intervals still exclude zero. The number of anchors alone does not explain these differences.
\subsection{Cap accuracies and original forecasts}
\CtrlTable
Table~\ref{tab:relax} repeats the mixed-grid comparison after relaxing extraction. Table~\ref{tab:matched} gives the wider sensitivity range and additional paired intervals.
\begin{table*}[t]
\centering\small\setlength{\tabcolsep}{2pt}
\StudyRelax
\caption{Relaxed scoring on the mixed grid. Columns follow Table~\ref{tab:mixed}.}\label{tab:relax}
\end{table*}
\begin{table*}[t]
\centering\footnotesize\setlength{\tabcolsep}{1.5pt}
\StudyMatched
\caption{Paired MAE differences in pp with refitted 95\% intervals. Wider MAE uses the full early targets and a one-nat tolerance. The other columns use matched targets with four or five anchors. F (five) gives absolute error. Task and seed labels follow Table~\ref{tab:aux}.}
\label{tab:matched}
\end{table*}
Table~\ref{tab:thinking} records all strict cap means behind Table~\ref{tab:aux}. For native \CtrlModelA{} MATH the best profile fit found has $(a,u,c,w)=(\StudyParam)$, anchor predictions $(\StudyPred)$ and summed negative log likelihood \StudyLoss. At each upper level we use sequential least squares programming with initial lower level equal to the smaller of that level and the smallest observed anchor mean. Center and width start at $(.3,.08),(.7,.4),(.7,1)$ and at the largest log anchor and $.1$ below it with width $.01$. We retain successful solutions from all starts for the sensitivity ranges. The reported original forecasts come from saved predictions and are separate from this search.
\section{Answer Extraction, Partial Expert Replay and Cross-Domain Measurements}\label{app:C}
We separate scoring effects from task differences in Section~\ref{sec:cross}.
\subsection{Answer Extraction and the Partial Expert Panel}\label{app:box}

\begin{figure*}[t]
\centering\includegraphics[width=\textwidth]{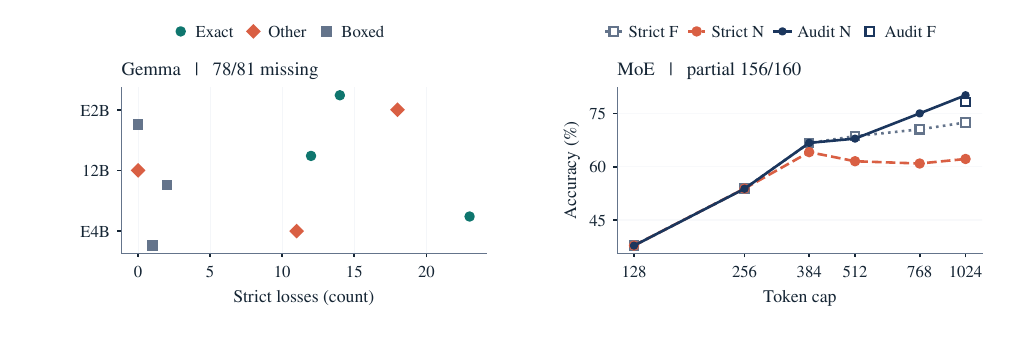}
\caption{\textbf{Readout sensitivity.} Left, strict Gemma losses at \CapF{}. Exact and Other distinguish unboxed answers with and without a match under initial extraction. Right, the partial expert panel has initial relaxed forced accuracy only at the final cap. Appendix~\ref{app:box} gives deterministic numeric rescoring.}
\label{fig:extract}
\end{figure*}

A loss at \CapF{} means that forced readout succeeds and natural stopping fails. Missing denotes no extractable box. Exact and Other partition those omissions by normalized reference match in the initial extraction summary. Boxed denotes a parsed but incorrect answer. The last columns give natural minus forced accuracy in pp after scoring both arms under each rule and relaxed wins/losses. Changes in paired counts need not equal recoveries among the original losses.
The complete Gemma comparisons appear in \mbox{Table~\ref{tab:app-boxes}}.
\begin{table*}[t]
\centering\small\begin{tabular*}{\linewidth}{@{\extracolsep{\fill}}lrrrrrrrr@{}}
\toprule
Model & Loss & Missing & Exact & Other & Boxed & Strict & Relaxed & W/L \\
\midrule
\CellBPY{} & \CellBPZ{} & \CellBQA{} & \CellBQB{} & \CellBQC{} & \CellBQD{} & \CellBQE{} & \CellBQF{} & \CellBQG{} \\
\CellBQI{} & \CellBQJ{} & \CellBQK{} & \CellBQL{} & \CellBQM{} & \CellBQN{} & \CellBQO{} & \CellBQP{} & \CellBQQ{} \\
\CellBQS{} & \CellBQT{} & \CellBQU{} & \CellBQV{} & \CellBQW{} & \CellBQX{} & \CellBQY{} & \CellBQZ{} & \CellBRA{} \\
\bottomrule
\end{tabular*}

\caption{Strict Gemma losses at \CapF{} tokens, accuracy differences (pp) and relaxed wins and losses.}\label{tab:app-boxes}
\end{table*}
Conditional on successful strict extraction, natural accuracies in table order are \ConditionalA\%, \ConditionalB\% and \ConditionalC\%. These conditional samples vary by model. They describe the parsed subset and do not estimate the accuracy of the missing answers.
See Figure~\ref{fig:extract} for the loss decomposition and expert curves.

\paragraph{Partial panel.}
The \texttt{\MoEName} panel covers \ExpertPct\% of questions at every cap. \ExpertNote{}
At \CapF{}, \ExpertMissing{} of \ExpertLost{} strict losses lack a box. The initial extraction summary reports recovery of \BlindGold{} of these (\BlindPct\%). Natural accuracy rises from \BlindStart\% to \BlindEnd\%, with forced accuracy at \BlindForced\% at the last cap. The difference shifts from $\ExpertStrict$ to $\BlindGap$ pp (\BlindWins{} wins, \BlindLosses{} losses).

\paragraph{Sensitivity to extraction.}
The initial extraction supplies aggregates only. The expert checkpoints retain strict answers and text. For an independently reproducible sensitivity check, we keep the strict answer when present and otherwise take the last signed decimal numeral in the cleaned response or readout suffix. We apply this rule before comparing with the reference. It recovers \ExpertGold{} omissions (\ExpertRecovery\%) and yields $\ExpertRelaxed$ pp. Both rules substantially reduce the deficit. Its final sign depends on the extractor. Entries are percentages and paired wins/losses. EOS and extraction refer to the strict natural arm.
We report partial coverage separately in \mbox{Table~\ref{tab:app-partial}}.
\begin{table*}[t]
\centering\small\setlength{\tabcolsep}{3pt}\begin{tabular*}{\linewidth}{@{\extracolsep{\fill}}rrrrrrrrrr@{}}
\toprule
$B$ & Strict F & Strict N & W/L & Numeric F & Numeric N & W/L & Audit N & EOS & Extract N \\
\midrule
\CellBRS{} & \CellBRT{} & \CellBRU{} & \CellBRV{} & \CellBRW{} & \CellBRX{} & \CellBRY{} & \CellBRZ{} & \CellBSA{} & \CellBSB{} \\
\CellBSC{} & \CellBSD{} & \CellBSE{} & \CellBSF{} & \CellBSG{} & \CellBSH{} & \CellBSI{} & \CellBSJ{} & \CellBSK{} & \CellBSL{} \\
\CellBSM{} & \CellBSN{} & \CellBSO{} & \CellBSP{} & \CellBSQ{} & \CellBSR{} & \CellBSS{} & \CellBST{} & \CellBSU{} & \CellBSV{} \\
\CellBSW{} & \CellBSX{} & \CellBSY{} & \CellBSZ{} & \CellBTA{} & \CellBTB{} & \CellBTC{} & \CellBTD{} & \CellBTE{} & \CellBTF{} \\
\CellBTG{} & \CellBTH{} & \CellBTI{} & \CellBTJ{} & \CellBTK{} & \CellBTL{} & \CellBTM{} & \CellBTN{} & \CellBTO{} & \CellBTP{} \\
\CellBTQ{} & \CellBTR{} & \CellBTS{} & \CellBTT{} & \CellBTU{} & \CellBTV{} & \CellBTW{} & \CellBTX{} & \CellBTY{} & \CellBTZ{} \\
\bottomrule
\end{tabular*}

\caption{Partial expert panel ($n=\MoEN$). Accuracy, native stops and extraction are percentages. W/L compares natural with forced readout.}\label{tab:app-partial}
\end{table*}

\subsubsection{Deterministic numeric rescoring}
The initial blind-extraction summary reports \BoxGold/\BoxMiss{} coarse and \BlindGold/\ExpertMissing{} expert recoveries. Individual decisions and the original parser version are unavailable. Deterministic numeric rescoring of \NumericCount{} omissions gives \ReplayGold/\BoxMiss{} and \ExpertGold/\ExpertMissing{}, respectively. We use the original coarse generations for the \BoxMiss{} coarse omissions and the expert generations for the \ExpertMissing{} expert omissions.

Retain a nonempty strict answer. Otherwise use the saved raw text (the readout suffix for unfinished paths). Remove Markdown fence lines and backticks, trim whitespace and take the last nonoverlapping match of
\verb![-+]?(?:\d+(?:\.\d+)?|\.\d+)!.
No match gives a missing answer. Compare strings exactly, without rounding, unit conversion or symbolic simplification. Recovery counts matches among strict forced successes with missing natural answers. Wins and losses compare the rescored arms across the full panel.
The fallback changes paired outcomes in \mbox{Table~\ref{tab:app-replay}}.
\begin{table*}[t]
\centering\small\begin{tabular*}{\linewidth}{@{\extracolsep{\fill}}lrrrrrr@{}}
\toprule
Model & Missing & Recovered & F correct & N correct & Wins & Losses \\
\midrule
\CellAZK{} & \CellAZL{} & \CellAZM{} & \CellAZN{} & \CellAZO{} & \CellAZP{} & \CellAZQ{} \\
\CellAZR{} & \CellAZS{} & \CellAZT{} & \CellAZU{} & \CellAZV{} & \CellAZW{} & \CellAZX{} \\
\CellAZY{} & \CellAZZ{} & \CellBAA{} & \CellBAB{} & \CellBAC{} & \CellBAD{} & \CellBAE{} \\
\bottomrule
\end{tabular*}

\caption{Numeric fallback on missing boxes. Wins and losses compare rescored natural and forced predictions.}\label{tab:app-replay}
\end{table*}

\subsection{Cross-Domain Measurements}\label{app:domain}
\begin{table*}[t]
\caption{\textbf{Natural stopping across tasks.} Split (tokens), log width, log minus step AIC and jump (pp). W/L and exact $p$ compare \CapB{} against \SmallCap{}. MATH pairs appear in Table~\ref{tab:app-pairs}. $\dagger$ Width unresolved at the lower bound. $^{*}$ Same programs after guard removal. We omit widths for Gemma code.}
\label{tab:domains}
\small\centering\setlength{\tabcolsep}{3.5pt}\renewcommand{\arraystretch}{1.1}
\begin{tabular*}{\linewidth}{@{\extracolsep{\fill}}llrrrrrrrr@{}}
\toprule  & & \multicolumn{5}{c}{Natural stopping} & \multicolumn{3}{c}{Paired outcomes} \\ \cmidrule(lr){3-7}\cmidrule(lr){8-10}
Task & Model & $n$ & Split & Width & $\Delta$AIC & Jump & W & L & $p$ \\
\midrule
GSM8K & \CellBUA{} & \CellBUB{} & \CellBUC{} & \CellBUD{} & \CellBUE{} & \CellBUF{} & \CellBUG{} & \CellBUH{} & \CellBUI{} \\
GSM8K & \CellBUJ{} & \CellBUK{} & \CellBUL{} & \CellBUM{} & \CellBUN{} & \CellBUO{} & \CellBUP{} & \CellBUQ{} & \CellBUR{} \\
GSM8K & \ModelC{} & \GTN{} & \GTMathNSplit{} & \GTMathNWidth{} & \GTMathNAic{} & \GTMathNJump{} & \GTMathNW{} & \GTMathNL{} & \GTMathNP{} \\
MBPP & \CellBVB{} & \CellBVC{} & \CellBVD{} & $\dagger$ & \CellBVE{} & \CellBVF{} & \CellBVG{} & \CellBVH{} & \CellBVI{} \\
MBPP & \CellBVJ{} & \CellBVK{} & \CellBVL{} & $\dagger$ & \CellBVM{} & \CellBVN{} & \CellBVO{} & \CellBVP{} & \CellBVQ{} \\
MBPP & \ModelC{} & \GTN{} & \GTCodeNSplit{} & -- & \GTCodeNAic{} & \GTCodeNJump{} & \GTCodeNW{} & \GTCodeNL{} & \GTCodeNP{} \\
MBPP & \ModelC{}$^{*}$ & \GTN{} & \GTStripNSplit{} & -- & \GTStripNAic{} & \GTStripNJump{} & \GTStripNW{} & \GTStripNL{} & \GTStripNP{} \\
MATH & \CellBVR{} & \CellBVS{} & \CellBVT{} & \CellBVU{} & \CellBVV{} & \CellBVW{} & -- & -- & -- \\
MATH & \CellBVX{} & \CellBVY{} & \CellBVZ{} & \CellBWA{} & \CellBWB{} & \CellBWC{} & -- & -- & -- \\
MATH & \CellBWD{} & \CellBWE{} & \CellBWF{} & \CellBWG{} & \CellBWH{} & \CellBWI{} & -- & -- & -- \\
\bottomrule
\end{tabular*}

\end{table*}
Read each accuracy sequence in cap order (\TransferGrid{}). At the final cap we give mean trace length, mean length including suffixes and the number of requested suffixes. F and N denote forced and natural policies. MBPP scores here use the original guard (Section~\ref{sec:cross}). For the two daggered rows in Table~\ref{tab:domains}, at log scale $s=.01$, refitting both asymptotes and the midpoint matches the best unconstrained-width loss to within $1\mathrm{e}{-}8$ or improves it.
\par\smallskip
MATH has a larger fitted width in all three arithmetic comparisons, with little separation for Gemma. To isolate grid choice, we dropped the shortest arithmetic cap and refit ordered steps on the common MATH grid. MATH minus GSM8K split differences were \CommonShifts{} tokens in \mbox{Table~\ref{tab:domains}} order. The shift survives matching the grid, although readout cues and panel composition still differ. For MiniCPM and Qwen the original code split lies outside the arithmetic-to-MATH range. The paired change after \CapB{} is inconclusive for Qwen under the original scoring rule.

For the transfer curves and suffix counts, see \mbox{Table~\ref{tab:app-supplement}}.
\begin{table*}[t]
\centering\footnotesize\setlength{\tabcolsep}{1pt}\begin{tabular*}{\linewidth}{@{\extracolsep{\fill}}llrlrrrr@{}}
\toprule
Task & Model & $n$ & Arm & Accuracy (\%) & Trace & Total & Suffixes \\
\midrule
GSM8K & \CellBWZ{} & \CellBXA{} & F & \CellBXB{} & \CellBXC{} & \CellBXD{} & \CellBXE{} \\
GSM8K & \CellBXF{} & \CellBXG{} & N & \CellBXH{} & \CellBXI{} & \CellBXJ{} & \CellBXK{} \\
MBPP & \CellBXL{} & \CellBXM{} & F & \CellBXN{} & \CellBXO{} & \CellBXP{} & \CellBXQ{} \\
MBPP & \CellBXR{} & \CellBXS{} & N & \CellBXT{} & \CellBXU{} & \CellBXV{} & \CellBXW{} \\
GSM8K & \CellBXX{} & \CellBXY{} & F & \CellBXZ{} & \CellBYA{} & \CellBYB{} & \CellBYC{} \\
GSM8K & \CellBYD{} & \CellBYE{} & N & \CellBYF{} & \CellBYG{} & \CellBYH{} & \CellBYI{} \\
MBPP & \CellBYJ{} & \CellBYK{} & F & \CellBYL{} & \CellBYM{} & \CellBYN{} & \CellBYO{} \\
MBPP & \CellBYP{} & \CellBYQ{} & N & \CellBYR{} & \CellBYS{} & \CellBYT{} & \CellBYU{} \\
GSM8K & \ModelC{} & \GTN{} & F & \GTMathFRates{} & \GTMathFTrace{} & \GTMathFTotal{} & \GTMathFSuffix{} \\
GSM8K & \ModelC{} & \GTN{} & N & \GTMathNRates{} & \GTMathNTrace{} & \GTMathNTotal{} & \GTMathNSuffix{} \\
MBPP & \ModelC{} & \GTN{} & F & \GTCodeFRates{} & \GTCodeFTrace{} & \GTCodeFTotal{} & \GTCodeFSuffix{} \\
MBPP & \ModelC{} & \GTN{} & N & \GTCodeNRates{} & \GTCodeNTrace{} & \GTCodeNTotal{} & \GTCodeNSuffix{} \\
\bottomrule
\end{tabular*}

\caption{Transfer accuracy by cap. Trace and total lengths and suffix counts refer to the final cap.}\label{tab:app-supplement}
\end{table*}

\paragraph{Paired code rescoring.}
Table~\ref{tab:strip} keeps the natural-policy traces and denominator fixed. A missing program always fails. We parse extracted Python and remove only top-level \verb|if __name__ == "__main__"| blocks without an else branch. We rerun changed programs against the original assertions and retain recorded outcomes for unchanged programs. We keep the identifier check on the remaining program. In these programs every banned identifier occurs in such a guard, and the evaluator sets \texttt{\_\_name\_\_} to \texttt{solution}. Lifting only the identifier ban would skip the same self-tests. We verified that no other prohibited operations occur inside the removed blocks. The original split estimates use unedited submissions.
For Gemma the forced GSM8K fit gives $\Delta\mathrm{AIC}=\GTMathFAic$ and a \GTMathFJump{} pp jump. The original forced MBPP fit splits at \GTCodeFSplit{} ($\GTCodeFAic$, \GTCodeFJump{} pp). After stripping, its split moves to \GTStripFSplit{} ($\GTStripFAic$, \GTStripFJump{} pp). Forced pass rates after stripping are \GTStripFRates\% in cap order. We replayed both arms on CPU without generating new traces.
\begin{table*}[t]
\centering\small\setlength{\tabcolsep}{2pt}
\begin{tabular*}{\linewidth}{@{\extracolsep{\fill}}llrrrrrrrrr@{}}
\toprule
Model & Rule & \StudyCapA{} & \StudyCapB{} & \StudyCapC{} & \StudyCapD{} & \StudyCapE{} & \StudyCapF{} & \StudyCapG{} & L/G & $p$ \\
\midrule
MiniCPM & Original & \RmbMiniOrigCapA{} & \RmbMiniOrigCapB{} & \RmbMiniOrigStart{} & \RmbMiniOrigCapD{} & \RmbMiniOrigCapE{} & \RmbMiniOrigCapF{} & \RmbMiniOrigEnd{} & \RmbMiniOrigLost{}/\RmbMiniOrigGained{} & $\RmbMiniOrigP$ \\
MiniCPM & Strip & \RmbMiniStripCapA{} & \RmbMiniStripCapB{} & \RmbMiniStripStart{} & \RmbMiniStripCapD{} & \RmbMiniStripCapE{} & \RmbMiniStripCapF{} & \RmbMiniStripEnd{} & \RmbMiniStripLost{}/\RmbMiniStripGained{} & $\RmbMiniStripP$ \\
Qwen & Original & \RmbQwenOrigCapA{} & \RmbQwenOrigCapB{} & \RmbQwenOrigStart{} & \RmbQwenOrigCapD{} & \RmbQwenOrigCapE{} & \RmbQwenOrigCapF{} & \RmbQwenOrigEnd{} & \RmbQwenOrigLost{}/\RmbQwenOrigGained{} & $\RmbQwenOrigP$ \\
Qwen & Strip & \RmbQwenStripCapA{} & \RmbQwenStripCapB{} & \RmbQwenStripStart{} & \RmbQwenStripCapD{} & \RmbQwenStripCapE{} & \RmbQwenStripCapF{} & \RmbQwenStripEnd{} & \RmbQwenStripLost{}/\RmbQwenStripGained{} & $\RmbQwenStripP$ \\
Gemma & Original & \GTCodeNCapA{} & \GTCodeNCapB{} & \GTCodeNCapC{} & \GTCodeNCapD{} & \GTCodeNCapE{} & \GTCodeNCapF{} & \GTCodeNCapG{} & \GTCodeNLost{}/\GTCodeNGain{} & \GTCodeNLongP{} \\
Gemma & Strip & \GTStripNCapA{} & \GTStripNCapB{} & \GTStripNCapC{} & \GTStripNCapD{} & \GTStripNCapE{} & \GTStripNCapF{} & \GTStripNCapG{} & \GTStripNLost{}/\GTStripNGain{} & \GTStripNLongP{} \\
\bottomrule

\end{tabular*}
\caption{MBPP pass rates (\%) on \NItems{} problems per model. L/G counts lost and gained passes from \CapB{} to \CapF{} tokens. Exact two-sided McNemar $p$ values are unadjusted.}\label{tab:strip}
\end{table*}

\clearpage
\begin{figure*}[t]
\centering\includegraphics[width=\textwidth]{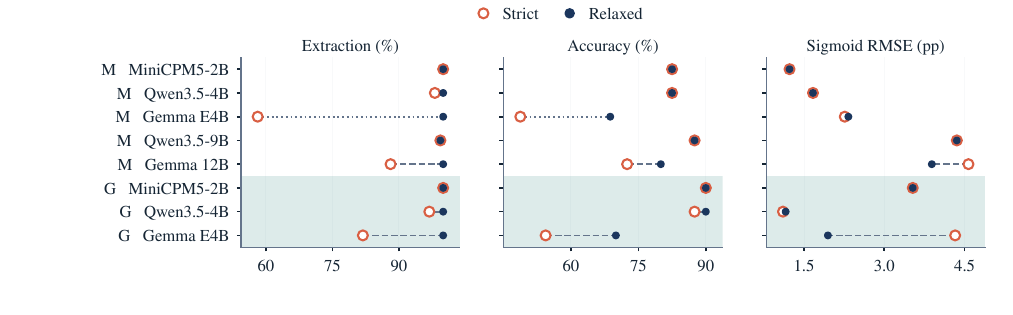}
\caption{\textbf{Changing the extraction rule on identical traces.} Extraction and accuracy use the last cap (\LastCap{} for MATH, \GsmLast{} for GSM8K). RMSE covers all unseen caps after fitting each rule separately.}
\label{fig:domains}
\end{figure*}
\clearpage
\section{Protocol, Reproducibility, Experimental Inventory and Numerical Details}\label{app:D}
We document the runs in Section~\ref{sec:protocol}.
\subsection{Protocol and Prompts}\label{app:protocol}
\paragraph{Generation.}
The instruction is \emph{Solve this problem. Check your reasoning carefully. Give the final answer in a box.} The question follows on a new line. The rendered prompt ends with \verb!\nReasoning:\n!. Both policies append the cue \verb!\nFinal answer: \boxed{! to unfinished prefixes and allow up to \LongCap{} suffix tokens. Natural completions are parsed without an extra answer request. We compare normalized extracted answers against the reference. Token counts exclude padding.

\subsection{Reproducibility}\label{app:repro}
The mathematics manifests record PyTorch \VersionTorch{}, Transformers \VersionTransformers{}, NumPy \VersionNumpy{} and SciPy \VersionScipy{}. The analysis checks panel identity, paired outcomes, budget metrics and fitted scores before rounding. The secondary fits use constrained likelihood optimization from multiple starting points. The coarse-grid logistic midpoint is restricted to the measured range. Both asymptotes must be valid probabilities. Their widths are descriptive when an asymptote lies outside the observed range.

\subsubsection{Experimental inventory}
The hardware specification for later panels is \Device{} with sequential inference in \Precision{}. The original protocol omits device memory. Initial dense MATH wall-clock runtime was \DenseTime{} seconds. Cumulative times for coarse, extension, transfer, expert, initial dense MATH, joint MATH, 12B and GSM8K were \Charges{} seconds respectively. Restarts and reserved time prevent inference of active GPU time.

We list batch sizes in \mbox{Table~\ref{tab:app-inventory}}.
\begin{table*}[t]
\centering\small\begin{tabular*}{\linewidth}{@{\extracolsep{\fill}}lrrrrr@{}}
\toprule
Checkpoint & Coarse & Dense M & Dense G & Transfer & Native \\
\midrule
\texttt{\CellAXN{}} & \CellAXP{} & \CellAXQ{} & \CellAXR{} & \CellAXS{} & \SweepBatch{} \\
\texttt{\CellAXT{}} & \CellAXV{} & \CellAXW{} & \CellAXX{} & \CellAXY{} & \SweepBatch{} \\
\texttt{\CellAXZ{}} & \CellAYB{} & \CellAYC{} & \CellAYD{} & \CellAYE{} & -- \\
\texttt{\CellAYF{}} & \CellAYH{} & \CellAYI{} & \CellAYJ{} & \CellAYK{} & -- \\
\texttt{\CellAYL{}} & \CellAYN{} & \CellAYO{} & \CellAYP{} & \CellAYQ{} & -- \\
\texttt{\CellAYR{}} & \CellAYT{} & \CellAYU{} & \CellAYV{} & \CellAYW{} & -- \\
\texttt{\CellAYX{}} & \CellAYZ{} & \CellAZA{} & \CellAZB{} & \CellAZC{} & -- \\
\texttt{\CellAZD{}} & \CellAZF{} & \CellAZG{} & \CellAZH{} & \CellAZI{} & -- \\
\bottomrule
\end{tabular*}

\caption{Microbatch sizes by checkpoint and task. Native covers both MATH (M) and GSM8K (G) across \SweepRows{} observations. Dashes mark untested combinations.}\label{tab:app-inventory}
\end{table*}
Columns give microbatch sizes for coarse MATH, dense MATH, dense GSM8K and two-policy transfer. Dashes denote unscheduled combinations. The last checkpoint is the partial expert panel.

The GSM8K transfer prompt ends with \texttt{Give the final number in \string\boxed\{\} or after \#\#\#\#.} The MBPP prompt asks for a complete solution including imports in one fenced Python block, matching the example signature. The code readout begins with \verb!\nFinal Python solution:\n!. Both tasks use the same question order for both policies.

Numeric rescoring compares the extracted candidate with the normalized target. We measure suffix length and truncation separately for each arm.

The MATH matching shuffle uses seed \PanelSeed{}. Coarse and expert sampling use \MathSeed{}, transfer uses \TaskSeed{}, and dense sampling uses \SeedsUsed{}. Batch seeds are derived from the first fifteen hexadecimal digits of SHA-256 on JSON keys containing the run seed and batch identity. Suffix keys also encode the cap. Our paired resampling uses NumPy \texttt{default\_rng} with seed \BootSeed{} and common question indices across caps and models. Fixed step and free-log comparisons share draws across MATH rules and draw GSM8K strict then relaxed. New controls restart the stream for each rule. The mixed-grid \NItems{}-question anchor and holdout sets use one decoding seed (\BaseSeed).

\subsubsection{Realized cost under natural stopping}\label{app:cost}
Each row averages models and questions equally. Total length includes sampled answer suffixes. The last column divides the change in accuracy probability by the change in mean generated tokens since the preceding cap. It gives the token price at which the two fixed caps have equal mean utility. It does not estimate an optimal stopping time for a particular trace.
We use realized token counts to estimate marginal gains (Table~\ref{tab:app-cost}).
\begin{table*}[t]
\centering\footnotesize\setlength{\tabcolsep}{1pt}\begin{tabular*}{\linewidth}{@{\extracolsep{\fill}}rrrr@{}}
\toprule
Cap & Mean tokens & Accuracy (\%) & Gain per 1,000 extra tokens \\
\midrule
\CellBAH{} & \CellBAI{} & \CellBAJ{} & -- \\
\CellBAK{} & \CellBAL{} & \CellBAM{} & \perThousand{\CellBAN} \\
\CellBAO{} & \CellBAP{} & \CellBAQ{} & \perThousand{\CellBAR} \\
\CellBAS{} & \CellBAT{} & \CellBAU{} & \perThousand{\CellBAV} \\
\CellBAW{} & \CellBAX{} & \CellBAY{} & \perThousand{\CellBAZ} \\
\CellBBA{} & \CellBBB{} & \CellBBC{} & \perThousand{\CellBBD} \\
\bottomrule
\end{tabular*}

\caption{Mean generated tokens, accuracy and marginal gain under natural stopping on MATH.}\label{tab:app-cost}
\end{table*}

\subsection{Numerical Comparisons by Experiment}\label{app:summary}
Caps and suffix allowances are in tokens. Accuracy is a proportion unless marked as a percentage or a difference in percentage points (pp). Ranges give extrema across the indicated models. Forecast intervals use \BootReps{} fixed-fit or \RefitN{} refitted draws across questions.

We collect the numerical comparisons in \mbox{Table~\ref{tab:app-summary}}.
\begin{table*}[t]
\centering\small
\begin{tabular*}{\linewidth}{@{\extracolsep{\fill}}ll@{}}
\toprule
\textbf{Shared MATH panel} & \textbf{Measurement} \\
\midrule
Questions, models, scored outcomes & \NItems{}, \NModels{}, \NTraj{} \\
Temperature and nucleus probability & \Temperature{} and \TopP{} \\
Natural accuracy at \CapD{} and \CapF{}, \ModelB{} & \ModelBAccD{} and \ModelBAccF{} \\
Same caps, \ModelF{} & \ModelFAccD{} and \ModelFAccF{} \\
Natural change across models, same caps & \TailLo{} to \TailHi{} \\
Natural accuracy at \CapA{} and \CapB{}, \ModelD{} & \ModelDAccA{} and \ModelDAccB{} \\
Natural differences between fitted plateaus & \JumpLo{} to \JumpHi{} \\
Largest adjusted $p$, \CapB{} to \CapD{} & \Adjusted{} \\
Successive pooled gains per \CapA{} tokens (pp) & \SlopeList{} \\
Stop fraction regression fit, Qwen and MiniCPM & \OtherRange{} \\
Same regression, Gemma & \GemRange{} \\
Noiseless log lines selecting \ControlCap{} & \NCells{} of \NCells{} \\
Interior validation, natural panels & Step last on \StepLast{} of \NModels{}, sigmoid first on \CVWins{} \\
Natural BIC wins for free-log & \BicWins{} of \NModels{} \\
Natural step AIC minus log sigmoid AIC & \LogisticLo{} to \LogisticHi{} \\
\midrule
\textbf{Held-out prediction} & \textbf{Design and sensitivity} \\
\midrule
MATH interior and exterior caps & \MathInterior{} and \MathExterior{} \\
GSM8K interior and exterior caps & \GsmInterior{} and \GsmExterior{} \\
Question draws, fixed fits and refits & \BootReps{} and \RefitN{} \\
MATH pair tested without \TailCaps{} & \DenseNameA{} and \DenseNameB{} \\
Split changes on \SeedPanel{} questions & MATH \MathCells/\MathCells{}, GSM8K \StudyMoves{} of \GsmCells{} \\
Observed MATH splits, fixed GSM8K split & $\{\StarSet\}$ and $\GsmSplit$ \\
GSM8K strict step RMSE (pp) & \StepRange{} \\
\midrule
\textbf{Readout} & \textbf{Measurement} \\
\midrule
Gemma losses missing a box at \CapF{} & \BoxMiss{} of \BoxLoss{} (\BoxRate\%) \\
Numeric fallback and initial matches & \ReplayGold{} and \BoxGold{} (initial rate \GoldRate\%) \\
Relaxed gain at \LastCap{}, MATH E4B and 12B & \MathSmallGain{} and \MathLargeGain{} pp \\
Relaxed gain at \GsmLast{}, GSM8K E4B & \GsmGemGain{} pp \\
\NDeep{} caps, \ShortCap{} suffix, cut fraction at \CapF{} & \TruncLo{} to \TruncHi{} \\
\LongCap{} suffix, natural, same \NFirst{} models & \ResidualLo{} to \ResidualHi{} conditional on request \\
Conditional cut fraction at \CapB{}, \ModelA{} & \HighCut{} \\
\midrule
\textbf{Two-policy transfer} & \textbf{Measurement} \\
\midrule
Added cap, target questions per task & \SmallCap{}, \NItems{} \\
Complete panels & \CrossCount{} of \CrossCount{} \\
\ModelC{}, arithmetic and code & \GTN/\NItems{} and \GTN/\NItems{} \\
GSM8K natural jumps & \GTMathNJump{} to \CellBUO{} pp \\
GSM8K extraction, MiniCPM and Qwen & \MiniMin--\MiniMax\% and \QwenMin--\QwenMax\% \\
MBPP MiniCPM, shortest and longest caps & \MiniStart\% and \MiniEnd\% \\
MBPP Qwen, \CodeSplit{} to \CapF{} (original) & \QwenStart\% to \QwenEnd\% \\
\bottomrule
\end{tabular*}

\caption{Design and numerical comparisons across experiments. Ranges span the indicated models.}\label{tab:app-summary}
\end{table*}
\end{document}